\documentclass[11pt]{article}

\usepackage[a4paper,margin=1in]{geometry}
\usepackage{amsmath,amssymb,amsfonts,mathtools,bm}
\usepackage{amsthm}%
\usepackage{physics}%
\usepackage{enumitem}
\usepackage{lineno}%
\usepackage[table]{xcolor}%
\definecolor{mealcolor}{HTML}{6A3D9A}
\definecolor{classicalcolor}{HTML}{2468A2}
\usepackage{float}
\usepackage{hyperref}
\usepackage{booktabs}
\usepackage{cleveref}

\newtheorem{theorem}{Theorem}[section]
\newtheorem{proposition}[theorem]{Proposition}
\newtheorem{lemma}[theorem]{Lemma}

\newtheorem{remark}[theorem]{Remark}
\newtheorem{definition}[theorem]{Definition}

\usepackage{array}
\usepackage{tabularx}
\usepackage{multirow}

\usepackage{graphicx}%
\usepackage{caption}%
\usepackage{subcaption}%
\usepackage{tikz}%
\usetikzlibrary{arrows.meta,positioning,calc}

\hypersetup{
  colorlinks=true,
  linkcolor=blue,
  citecolor=blue,
  urlcolor=blue
}

\usepackage[ruled,vlined]{algorithm2e}

\usepackage{placeins}

\usepackage[numbers]{natbib}

\newcommand{\R}{\mathbb{R}}
\DeclareMathOperator{\diag}{diag}

\newcommand{\tH}{\tilde{H}}

\newcommand{\vz}{\boldsymbol{z}}
\newcommand{\vp}{\boldsymbol{p}}
\newcommand{\vq}{\boldsymbol{q}}
\newcommand{\vx}{\boldsymbol{x}}
\newcommand{\vv}{\boldsymbol{v}}

\newcommand{\vy}{\boldsymbol{y}}
\newcommand{\vf}{\boldsymbol{f}}
\newcommand{\vg}{\boldsymbol{g}}

\newcommand{\vbeta}{\boldsymbol{\beta}}
\newcommand{\valpha}{\boldsymbol{\alpha}}

\newcommand{\vtau}{\boldsymbol{\tau}}

\newcommand{\Id}{\mathrm{Id}}

\newcommand{\Dflow}[1]{\mathsf{D}_{#1}}%
\newcommand{\Kflow}[1]{\mathsf{K}_{#1}}%
\newcommand{\Cfun}{\mathcal{C}}%
\newcommand{\Pfun}{\mathcal{P}}%
\newcommand{\Sfun}{\mathcal{S}}%
\newcommand{\proc}{\chi_h}%
\newcommand{\Minv}{M^{-1}}

\newcommand{\sci}[2]{\ensuremath{#1{\times}10^{#2}}}

\newcommand{\OursAlg}{MEAL}
\newcommand{\OursAlgFull}{Modified-Equation-Aware Learning}
\newcommand{\ClassicalAlg}{ClassicalLearn}

\title{Accelerating Dynamical Systems Simulation via \OursAlgFull{}}
\author{%
  Haotian Jiang$^{1,*}$\quad
  Yue Guo$^{2,*}$\quad
  Aiqing Zhu$^{2}$\quad
  Qianxiao Li$^{1,2,\dagger}$\\[1.5ex]
  {\small $^{1}$Institute for Functional Intelligent Materials, National University of Singapore}\\
  {\small $^{2}$Department of Mathematics, National University of Singapore}\\[1ex]
  {\small $^{*}$Equal contribution.\quad $^{\dagger}$Corresponding author: \texttt{qianxiao@nus.edu.sg}}%
}
\date{\today}

\begin{document}
\maketitle
  
\begin{abstract}
Learned dynamical models are usually trained to match the continuous-time vector field, so their simulations inherit the discretization error of the integrator and require small timesteps.
We propose \OursAlgFull{} (\OursAlg{}), which moves this cost from inference to training.
Using backward error analysis, \OursAlg{} trains the vector field so that the modified equation of the chosen integrator, rather than the field itself, matches the target dynamics at a prescribed timestep.
The additional derivatives are computed only during training, so a cheap low-order integrator can be used at inference while achieving the accuracy of a higher-order method.
For molecular dynamics, where only the potential is learned, we prove that leapfrog integration leaves a momentum-dependent error that no potential can cancel, and show that a processed leapfrog integrator removes it, making fourth-order accuracy attainable with a potential trained on ordinary force labels.
On a double-well system, \OursAlg{} with a second-order Runge--Kutta method reduces the long-time error by a factor of about 200 and is comparable to classical fourth-order Runge--Kutta at half the number of field evaluations.
On rMD17, \OursAlg{} with processed leapfrog raises the fitted convergence order from 2.0 to 3.6 and, with output every 10~fs, is up to $6.8\times$ faster than leapfrog at equal accuracy against a teacher potential and $3.3\times$ faster against independent DFT trajectories.
\end{abstract}

\section{Introduction}
\label{sec:intro}

Simulating dynamical systems over long physical times can require a large number of numerical integration steps.
This cost is particularly important in molecular dynamics, where each step requires force evaluations.
Machine-learning interatomic potentials such as DeepMD, NequIP, and MACE approximate energies and forces from quantum-mechanical data, substantially reducing the cost of these evaluations \cite{zhang2018deepmd,batzner2022nequip,batatia2022mace,kovacs2025mace}.
Small timesteps, however, can still make long simulations expensive.
For a fixed physical duration $T$, a timestep $h$ requires approximately $T/h$ integration steps.
Increasing the timestep while maintaining accuracy therefore provides a direct route to faster simulation.

Standard training fits the continuous-time vector field to reference data without accounting for the numerical integrator used in simulation.
Even an exactly recovered vector field produces discretization error when integrated at a finite timestep.
Reducing the timestep controls this error but increases the number of integration steps and force evaluations.
This accuracy--cost trade-off motivates our central question: can we account for integration error during training so that accurate simulation requires fewer steps?

We consider a continuous-time system
\begin{equation}\label{eq:intro-true-system}
\dot{\vy}=\vf_{\text{true}}(\vy), \qquad \vy\in\R^d,
\end{equation}
and a dataset of pointwise observations $\{(\vy_i,\vf_{\text{true}}(\vy_i))\}$.
Given a numerical integrator $\Phi$ and timestep $h$, our goal is to learn a vector field $\vf_\theta$ such that
\begin{equation}\label{eq:intro-goal}
\Phi_{h,\vf_\theta}(\vy)\approx\varphi_{h,\vf_{\text{true}}}(\vy),
\end{equation}
where $\varphi_{h,\vf_{\text{true}}}(\vy_0)=\vy(h)$ denotes the exact solution of \eqref{eq:intro-true-system} at time $h$ with $\vy(0)=\vy_0$, and $\Phi_{h,\vf_\theta}$ is the numerical update using the learned field.
This objective targets the accuracy of the numerical simulation.
Pointwise agreement between $\vf_\theta$ and $\vf_{\text{true}}$ alone does not ensure that their numerical and exact flow maps agree at the chosen timestep.
Our method uses pointwise field observations and does not require trajectory pairs for training.

We propose \OursAlgFull{} (\OursAlg{}) to account for this error during training.
Backward error analysis associates a numerical integrator with a modified differential equation whose flow approximates the numerical update to a specified order.
We train the vector field so that its truncated modified equation matches the true dynamics at the prescribed timestep.
The learned field can thus compensate for the integrator's leading discretization error.
We develop a general construction based on automatic differentiation and a closed-form specialization for Hamiltonian systems.
In molecular dynamics, the masses and kinetic energy are fixed and only the potential is learned.
We show that this restriction limits what training can achieve with standard leapfrog.
Its leading modified Hamiltonian contains a momentum-dependent term that no potential can cancel, so the simulation remains second-order accurate whatever potential is learned.
We remove this term by processing, a classical technique that applies a fixed symplectic change of variables once at the start and its inverse to copies of the state at output times.
With processed leapfrog, the \OursAlg{} objective reduces to matching a corrected potential gradient against ordinary force labels, and its target potential gives a fourth-order simulation.
The additional derivative computations are required only during training.
Simulations use only ordinary force evaluations of the learned potential.

We evaluate the method on a double-well system and on all ten molecules in the revised MD17 (rMD17) dataset \cite{christensen2020role,christensen2020rmd17}, using split 01 and a single MACE model shared across the ten molecules.
In the double-well experiment, the network learns the full vector field.
Simulated with the second-order Runge--Kutta method (RK2), \OursAlg{} reduces the long-time error by about two orders of magnitude and is comparable in accuracy to fourth-order Runge--Kutta (RK4) at half the number of field evaluations, provided that the modified equation is matched through third order in $h$.
On rMD17, we first isolate integration error by training against the forces of a frozen classical teacher.
With processed leapfrog, a second-order integrator, \OursAlg{} attains a fitted convergence order of 3.6, compared with 2.0 for classical leapfrog.
At equal accuracy, it is up to $6.8\times$ faster than leapfrog and up to $4.6\times$ faster than the fourth-order Yoshida integrator (Yoshida4) \cite{yoshida1990construction}.
Trained directly on DFT forces and evaluated against independent DFT trajectories computed with Psi4, it roughly halves the trajectory error at 1~fs and is $3.3\times$ faster than leapfrog and $6.1\times$ faster than Yoshida4 at equal accuracy.
These speedups are measured with physical output every 10~fs.
We also report the limits of these gains: dense output can make processed leapfrog slower than plain leapfrog, and below 1~fs the error against DFT is dominated by the potential rather than by integration.

\paragraph{Related work.}
Learning interatomic potentials reduces the cost of force evaluation.
DeepMD, NequIP, MACE, CHGNet, and SchNet learn energies or forces from atomic configurations and reference data \cite{zhang2018deepmd,batzner2022nequip,batatia2022mace,kovacs2025mace,deng2023chgnet,schutt2018schnet}.
Their standard objectives emphasize local energy and force accuracy, with the numerical integrator and timestep usually chosen separately.
\OursAlg{} incorporates these choices into potential training to improve the resulting numerical simulation.
Data-driven discretization methods also motivate accounting for discretization error during learning \cite{bar2019learning}.

Other acceleration methods act on force evaluation, sampling, or the equations of motion.
Smooth Dynamic Cutoffs reduce the cost of individual force evaluations \cite{han2026smooth}.
Hyperdynamics, parallel replica dynamics, metadynamics, and transition path sampling address the sampling of molecular dynamics and rare events \cite{voter1997hyperdynamics,voter1998parallel,laio2002escaping,dellago1998transition}.
SHAKE and RATTLE impose constraints \cite{ryckaert1977numerical,andersen1983rattle}, while hydrogen mass repartitioning changes atomic masses to permit longer timesteps \cite{hopkins2015long}.
Our molecular experiments retain the original masses and use unconstrained dynamics.
We seek computational savings by training the potential for accurate integration at a larger timestep.

Modified differential equations provide the numerical-analysis basis of our method \cite{eirola1993aspects,feng1991formal,feng1993formal,sanz1992symplectic}.
For symplectic integrators \cite{feng1984on,feng1986difference}, backward error analysis relates numerical trajectories to a nearby modified Hamiltonian system and explains their long-time energy behavior under suitable assumptions \cite{reich1999backward,hairer2006geometric}.
Work on inverse modified differential equations uses this perspective to analyze learned dynamics \cite{zhu2022numerical,zhu2024error,zhu2024implementation}.
We build on this connection by constructing a training objective that matches the truncated modified field directly to pointwise reference labels.
Classical modified-equation and modifying-integrator methods likewise use derivative corrections to improve numerical accuracy \cite{chartier2007numerical}.
In \OursAlg{}, these corrections enter the training objective, and the trained field is evaluated with the original integrator during simulation.
Processing, or effective order, conjugates an integrator by a near-identity map to raise its accuracy \cite{butcher1969effective,lopezmarcos1996cheap,blanes1999symplectic,blanes2008splitting}.
In celestial mechanics, the same idea appears as symplectic correctors built from drifts and kicks \cite{wisdom1996symplectic,mclachlan1996more}.
For molecular simulation, the Takahashi--Imada method applies leapfrog to the potential minus $h^2/24$ times the mass-weighted squared force and reaches effective order four \cite{takahashi1984monte,hairer2009energy}.
Related schemes evaluate this correction with Hessian--vector products \cite{lopezmarcos1997explicit}, and force-gradient splittings add a squared-force term inside the kicks \cite{chin1997symplectic,chin2005forward}.
Our integrator belongs to this line of work: it is a processed leapfrog of this classical type, and the target potential that \OursAlg{} learns for it coincides with the Takahashi--Imada potential. What \OursAlg{} adds is a way to learn this potential from ordinary force labels, so that simulation needs neither the squared-force correction nor its gradient.
We use processing to make compensation through the potential alone possible.

Learning the propagator or integrator provides another way to improve numerical simulation.
MDNet, FlashMD, and learned action methods predict dynamics over larger time intervals \cite{zheng2021learning,bigi2025flashmd,bigi2025learning}.
Guo et al.\ learn Runge--Kutta coefficients for families of ODEs \cite{guo2022personalized}, and Doncevic et al.\ learn iterative schemes related to Krylov and Runge--Kutta methods \cite{doncevic2024r2n2}.
Exact discretizations for simple systems \cite{cieslinski2011exact} and variational integrators \cite{marsden2001discrete} also address the construction of discrete dynamics.
\OursAlg{} fixes the numerical scheme and timestep and learns a vector field whose numerical update approximates the target flow.
Among learned propagators, FlashMD is the closest to our molecular experiments \cite{bigi2025flashmd}.
It trains a graph neural network to map positions and momenta to their values after a stride one to two orders of magnitude longer than a typical MD timestep, using short reference trajectories generated with a machine-learned potential. The learned map is not symplectic by construction.
Time reversibility is encouraged by data augmentation, and energy conservation is enforced at inference by rescaling the momenta after each step.
Bigi et al.\ \cite{bigi2025learning} recover the missing structure by learning the mechanical action, which yields symplectic and time-reversible maps.
\OursAlg{} differs from both in what is learned and from which data.
\OursAlg{} learns a potential rather than a map, and simulation applies a processed leapfrog integrator built from drifts and kicks to that potential, so the simulation map is symplectic for every trained model.
\OursAlg{} is trained on pointwise force labels, so it needs no reference trajectories and can be trained directly on DFT forces (\Cref{sec:rmd17-dft}).
The cost of keeping a classical integrator is the timestep.
\OursAlg{} remains subject to the stability limit of leapfrog.
In our experiments it uses steps of at most 2~fs and is $1.3$--$6.8\times$ faster than classical integration at equal accuracy with output every 10~fs (\Cref{sec:exp-md17}), whereas FlashMD uses strides of up to 64~fs.

The paper is organized as follows.
\Cref{sec:setup} introduces the learning problem and illustrates the training--simulation mismatch with Euler integration.
\Cref{sec:method-general} develops \OursAlg{} and presents the double-well experiment.
\Cref{sec:method-hamiltonian} specializes the method to Hamiltonian systems, shows why learning only the potential requires a processed integrator, and develops processed leapfrog.
\Cref{sec:exp-md17} evaluates the method on rMD17.
Detailed proofs and algorithms are given in the appendix.

\section{Problem Setup and Motivation}
\label{sec:setup}

For a simulation of duration $T$, an integrator with timestep $h$ takes approximately $T/h$ steps.
If each step costs $c_{\mathrm{step}}$, the total runtime is approximately $(T/h)c_{\mathrm{step}}$.
Our objective is to reduce this cost by learning a vector field that remains accurate under numerical integration at a larger timestep.
We first explain why direct field matching does not address this objective.

\paragraph{Classical training.}

Consider an autonomous ordinary differential equation (ODE) on $\R^d$:
\begin{equation}\label{eq:continuous-ode}
\dot{\vy} = \vf_{\text{true}}(\vy), \qquad \vy\in\R^d.
\end{equation}
Let $\varphi_{t, \vf_{\text{true}}}:\R^d\to\R^d$ denote its exact flow map, $\varphi_{t,\vf_{\text{true}}}(\vy_0)=\vy(t)$, where $\vy(t)$ solves \eqref{eq:continuous-ode} with $\vy(0)=\vy_0$.
We assume access to a dataset $\mathcal{D}$ consisting of pairs of states and vector-field values:
\begin{equation}\label{eq:dataset}
\mathcal{D} = \{(\vy_i, \vf_{\text{true}}(\vy_i))\}_{i=1}^N,
\end{equation}
where the states $\vy_i$ are sampled from a distribution $\mathcal{P}$ covering the region of interest in state space.
Additional labels, such as potential energies in molecular dynamics, can also be used.
The general objective requires only the field values at the sampled states.

We parameterize the vector field as $\vf_\theta:\R^d\to\R^d$, where $\theta\in\Theta$ denotes the neural network weights.
The goal is for its numerical simulation to approximate the reference dynamics at the chosen timestep, as stated in \eqref{eq:intro-goal}.
Classical approaches minimize a direct field-matching loss:
\begin{equation}\label{eq:classical-loss}
\mathcal{L}_{\text{\ClassicalAlg}}(\theta) = \mathbb{E}_{\vy\sim\mathcal{D}}\Big[\|\vf_\theta(\vy) - \vf_{\text{true}}(\vy)\|^2\Big].
\end{equation}
This objective enforces pointwise agreement between $\vf_\theta$ and $\vf_{\text{true}}$.
At inference, however, $\vf_\theta$ is used to roll out trajectories with a numerical integrator at a finite timestep $h$, and the discretization error of these rollouts does not enter the objective.
Here and below, $\mathbb{E}_{\vy\sim\mathcal D}$ denotes the empirical average over the dataset. 

\paragraph{Numerical integration error.}

Simulation applies a numerical integrator $\Phi_{h,\vf_\theta}:\R^d\to\R^d$ with timestep $h>0$ to the learned vector field.
Starting from an initial condition $\vy_0$, the discrete trajectory is generated by
\begin{equation}\label{eq:discrete-map}
\vy_{n+1} = \Phi_{h, \vf_\theta}(\vy_n), \qquad n=0,1,2,\ldots.
\end{equation}
We assume $\Phi_h$ is a consistent one-step method of order $r\geq 1$ \cite{iserles2009first}, meaning $\Phi_0 = \Id$ (the identity map) and, for any smooth vector field, the integrator approximates the exact flow $\varphi_h$ to order $r$:
\begin{equation}\label{eq:consistency}
\Phi_{h, \vf_\theta}(\vy) = \varphi_{h, \vf_\theta}(\vy) + O(h^{r+1}).
\end{equation}
Examples include explicit Euler, Runge--Kutta methods \cite{iserles2009first}, and symplectic integrators for Hamiltonian systems \cite{hairer2006geometric}.

The local integration error in \eqref{eq:consistency} remains even when $\vf_\theta=\vf_{\text{true}}$.
It can accumulate over successive steps and limit trajectory accuracy.
Thus, fitting the field more accurately does not by itself remove the need for small timesteps.

To isolate this effect, consider explicit Euler with the exact field $f=f_{\text{true}}$.
We suppress bold notation in this example.
The standard update is
\begin{equation}\label{eq:euler-standard}
\Psi_h^{\mathrm{std}}(y)=y+hf(y).
\end{equation}
For a sufficiently smooth field, the exact flow has the expansion
\begin{equation}\label{eq:euler-flow-expansion}
\varphi_{h,f}(y)=y+hf(y)+\frac{h^2}{2}Df(y)f(y)+R_3(y,h),
\end{equation}
where $\|R_3(y,h)\|\le Ch^3/6$ when the third time derivative of the solution is bounded by $C$ along the relevant solution segment.
Hence
\begin{equation}\label{eq:euler-standard-error}
\varphi_{h,f}(y)-\Psi_h^{\mathrm{std}}(y)
=\frac{h^2}{2}Df(y)f(y)+R_3(y,h).
\end{equation}
The leading local error is generally of order $h^2$, even when the vector field is known exactly.
In the next section, we use backward error analysis to identify the modified dynamics associated with the integrator and construct a field that compensates for this error.

\section{Method: \OursAlgFull{} (\OursAlg{})}
\label{sec:method-general}

\OursAlg{} accounts for integration error by matching the modified dynamics of the learned field to the reference dynamics.
We use backward error analysis to define this objective, derive the correction for Euler, and give a general construction using automatic differentiation.
We then test the method on a double-well system in which the full vector field is learned.

\subsection{Backward Error Analysis and the Learning Target}
\label{sec:backward-error-prelim}

\emph{Backward error analysis} constructs a modified ODE whose flow agrees with the numerical update to a specified order \cite{hairer2006geometric}.
This modified equation describes the dynamics produced by the integrator and provides the quantity to match during training.

This idea is formalized through the modified equation operator:

\begin{definition}[Modified Equation Operator]\label[definition]{def:modified-eq-operator}
Let $\Phi_h$ be a consistent integrator of order $r$.
Assume that the vector field and numerical map are sufficiently smooth to admit the Taylor expansions used below.
The \emph{modified equation operator} associates a formal series with a vector field $\vf$:
\[
  \mathcal{M}_h(\vf)=\sum_{k=0}^{\infty}h^k\tilde{\vf}_k,
  \qquad \tilde{\vf}_0=\vf.
\]
For a fixed $K\geq r$, define its truncation by
\[
  \mathcal{M}_h^{[K]}(\vf)=\sum_{k=0}^{K}h^k\tilde{\vf}_k.
\]
The coefficients are chosen so that the exact time-$h$ flow of this truncated field satisfies
\begin{equation}\label{eq:modified-eq-operator}
  \Phi_{h,\vf}(\vy)=\varphi_{h,\mathcal{M}_h^{[K]}(\vf)}(\vy)+O(h^{K+2}).
\end{equation}
\end{definition}
Throughout the paper, $K$ denotes the highest retained power of $h$ in the modified field.
The first possible omitted field term is proportional to $h^{K+1}$.
Over a time interval of length $h$, it contributes a remainder of $O(h^{K+2})$.
For an order-$r$ integrator, the correction coefficients below order $h^r$ vanish.

\begin{remark}[Integrator dependence]
The modified equation operator $\mathcal{M}_h$ depends on both the timestep $h$ and the integrator structure $\Phi$.
Different integrators (e.g., explicit Runge--Kutta methods, leapfrog, or higher-order symplectic schemes) applied to the same vector field $\vf$ produce different modified equations.
For notational simplicity, we write $\mathcal{M}_h$ rather than $\mathcal{M}_{h,\Phi}$ when the integrator is clear from context.
The double-well experiment uses a second-order Runge--Kutta method, and the molecular experiments use processed leapfrog (\Cref{sec:ham-processed}).
\end{remark}

For a learned field $\vf_\theta$, the numerical update is therefore approximated by
\[
  \vy_{n+1} = \Phi_{h, \vf_\theta}(\vy_n) \approx \varphi_{h, \mathcal{M}_h^{[K]}(\vf_\theta)}(\vy_n).
\]
Classical training fits $\vf_\theta$ to $\vf_{\text{true}}$, while the integrator follows the modified field to the retained order.
The difference between $\vf_\theta$ and its modified field accounts for the discretization error illustrated in \Cref{sec:setup}.

Therefore, if we want the discrete trajectories to satisfy $\Phi_{h, \vf_\theta} \approx \varphi_{h, \vf_{\text{true}}}$, then the truncated modified field should match the true dynamics:
\begin{equation}\label{eq:inverse-problem}
  \mathcal{M}_h^{[K]}(\vf_\theta) \approx \vf_{\text{true}}.
\end{equation}
This inverse problem is the basis of \OursAlg{}.
We next construct the truncated modified field needed to evaluate this objective.

\subsection{Computing the Modified Equation}
\label{sec:computing-modified-eq}

To evaluate the inverse problem~\eqref{eq:inverse-problem}, we compute the finite truncation $\tilde{\vf}_\theta = \mathcal{M}_h^{[K]}(\vf_\theta)$.
We suppress the superscript $[K]$ on $\tilde{\vf}_\theta$ when the truncation is fixed.
Given $\vf_\theta$ and integrator $\Phi_h$, we seek the coefficients $\{\tilde{\vf}_{k,\theta}\}_{k=0}^K$ such that:
\[
  \tilde{\vf}_\theta = \mathcal{M}_h^{[K]}(\vf_\theta) = \sum_{k=0}^K h^k \tilde{\vf}_{k,\theta}.
\]

We first derive the leading correction by hand for the explicit Euler method, and then give a general procedure that works for any integrator.
 
For Euler, write the modified field as $\tilde f=f+h\tilde f_1+O(h^2)$.
Its time-$h$ flow expands as
\[
\varphi_{h,\tilde f}(y)=y+hf(y)+h^2\left(\tilde f_1(y)+\frac12 Df(y)f(y)\right)+O(h^3).
\]
Matching this expansion to the Euler update $y+hf(y)$ gives $\tilde f_1=-\tfrac12 Df\,f$, and hence
\begin{equation}\label{eq:euler-modified-field}
\mathcal M_h(f)=f-\frac h2 Df\,f+O(h^2).
\end{equation}
This is the formal modified field associated with Euler applied to $f$.
Retaining the terms through $h$ gives $K=1$ and a one-step flow error of $O(h^3)$ relative to the Euler map.
To compensate for the leading error, the field supplied to Euler instead takes the form
\begin{equation}\label{eq:euler-corrected-field}
g_h(y)=f(y)+\frac h2 Df(y)f(y).
\end{equation}
Its update is
\begin{equation}\label{eq:euler-corrected-update}
\Psi_h^{\mathrm{mod}}(y)=y+hg_h(y)
=y+hf(y)+\frac{h^2}{2}Df(y)f(y).
\end{equation}
Comparing with \eqref{eq:euler-flow-expansion}, we obtain
\begin{equation}\label{eq:euler-corrected-error}
\varphi_{h,f}(y)-\Psi_h^{\mathrm{mod}}(y)=R_3(y,h).
\end{equation}
The local error is therefore $O(h^3)$ instead of $O(h^2)$.
The corrected field differs from the true field, but its Euler update is more accurate.
This is the compensation that \OursAlg{} seeks to learn from field observations.

For a general integrator, we recover the modified-field coefficients by matching the Taylor expansions of the exact flow and the numerical update:

\begin{itemize}[leftmargin=2em,itemsep=0.3em]
\item \textbf{Flow coefficients} $\valpha_{k, \vf}$: From expanding the \emph{exact continuous flow} $\varphi_{h,\vf}$ in $h$ via double Taylor expansion:
\begin{equation}\label{eq:flow-expansion}
\varphi_{h, \vf}(\vy) = \vy + \sum_{k=1}^{\infty} h^k \valpha_{k, \vf}(\vy).
\end{equation}
For an $h$-independent field, $\valpha_{k,\vf}=\vbeta_k/k!$, where $\vbeta_1=\vf$ and $\vbeta_{m+1}=D\vbeta_m\,\vf$.
For a field that also depends on $h$, we expand in both time and $h$, set $t=h$, and collect the coefficient of each power of $h$.
We use the same notation $\valpha_{k,\vf}$ for these collected coefficients.
The double expansion is given in \Cref{sec:appendix-recursion-proof}.

\item \textbf{Integrator coefficients} $\widehat{\valpha}_{k, \vf}$: From expanding the \emph{discrete map} $\Phi_{h,\vf}$ in $h$:
\begin{equation}\label{eq:integrator-expansion}
\Phi_{h, \vf}(\vy) = \vy + \sum_{k=1}^{\infty} h^k \widehat{\valpha}_{k, \vf}(\vy), \quad \text{where} \quad \widehat{\valpha}_{k, \vf}(\vy) = \frac{1}{k!}\,\partial_h^k \Phi_{h, \vf}(\vy)\Big|_{h=0}.
\end{equation}
These coefficients are uniquely determined by the integrator structure and can be computed by automatic differentiation with respect to $h$.
\end{itemize}

The modified equation is characterized by the matching condition
\begin{equation}\label{eq:matching-condition}
\widehat{\valpha}_{k, \vf_\theta} = \valpha_{k, \mathcal{M}_h(\vf_\theta)} \quad \text{for } k\geq1,
\end{equation}
which is an equality of formal expansion coefficients.
For the truncation $\mathcal{M}_h^{[K]}(\vf_\theta)$, the coefficients match for $1\leq k\leq K+1$, giving the remainder in \eqref{eq:modified-eq-operator}.
The following proposition gives a recursive formula for the coefficients.
Its proof is in \Cref{sec:appendix-recursion-proof}.
\begin{proposition}[Recursive computation]\label[proposition]{prop:recursion}
Given a parametric vector field $\vf_\theta$, starting with $\tilde{\vf}_{0,\theta} = \vf_\theta$, each modified equation coefficient $\tilde{\vf}_{k,\theta}$ for $k \geq 1$ can be computed from previously determined $\{\tilde{\vf}_{0,\theta}, \ldots, \tilde{\vf}_{k-1,\theta}\}$ via:
\begin{equation}\label{eq:recursion-formula}
\tilde{\vf}_{k,\theta}(\vy) = \widehat{\valpha}_{k+1, \vf_\theta}(\vy) - \valpha_{k+1, \tilde{\vg}_\theta^{(k-1)}}(\vy),
\end{equation}
where $\tilde{\vg}_\theta^{(k-1)}(\vy;h) := \sum_{j=0}^{k-1} h^j\tilde{\vf}_{j,\theta}(\vy)$ denotes the truncated modified field through order $k-1$, $\widehat{\valpha}_{k+1, \vf_\theta}$ is the integrator coefficient from $h$-differentiation of $\Phi_{h, \vf_\theta}$, and $\valpha_{k+1, \tilde{\vg}_\theta^{(k-1)}}$ is the corresponding flow coefficient obtained by double Taylor expansion in time and $h$ (detailed in \Cref{sec:appendix-recursion-proof}).
\end{proposition}

This recursion makes it possible to compute the modified field through automatic differentiation without hand-derived, integrator-specific formulas.
Algorithm~\ref{alg:modified-eq} (see \Cref{sec:appendix-algorithm}) implements this procedure.
It differentiates the integrator $\Phi_h$ with respect to $h$ to extract the integrator coefficients $\widehat{\valpha}_k$, computes the flow coefficients $\valpha_k$ by double Taylor expansion, and then applies the recursion formula~\eqref{eq:recursion-formula} to construct the modified field order by order.
Differentiating through this computation gives the parameter gradients needed for training.

\Cref{prop:F1-app,prop:F2-app} give $\tilde{\vf}_1$ and $\tilde{\vf}_2$ explicitly for a general integrator.

\subsection{The \OursAlg{} Objective and Training Algorithm}
\label{sec:meal-objective}

We now turn the inverse problem~\eqref{eq:inverse-problem} into a training objective.
Instead of matching $\vf_\theta$ to $\vf_{\text{true}}$ pointwise, we train $\vf_\theta$ so that its truncated modified field $\mathcal{M}_h^{[K]}(\vf_\theta)$ matches $\vf_{\text{true}}$ for the chosen integrator and target timestep $h$.
\Cref{fig:method-overview} summarizes this idea.

\begin{figure}[htbp]
\centering
\begin{tikzpicture}[
  font=\small,
  every node/.append style={execute at begin node={\thickmuskip=5mu\relax\medmuskip=4mu\relax}},
  cell/.style={draw=black!45, line width=0.5pt, fill=black!3, rounded corners=1.5pt,
               align=center, inner sep=4pt, minimum height=1.2cm, text width=#1},
  ours/.style={draw=mealcolor, line width=0.9pt, fill=mealcolor!7},
  plain/.style={},
  head/.style={font=\small\bfseries, align=center},
  rowlabel/.style={align=left, anchor=west, text width=2.7cm, inner sep=0pt},
  acc/.style={align=center, text width=2.3cm, inner sep=0pt},
  fcall/.style={fill=#1, rounded corners=1pt, minimum width=0.44cm, minimum height=0.38cm,
                inner sep=0pt, text=white, font=\footnotesize},
  count/.style={anchor=west, inner sep=0pt},
]
\def\xl{0}%
\def\xa{4.565}%
\def\wa{3.25cm}%
\def\xg{6.6}%
\def\xb{8.745}%
\def\wb{3.45cm}%
\def\xd{12.05}%
\def\u{0.5}%
\def\xc{14.7}%
\def\xr{15.85}%
\def\ya{0}
\def\yb{-1.55}
\def\yc{-3.55}

\node[head, anchor=west, inner sep=0pt] at (\xl, 1.1) {Approach};
\node[head] at (\xa, 1.1) {Training \textnormal{(once)}};
\node[head] at (\xb, 1.1) {Inference};
\node[head] at (12.05, 1.1) {Evaluations of $\boldsymbol{f}_{\!\theta}$\\per step};
\node[head] at (\xc, 1.1) {Accuracy};
\draw[black!70, line width=0.6pt] (\xl, 1.68) -- (\xr, 1.68);
\draw[black!70, line width=0.4pt] (\xl, 0.72) -- (\xr, 0.72);
\draw[black!70, line width=0.6pt] (\xl, -4.5) -- (\xr, -4.5);

\newcommand{\figrow}[8]{%
  \node[rowlabel] at (\xl, #1) {#2};
  \node[cell=\wa, #7] (t) at (\xa, #1) {#3};
  \node[cell=\wb, #7] (s) at (\xb, #1) {#4};
  \foreach \k in {1,...,#5}
    \node[fcall=#8] at (\xd+\k*\u-\u-#5*\u/2+\u/2, #1+0.17) {$\boldsymbol{f}_{\!\theta}$};
  \node[font=\footnotesize, inner sep=0pt] at (\xd, #1-0.3) {#5~\ifnum#5=1 time\else times\fi};
  \node[acc] at (\xc, #1) {#6};
}

\figrow{\ya}{\textbf{ClassicalLearn}\\with RK2}
  {Fit the field\\[2pt] $\vf_\theta\approx\vf_{\mathrm{true}}$}
  {RK2\\[2pt] {\footnotesize explicit Runge--Kutta}}
  {2}{second order\\[2pt] $O(h^2)$}{plain}{black!55}
\figrow{\yb}{\textbf{ClassicalLearn}\\with RK4}
  {Fit the field\\[2pt] $\vf_\theta\approx\vf_{\mathrm{true}}$}
  {RK4\\[2pt] {\footnotesize explicit Runge--Kutta}}
  {4}{fourth order\\[2pt] $O(h^4)$}{plain}{black!55}
\node[coordinate] (s2) at (6.88, \yb) {};%
\figrow{\yc}{\textbf{MEAL} ($K=3$)\\with RK2}
  {Fit the \emph{modified} field\\[2pt] $\mathcal{M}^{[3]}_h(\vf_\theta)\approx\vf_{\mathrm{true}}$}
  {RK2\\[2pt] {\footnotesize explicit Runge--Kutta}}
  {2}{\textbf{fourth order}\\[2pt] $O(h^4)$}{ours}{mealcolor}
\node[coordinate] (t3) at (6.33, \yc) {};%

\draw[-{Stealth[length=2.2mm]}, line width=0.9pt, mealcolor, rounded corners=4pt]
  (s2) -- (\xg, \yb) -- (\xg, \yc) -- (t3);
\node[anchor=east, font=\footnotesize\itshape, inner sep=2pt] at (\xg-0.08, {(\yb+\yc)/2})
  {extra work moved into training};
\end{tikzpicture}
\caption{Where the higher-order work happens, illustrated with Runge--Kutta methods.
\ClassicalAlg{} fits the vector field, $\vf_\theta\approx\vf_{\mathrm{true}}$, and relies on the integrator for accuracy at inference (simulation) time: the second-order Runge--Kutta method (RK2) evaluates $\vf_\theta$ twice per step, and the classical fourth-order method (RK4) four times.
\OursAlg{} instead fits the modified field $\mathcal{M}_h(\vf_\theta)$ that RK2 follows at timestep $h$, since $\Phi_{h,\vf_\theta}\approx\varphi_{h,\mathcal{M}_h(\vf_\theta)}$.
With the modified field matched through $h^3$ ($K=3$), a perfectly trained model gives fourth-order accuracy with RK2 at two evaluations per step.
The extra derivatives are computed only during training.
\Cref{sec:exp-doublewell} tests this setting, and \Cref{sec:method-hamiltonian} develops the molecular-dynamics case, where only the potential is learned.}
\label{fig:method-overview}
\end{figure}
Given a dataset $\mathcal{D} = \{(\vy_i, \vf_{\text{true}}(\vy_i))\}_{i=1}^N$, we parameterize $\vf_\theta$ as a neural network and minimize the objective
\begin{equation}\label{eq:ours-loss}
  \mathcal{L}_{\text{\OursAlg}}(\theta) = \mathbb{E}_{\vy\sim\mathcal{D}}\Big[\|\tilde{\vf}_\theta(\vy;h) - \vf_{\text{true}}(\vy)\|^2\Big],
\end{equation}
where $\tilde{\vf}_\theta$ denotes the truncated modified field induced by the chosen integrator at timestep $h$.
We evaluate it using
\begin{equation}\label{eq:modified-field-def}
\tilde{\vf}_\theta(\vy;h) = \mathcal{M}_h^{[K]}(\vf_\theta)(\vy) = \sum_{k=0}^{K} h^k \tilde{\vf}_{k,\theta}(\vy).
\end{equation}
The leading coefficient is $\tilde{\vf}_{0,\theta}=\vf_\theta$.
Algorithm~\ref{alg:modified-eq} computes the correction coefficients through order $K$ for the prescribed integrator.

Algorithm~\ref{alg:training-procedure} summarizes how this objective is evaluated and optimized in practice.
At each iteration, we compute the modified field on a minibatch, compare it with $\vf_{\text{true}}$, and update the network parameters by backpropagating through the modified-equation computation.
We use the general automatic-differentiation implementation for the double-well experiment.
For molecular dynamics, we evaluate the modified field through the closed-form expressions for processed leapfrog in \Cref{sec:method-hamiltonian}.
 
\begin{algorithm}[H]
\caption{Training Procedure for \OursAlgFull{}}\label{alg:training-procedure}
\KwIn{Dataset $\mathcal{D} = \{(\vy_i, \vf_{\text{true}}(\vy_i))\}_{i=1}^N$, integrator $\Phi_h$, timestep $h$, truncation order $K$, initial parameters $\theta_0$, number of iterations $E$}
\KwOut{Trained parameters $\theta$}

Initialize $\theta \gets \theta_0$\;

\For{iteration $e = 1$ \KwTo $E$}{
  Sample batch $\mathcal{B} \subseteq \mathcal{D}$\;

  \For{each $(\vy_i, \vf_{\text{true}}(\vy_i)) \in \mathcal{B}$}{
    \tcp{Compute modified equation coefficients using Algorithm~\ref{alg:modified-eq}}
    $\{\tilde{\vf}_{k,\theta}(\vy_i)\}_{k=0}^K \gets \text{ComputeModifiedCoefficients}(\Phi_h, \vf_\theta, K, \vy_i)$\;

    \tcp{Assemble modified vector field}
    $\tilde{\vf}_\theta(\vy_i;h) \gets \sum_{k=0}^K h^k \tilde{\vf}_{k,\theta}(\vy_i)$\;
  }

  \tcp{Evaluate loss and compute gradients}
  $\mathcal{L} \gets \frac{1}{|\mathcal{B}|}\sum_{(\vy_i, \vf_{\text{true}}(\vy_i)) \in \mathcal{B}} \|\tilde{\vf}_\theta(\vy_i;h) - \vf_{\text{true}}(\vy_i)\|^2$\;

  $\nabla_\theta \mathcal{L} \gets \text{Backpropagation}(\mathcal{L}, \theta)$\;

  \tcp{Update parameters}
  $\theta \gets \text{OptimizerStep}(\theta, \nabla_\theta \mathcal{L})$ \tcp*{e.g., Adam}
}

\Return $\theta$\;
\end{algorithm}

The modified-equation derivatives are required only during training.
Simulation applies the original integrator to $\vf_\theta$ at the prescribed timestep $h$.
The cost per simulation step is therefore unchanged for a fixed architecture and implementation.
Computational savings arise when the trained model permits a larger timestep at the required accuracy.
Since the objective depends on $h$, accuracy at other timesteps must be evaluated separately.

\subsection{Controlled Validation: Learning the Double-Well Vector Field}
\label{sec:exp-doublewell}

We test the general construction on a system whose exact dynamics are known.
The state is $\vy=(q,p)$ and the target vector field is
\begin{equation}\label{eq:doublewell-field}
\vf_{\mathrm{true}}(q,p)=\bigl(p,\;q-q^3\bigr),  
\end{equation}
the right-hand side of Hamilton's equations $\dot q=\partial_p H$, $\dot p=-\partial_q H$ for $H(q,p)=p^2/2+q^4/4-q^2/2$.
The potential has two wells at $q=\pm1$ separated by a barrier at $q=0$ with energy $H=0$.
The network learns the full field $\vf_\theta:\R^2\to\R^2$.
Since no Hamiltonian structure is imposed, the limitation of learning only a potential, which we analyse in \Cref{sec:ham-obstruction}, does not apply here.
Training uses the objective~\eqref{eq:ours-loss}, with the modified field computed by Algorithm~\ref{alg:modified-eq} and optimized as in Algorithm~\ref{alg:training-procedure}.

\paragraph{Integrators.}
Simulation uses the explicit midpoint rule
\begin{equation}\label{eq:rk2}
\Phi_h(\vy)=\vy+h\,\vf\bigl(\vy+\tfrac h2\vf(\vy)\bigr),
\end{equation}
a second-order Runge--Kutta method (RK2) with two evaluations of $\vf$ per step.
Its modified field has $\tilde\vf_1=0$ and $\tilde\vf_2=-\tfrac1{24}D^2\vf[\vf,\vf]-\tfrac16 D\vf\,D\vf\,\vf$.
With truncation order $K$, \OursAlg{} matches the modified field through $h^K$, so a perfectly trained model has global order $K+1$.
We train \OursAlg{} with $K=2$ and $K=3$.
The baselines apply RK2 and the classical fourth-order Runge--Kutta method (RK4, four evaluations per step) to the \ClassicalAlg{} field.

\paragraph{Training.}
The training set has $N=4000$ states drawn uniformly from $[-2,2]\times[-1.5,1.5]$, labeled with $\vf_{\mathrm{true}}$.
The network is a multilayer perceptron with two hidden layers of width 64 and $\tanh$ activations, trained in double precision on the full batch.
Pretraining minimizes the \ClassicalAlg{} loss $\|\vf_\theta-\vf_{\mathrm{true}}\|^2$ with Adam followed by L-BFGS.
Each \OursAlg{} model is fine-tuned from the pretrained weights for one pair $(h,K)$.
For a fair budget, the \ClassicalAlg{} baseline continues training with its own loss for the same number of iterations.
We use three training seeds.
Optimizer settings and training curves are given in \Cref{sec:appendix-doublewell-training}.

\paragraph{Evaluation.}
We draw initial states uniformly from $[-1.6,1.6]\times[-1,1]$, keeping only those with $H\in[-0.2,0.4]$, until 64 are accepted.
Forty of them have $H>0$ and cross the barrier, and 24 stay in one well.
Since $H\le0.4$ implies $|q|\le1.62$ and $|p|\le1.14$, every exact trajectory stays inside the training region.
Reference trajectories use an adaptive high-order solver (DOP853) with tolerance $10^{-13}$.
The main metric is the endpoint error $\|\vy_{T/h}-\vy(T)\|$ at $T=20$, summarized by its median over all initial states and training seeds.
Learned fields carry a fitting error that no integrator removes.
We measure it by integrating each \ClassicalAlg{} field with RK4 at $h=10^{-3}$.
Its median is $1.1\times10^{-4}$ for every seed.
Before training \OursAlg{}, we checked that integration error dominates at every reported timestep.
For the true field, the median RK2 error is 26 times this fitting error at $h=0.025$ and $10^4$ times at $h=0.2$ (\Cref{tab:dw-gate}).

\begin{figure}[htbp]
\centering
\includegraphics[width=\textwidth]{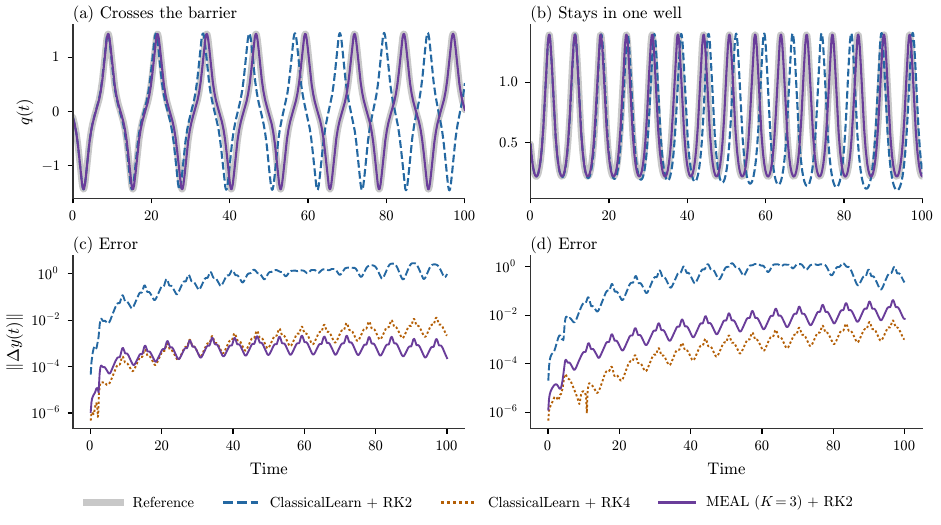}
\caption{Two trajectories at $h=0.1$ for training seed 0: the first initial state in the sample that crosses the barrier and the first that stays in a well.
(a,~b) Position over the full horizon $T=100$; the thick grey line is the reference, and \ClassicalAlg{} with RK4 is omitted because it coincides with the reference at this scale. 
(c,~d) Error over the same horizon.
\ClassicalAlg{} with RK2 drifts out of phase.
\OursAlg{} with $K=3$ uses the same integrator and the same number of evaluations, and its error is comparable to that of \ClassicalAlg{} with RK4, which uses twice as many evaluations: lower on this crossing trajectory and higher on this trajectory that stays in a well, where RK4 is close to the fitting-error floor.}
\label{fig:dw-traj}
\end{figure}

\paragraph{Results.}
\Cref{fig:dw-traj} shows two representative trajectories at $h=0.1$.
With RK2, the \ClassicalAlg{} field loses phase within a few periods.
\OursAlg{} with $K=3$ uses the same integrator and stays close to the reference over $T=100$.

\begin{figure}[htbp]
\centering
\includegraphics[width=\textwidth]{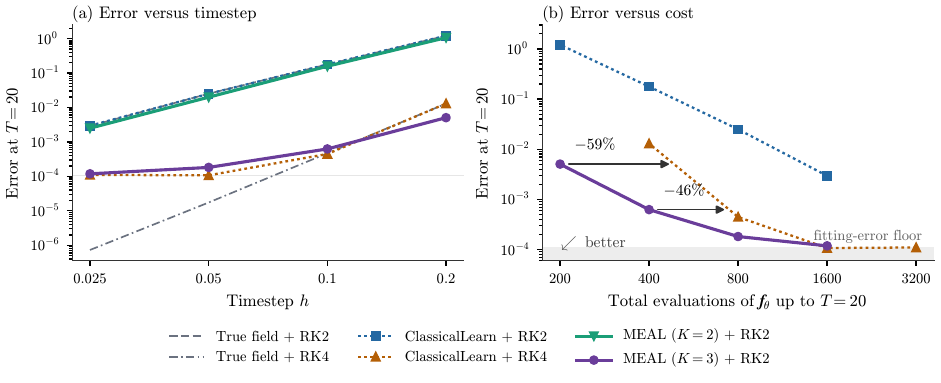}
\caption{Endpoint error at $T=20$, median over 64 initial states and three training seeds. \ClassicalAlg{} is drawn with dotted lines and \OursAlg{} with solid lines.
(a) Error versus timestep.
Grey lines apply RK2 and RK4 to the true field; the RK2 line lies under \ClassicalAlg{} with RK2.
(b) The same errors against the total number of evaluations of $\vf_\theta$ needed to simulate up to $T=20$, which is $2T/h$ for RK2 and $4T/h$ for RK4; \OursAlg{} with $K=2$ is omitted because it coincides with \ClassicalAlg{} with RK2.
Arrows mark the equal-error savings of \OursAlg{} relative to RK4 at $h=0.2$ and $0.1$, and the grey band marks the fitting error of the \ClassicalAlg{} fields.}
\label{fig:dw-conv} 
\end{figure}

\Cref{fig:dw-conv} summarizes all timesteps.
At every $h$, \OursAlg{} with $K=3$ reduces the RK2 error by a factor of 25 to 280 relative to \ClassicalAlg{}.
At the same timestep and with half as many evaluations, it is more accurate than \ClassicalAlg{} with RK4 at $h=0.2$ and within a factor of 1.4 at $h=0.1$.
At equal accuracy, interpolating the RK4 curve linearly in log--log coordinates in \Cref{fig:dw-conv}(b), it uses 59\% and 46\% fewer evaluations than RK4 at $h=0.2$ and $0.1$.
For $h\le0.05$, the RK4 errors are at the fitting-error floor, so the interpolation no longer measures integration cost, and we do not report a saving.

The comparison with RK4 depends on the type of trajectory.
On the 40 trajectories that cross the barrier, the median errors at $h=0.1$ are $\sci{6.9}{-4}$ for \OursAlg{} and $\sci{5.4}{-4}$ for RK4, and at $h=0.2$ \OursAlg{} is 2.5 times more accurate.
On the 24 trajectories that stay in a well, RK4 already reaches the fitting-error floor at $h\le0.1$, with a median of about $\sci{1.4}{-4}$ at $h=0.025$, 0.05, and 0.1.
\OursAlg{} still carries integration error there ($\sci{5.4}{-4}$ at $h=0.1$), so RK4 is about four times more accurate on these trajectories at $h=0.1$.
\Cref{fig:dw-traj}(d) shows such a case.

The improvement does not appear as a higher measured order.
For $h\le0.05$ the error of \OursAlg{} is limited by the fitting floor, and the only pair of timesteps above the floor, $h=0.1$ and $0.2$, gives a slope of 2.8 to 3.3 across seeds.
The fine-tuning budget was fixed in advance, and at $h=0.1$ and $0.2$ the \OursAlg{} training loss was still decreasing when it ended (\Cref{sec:appendix-doublewell-training}), so the errors at these timesteps may not reflect fully converged training.
In this range of $h$, RK2 itself is pre-asymptotic: the true-field slope is 2.9 rather than 2, because the $h^3$ term of its modified field dominates the $h^2$ term (see the paragraph on the choice of $K$).
Replacing the trained network by the analytic truncated inverse $\vf_{\mathrm{true}}-\sum_{k=1}^{3}h^k\tilde\vf_k[\vf_{\mathrm{true}}]$ gives a slope of about 4.9, so the truncation itself is not the limit.
For $h\ge0.05$ the trained model is in fact more accurate than this analytic correction ($6.3\times10^{-4}$ versus $9.6\times10^{-3}$ at $h=0.1$).
A likely reason is that training imposes $\mathcal M_h^{[3]}(\vf_\theta)=\vf_{\mathrm{true}}$ at the training states, whereas the analytic correction satisfies it only up to $O(h^4)$ (\Cref{sec:appendix-doublewell-diagnostics}).

\Cref{tab:dw-long} reports the accumulated error
\begin{equation}\label{eq:accumulated-error}
\Delta t\sum_{j=0}^{1000}|\Delta q|(t_j),\qquad \Delta t\sum_{j=0}^{1000}|\Delta p|(t_j),\qquad t_j=j\,\Delta t,\quad \Delta t=0.1,
\end{equation}
over $T=100$ at $h=0.1$, where $|\Delta q|(t_j)$ and $|\Delta p|(t_j)$ are the absolute errors at the reporting times.
\OursAlg{} with $K=3$ reduces the RK2 error by a factor of about 200 and matches RK4 to within the standard deviation across trajectories.
For one of the three seeds, its mean $q$ error is higher than that of RK4 with the same seed (0.41 versus 0.29).
No trajectory diverged.

\begin{table}[htbp]
\centering
\caption{Accumulated error~\eqref{eq:accumulated-error} over $T=100$ at $h=0.1$: mean (standard deviation) over 64 initial states and three training seeds. Bold marks the lowest error among methods with two evaluations per step; RK4 uses twice as many.}
\label{tab:dw-long}
\begin{tabular}{lccc}
\toprule
Method & Evaluations per step & $q$ error & $p$ error\\
\midrule
\ClassicalAlg{} + RK2 & 2 & 60.0 (29.8) & 47.8 (22.5)\\
\OursAlg{} ($K=2$) + RK2 & 2 & 58.6 (27.0) & 46.7 (19.7)\\
\OursAlg{} ($K=3$) + RK2 & 2 & \textbf{0.29} (0.31) & \textbf{0.29} (0.31)\\
\ClassicalAlg{} + RK4 & 4 & 0.25 (0.17) & 0.23 (0.16)\\
\bottomrule
\end{tabular}
\end{table}

\paragraph{The choice of $K$ matters.}
With $K=2$, \OursAlg{} reduces the error of \ClassicalAlg{} by only 11--20\% at each timestep.
This is a property of the truncation, not of training: the analytic $K=2$ correction gives almost the same error (median endpoint error 0.1566 versus 0.1575 for the trained models at $h=0.1$).
Removing the $h^2$ term leaves the energy error of RK2 essentially unchanged, while the analytic $K=3$ correction reduces it by a factor of 20 at $h=0.1$ (\Cref{tab:dw-inverse}).
Energy errors matter here because a small change in energy alters the period, most strongly near the separatrix; for RK2 on the true field, the median endpoint error at $h=0.1$ is about 4.5 times larger for trajectories that cross the barrier than for those that stay in a well.
An Euler ablation shows the same alternation, with large gains at $K=1$ and $K=3$ and almost none at $K=2$ (\Cref{sec:appendix-doublewell-diagnostics}).
The truncation order should therefore cover the terms that drive the long-time error, not only the leading one.

These comparisons count evaluations of $\vf_\theta$ at simulation time.
Each \OursAlg{} model is trained for one timestep, and the additional training cost is not included.

\FloatBarrier

\section{Hamiltonian Systems and Processed Leapfrog}
\label{sec:method-hamiltonian}
  
In molecular dynamics, the masses and kinetic energy are fixed and only the potential is learned.
This section shows that this restriction matters, and that it can be overcome with a classical modification of leapfrog.
The argument has three steps.
First, the leading error of leapfrog contains a momentum-dependent term (\Cref{sec:ham-splitting}).
Second, no learned potential can cancel this term, so plain leapfrog remains second-order accurate (\Cref{sec:ham-obstruction}).
Third, \emph{processing}, a fixed symplectic change of variables applied once at the start of a simulation and inverted at output times, removes this term and leaves an error that depends on positions only, which a learned potential can absorb (\Cref{sec:ham-processed}).
The resulting \OursAlg{} objective matches a corrected potential gradient against ordinary force labels (\Cref{sec:ham-processed-learning}).
\Cref{sec:exp-md17} evaluates this method on molecular dynamics.

\subsection{Leapfrog and Its Modified Hamiltonian}
\label{sec:ham-splitting}

Consider a separable Hamiltonian system on $\R^d \times \R^d$ with known masses:
\begin{equation}\label{eq:hamiltonian}
H(\vq,\vp) = T(\vp) + V(\vq),
\qquad T(\vp) = \tfrac{1}{2}\,\vp^\top \Minv\vp,
\end{equation}
where $M = \diag(m_1,\dots,m_d)$ is a constant diagonal mass matrix with positive entries and $V:\R^d\to\R$ is the potential energy.
With the state $\vy=(\vq,\vp)$, Hamilton's equations give the vector field
\begin{equation}\label{eq:hamiltonian-vector-field}
\vf(\vq,\vp) = \begin{pmatrix} \partial_{\vp} H \\ -\partial_{\vq} H \end{pmatrix} = \begin{pmatrix} \Minv\vp \\ -\nabla V(\vq) \end{pmatrix}.
\end{equation}

\paragraph{Leapfrog.}
The kinetic and potential parts can each be integrated exactly: a \emph{drift} moves the positions at fixed momenta, and a \emph{kick} moves the momenta at fixed positions,
\begin{equation}\label{eq:drift-kick}
\Dflow{t}(\vq,\vp)=(\vq+t\Minv\vp,\ \vp),
\qquad
\Kflow{t}(\vq,\vp)=(\vq,\ \vp-t\nabla V(\vq)).
\end{equation}
Both maps are symplectic.
The leapfrog (St\"ormer--Verlet) integrator composes them symmetrically, either in kick--drift--kick (KDK) form $\Phi^{\mathrm{KDK}}_h=\Kflow{h/2}\circ\Dflow{h}\circ\Kflow{h/2}$ or in drift--kick--drift (DKD) form $\Phi^{\mathrm{DKD}}_h=\Dflow{h/2}\circ\Kflow{h}\circ\Dflow{h/2}$.
Both forms are explicit, second-order, symplectic, and symmetric, and both require one new force evaluation per step \cite{hairer2006geometric}.

\paragraph{Modified Hamiltonians.}
The modified field of a symplectic integrator (\Cref{def:modified-eq-operator}) is itself Hamiltonian: it is generated by a \emph{modified Hamiltonian} $\tH(\vq,\vp;h)$, a formal power series in $h$ \cite{hairer2006geometric}.
If $\tilde{\vf}^{[K]}$ denotes the Hamiltonian vector field of $\tH$ truncated after $h^K$, then
\begin{equation}\label{eq:modified-hamiltonian-flow-match}
\varphi_{h,\tilde{\vf}^{[K]}}(\vy_0)=\Phi_{h,\vf}(\vy_0)+O(h^{K+2}),
\end{equation}
as in~\eqref{eq:modified-eq-operator}.
For symmetric methods such as KDK and DKD, only even powers of $h$ appear, so the leading correction is of order $h^2$.

This correction is built from three functions.
With the velocity $\vv:=\Minv\vp$, define
\begin{equation}\label{eq:CPS}
\Cfun[V]=\nabla V(\vq)^\top\vv,
\qquad
\Pfun[V]=\vv^\top\nabla^2V(\vq)\,\vv,
\qquad
\Sfun[V]=\nabla V(\vq)^\top\Minv\nabla V(\vq).
\end{equation}
Here $\Cfun$ is the rate of change of $V$ along a drift, $\Pfun$ is a Hessian-weighted kinetic quantity that depends on both positions and momenta, and $\Sfun$ is a squared force that depends on positions only.
With the Poisson bracket $\{F,G\}=\partial_{\vq}F^\top\partial_{\vp}G-\partial_{\vp}F^\top\partial_{\vq}G$, they satisfy $\{V,T\}=\Cfun$, $\{\Cfun,T\}=\Pfun$, and $\{\Cfun,V\}=-\Sfun$.

\begin{lemma}[Leading modified Hamiltonians]\label[lemma]{lem:leapfrog-shadow}
For the separable Hamiltonian~\eqref{eq:hamiltonian},
\begin{align}
\tH_{\mathrm{KDK}} &= T+V+\tfrac{h^2}{24}\big(2\Pfun[V]-\Sfun[V]\big)+O(h^4), \label{eq:modified-H-second-order}\\
\tH_{\mathrm{DKD}} &= T+V+\tfrac{h^2}{24}\big(2\Sfun[V]-\Pfun[V]\big)+O(h^4). \label{eq:modified-H-dkd}
\end{align}
\end{lemma}
The proof uses the symmetric Baker--Campbell--Hausdorff formula and is given in \Cref{sec:appendix-hamiltonian-proofs}; see also \cite{hairer2006geometric,kennedy2013shadow}.

\subsection{Why Learning Only the Potential Is Not Enough}
\label{sec:ham-obstruction}
\label{sec:ham-direct}

In molecular dynamics, the kinetic energy $T(\vp)$ is known, and only the potential is learned.
The learned Hamiltonian is therefore
\begin{equation}\label{eq:learned-hamiltonian}
H_\theta(\vq,\vp) = T(\vp) + V_\theta(\vq).
\end{equation}
Applying the \OursAlg{} objective~\eqref{eq:ours-loss} to leapfrog means matching the modified Hamiltonian vector field of $H_\theta$ to $\vf_{\text{true}}$; the resulting direct objective is written out in \Cref{sec:appendix-ham-direct}.
Both components of the field enter this objective.
For DKD, \Cref{lem:leapfrog-shadow} gives the modified equations
\begin{align}\label{eq:dkd-modified-eqs}
\begin{split}
\dot{\vq} &= \Minv\vp\;\underbrace{-\;\tfrac{h^2}{12}\,\Minv\nabla^2V(\vq)\,\Minv\vp}_{\text{momentum-dependent}}+O(h^4),\\
\dot{\vp} &= -\nabla_{\vq}\Big[V+\tfrac{h^2}{24}\big(2\Sfun[V]-\Pfun[V]\big)\Big]+O(h^4).
\end{split}
\end{align}
The momentum equation can be matched to the true one, $\dot{\vp}=-\nabla V_{\text{true}}$, by adjusting $V$.
The position equation cannot: in the true dynamics it is $\dot{\vq}=\Minv\vp$, whereas the modified position equation contains the momentum-dependent term marked in~\eqref{eq:dkd-modified-eqs}, which comes from $\Pfun$.
The following proposition shows that no learned potential removes this term.

\begin{proposition}[Potential-only limit of leapfrog]\label[proposition]{prop:potential-only-limit}
Let the true dynamics be generated by $H_0=T+V_0$, and let $V_h$ be any family of learned potentials that converges to $V_0$ as $h\to0$ (smoothness assumptions are stated in \Cref{sec:appendix-hamiltonian-proofs}).
For KDK or DKD applied to $T+V_h$, the position component of the modified vector field satisfies
\begin{equation}\label{eq:obstruction-field}
\partial_{\vp}\tH=\Minv\vp+2c_{\Pfun}\,h^2\,\Minv\nabla^2V_0(\vq)\,\Minv\vp+O(h^3),
\end{equation}
where $c_{\Pfun}=\tfrac{1}{12}$ for KDK and $c_{\Pfun}=-\tfrac{1}{24}$ for DKD.
Hence, wherever $\Minv\nabla^2V_0(\vq)\Minv\vp\neq0$, the modified field differs from $\vf_{\text{true}}$ at order $h^2$, whatever the choice of $V_h$, and the simulation is in general only second-order accurate.
\end{proposition}

The proof is given in \Cref{sec:appendix-hamiltonian-proofs}.
The result concerns the integrator rather than the model or the optimizer: when only the potential is learned and leapfrog is used directly, larger models, more data, or longer training cannot make the simulation fourth-order accurate.
For DKD, \Cref{sec:appendix-ham-further} gives stronger forms of this result, which hold for any learned force field, conservative or not, and a criterion for which splittings allow compensation through the potential alone.

\subsection{Processed Leapfrog}
\label{sec:ham-processed}

Instead of changing the splitting, we keep one-force-per-step DKD and remove $\Pfun$ by a change of variables.
Let $\proc$ be a near-identity symplectic map from physical states to auxiliary states.
The \emph{processed} integrator is
\begin{equation}\label{eq:processed-map}
\Psi_h=\proc^{-1}\circ\Phi^{\mathrm{DKD}}_h\circ\proc,
\qquad
\Psi_h^n=\proc^{-1}\circ\big(\Phi^{\mathrm{DKD}}_h\big)^n\circ\proc .
\end{equation}
The second identity holds exactly because intermediate pairs $\proc\circ\proc^{-1}$ cancel.
A simulation therefore preprocesses the initial state once, advances the auxiliary state with ordinary DKD, and applies $\proc^{-1}$ to a copy of the auxiliary state only when a physical output is needed.
This construction is the classical idea of effective order and processing \cite{butcher1969effective,lopezmarcos1996cheap,blanes1999symplectic}, known in celestial mechanics as symplectic correctors \cite{wisdom1996symplectic,mclachlan1996more}; see also \cite[\S1.2]{hairer2009energy}.

Since $\proc$ is symplectic, the modified Hamiltonian of $\Psi_h$ is $\tH_{\mathrm{DKD}}\circ\proc$.
We choose $\proc$ close to the flow of the Hamiltonian $\Cfun$, because composing with this flow converts $\Pfun$ into $\Sfun$.
Let $\varphi^{\Cfun}_\tau$ denote the exact time-$\tau$ flow of $\Cfun[V]$.
For any function $F$, $F\circ\varphi^{\Cfun}_\tau=F+\tau\{F,\Cfun\}+O(\tau^2)$, and $\{T+V,\Cfun\}=\Sfun-\Pfun$.

\begin{lemma}[Processed modified Hamiltonian]\label[lemma]{lem:processed-shadow}
If $\proc=\varphi^{\Cfun}_{-h^2/24}+O(h^4)$, then
\begin{equation}\label{eq:processed-shadow}
\tH_{\mathrm{proc}}=\tH_{\mathrm{DKD}}\circ\proc
=T+V+\tfrac{h^2}{24}\big(2\Sfun-\Pfun\big)-\tfrac{h^2}{24}\big(\Sfun-\Pfun\big)+O(h^4)
=T+V+\tfrac{h^2}{24}\,\Sfun[V]+O(h^4).
\end{equation}
\end{lemma}

In the same form as~\eqref{eq:dkd-modified-eqs}, the modified equations of processed leapfrog are
\begin{align}\label{eq:processed-modified-eqs}
\begin{split}
\dot{\vq} &= \Minv\vp+O(h^4),\\
\dot{\vp} &= -\nabla_{\vq}\Big[V+\underbrace{\tfrac{h^2}{24}\,\Sfun[V]}_{\mathclap{\text{position-only}}}\Big]+O(h^4).
\end{split}
\end{align}
The momentum-dependent term in the position equation has disappeared, and the position equation is exact to $O(h^4)$.
The remaining correction depends on positions only, so subtracting it from the potential cancels it.

\begin{proposition}[Target potential for processed leapfrog]\label[proposition]{prop:processed-target}
Let $V_0$ be the target potential and define
\begin{equation}\label{eq:processed-target}
V^\star_h=V_0-\tfrac{h^2}{24}\,\Sfun[V_0].
\end{equation}
Then the processed integrator~\eqref{eq:processed-map} applied to $T+V^\star_h$ has $\tH_{\mathrm{proc}}=H_0+O(h^4)$.
Its one-step error relative to the exact flow of $H_0$ is $O(h^5)$.
On a bounded time interval along which the numerical and exact solutions remain in a region with uniformly bounded derivatives, the global error in the physical $(\vq,\vp)$ is $O(h^4)$.
\end{proposition}

The proof is given in \Cref{sec:appendix-hamiltonian-proofs}.
The target~\eqref{eq:processed-target} is the modified potential of the Takahashi--Imada method \cite{takahashi1984monte}, and with processing, leapfrog applied to it is known to have effective order four \cite{hairer2009energy}.
The difference lies in how $V^\star_h$ is obtained.
Classical schemes evaluate $\Sfun[V_0]$ and its gradient during simulation \cite{lopezmarcos1997explicit,hairer2009energy}, whereas \OursAlg{} learns $V^\star_h$ directly from ordinary force labels (\Cref{sec:ham-processed-learning}).
A numerical check in \Cref{sec:appendix-hamiltonian-proofs} confirms that both ingredients are needed: processing with the uncorrected potential, or the corrected potential without processing, remains second order.

\begin{figure}[htbp]
\centering
\begin{tikzpicture}[
  font=\small,
  every node/.append style={execute at begin node={\thickmuskip=5mu\relax\medmuskip=4mu\relax}},
  cell/.style={draw=black!45, line width=0.5pt, fill=black!3, rounded corners=1.5pt,
               align=center, inner sep=4pt, minimum height=1.3cm, text width=#1},
  ours/.style={draw=mealcolor, line width=0.9pt, fill=mealcolor!7},
  flow/.style={-{Stealth[length=2mm]}, line width=0.6pt, black!70},
  band/.style={font=\small\bfseries, align=left, anchor=west, inner sep=0pt, text width=2.1cm},
  note/.style={font=\footnotesize},
  fcall/.style={fill=black!55, rounded corners=1pt, minimum width=0.44cm, minimum height=0.38cm,
                inner sep=0pt, text=white, font=\footnotesize},
  count/.style={font=\footnotesize, inner sep=0pt, align=center},
]
\def\xl{0}
\def\xr{15.8}
\def\yt{0}%
\def\yi{-2.4}%
\def\yf{-3.8}%
\def\u{0.5}

\draw[black!70, line width=0.6pt] (\xl, 0.95) -- (\xr, 0.95);
\draw[black!70, line width=0.4pt] (\xl, -1.2) -- (\xr, -1.2);
\draw[black!70, line width=0.6pt] (\xl, -4.5) -- (\xr, -4.5);

\node[band] at (\xl, \yt) {Training\\\textnormal{once per $h$}};
\node[cell=1.9cm, minimum height=1.5cm] (pot) at (3.4, \yt) {Potential\\[2pt] $V_\theta(\vq)$};
\node[cell=5.0cm, minimum height=1.5cm, ours] (cg) at (8.3, \yt)
  {Corrected gradient\\[2pt]
   $\tilde{\vg}_{\theta,h}=\nabla V_\theta+\tfrac{h^2}{12}\nabla^2V_\theta\,M^{-1}\nabla V_\theta$\\[2pt]
   {\footnotesize extra derivatives, training only}};
\node[cell=3.8cm, minimum height=1.5cm] (loss) at (13.72, \yt)
  {Force-only loss\\[2pt] $\|\tilde{\vg}_{\theta,h}(\vq)+\boldsymbol{F}(\vq)\|^2$\\[2pt]
   {\footnotesize DFT or teacher labels}};
\draw[flow] (pot) -- (cg);
\draw[flow] (cg) -- (loss);

\node[band] at (\xl, \yi) {Inference\\\textnormal{trained $V_\theta$}};
\node[band, font=\footnotesize, text width=2.0cm] at (\xl, \yf) {evaluations\\of $\boldsymbol{f}_{\!\theta}$};

\node[cell=1.2cm] (z0)   at (3.05,  \yi) {Start\\[2pt] $\vz_0$\\[1pt] {\footnotesize physical}};
\node[cell=2.3cm] (pre)  at (5.49,  \yi) {Preprocess\\[2pt] $\vx_0=\proc(\vz_0)$\\[1pt] {\footnotesize once}};
\node[cell=3.0cm] (core) at (8.83,  \yi) {DKD step\\[2pt] $\vx_{n+1}=\Phi^{\mathrm{DKD}}_h(\vx_n)$\\[1pt] {\footnotesize every step}};
\node[cell=2.95cm] (post) at (12.4, \yi) {Postprocess\\[2pt] $\vz_n=\proc^{-1}(\vx_n)$\\[1pt] {\footnotesize copy, at outputs}};
\node[cell=1.2cm] (out)  at (15.06, \yi) {Output\\[2pt] $\vz_n$\\[1pt] {\footnotesize physical}};
\draw[flow] (z0) -- (pre);
\draw[flow] (pre) -- (core);
\draw[flow] (core) -- (post);
\draw[flow] (post) -- (out);

\newcommand{\fblocks}[3]{%
  \foreach \k in {1,...,#2}
    \node[fcall] at (#1+\k*\u-\u-#2*\u/2+\u/2, \yf+0.17) {$\boldsymbol{f}_{\!\theta}$};
  \node[count] at (#1, \yf-0.3) {#3};
}
\fblocks{5.49}{4}{4 times}
\fblocks{8.83}{1}{1 time}
\fblocks{12.4}{4}{4 times}
\end{tikzpicture}
\caption{\OursAlg{} with processed leapfrog.
In training, the extra derivatives enter only through the corrected gradient~\eqref{eq:processed-modified-gradient}, which is matched to ordinary force labels; no momenta or label derivatives are needed.
At inference, every stage uses only the ordinary force $-\nabla V_\theta$: each block is one force evaluation, that is, one evaluation of $\vf_\theta$.
The physical initial state is preprocessed once, the auxiliary state advances with ordinary DKD at one evaluation per step, and a copy is postprocessed only at output times, so sparser output lowers the postprocessing cost (\Cref{sec:ham-cost}).}
\label{fig:processed-overview}
\end{figure}
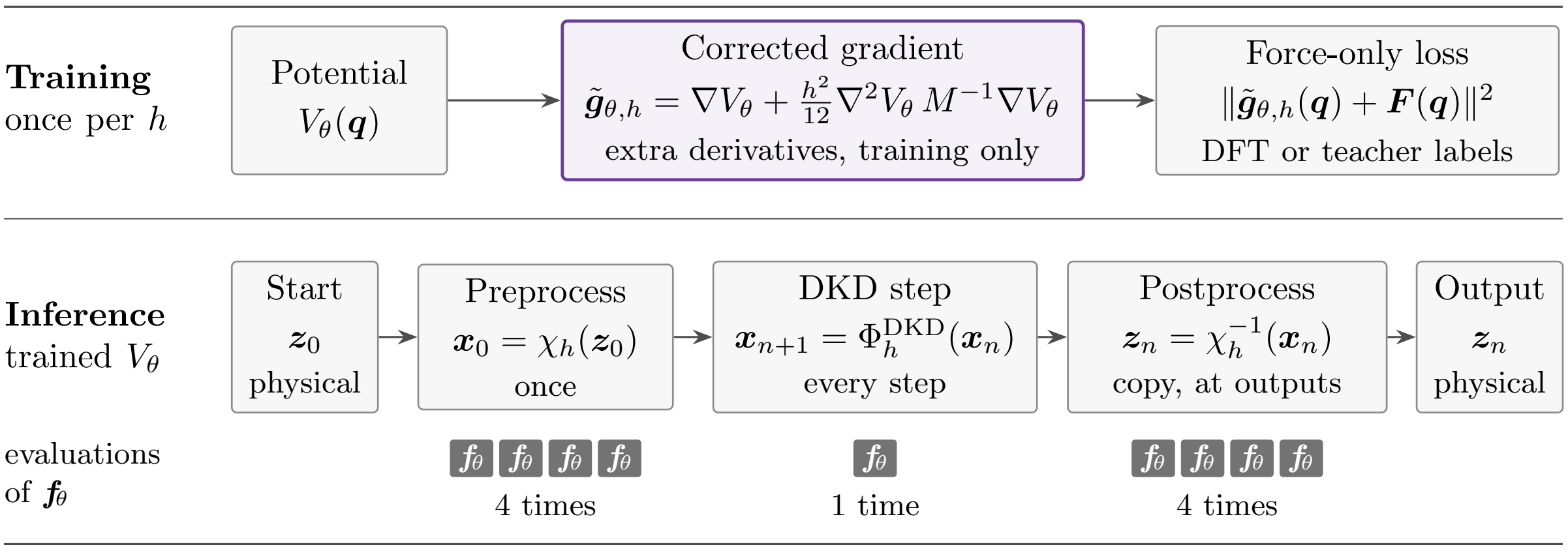

In practice, $\proc^{-1}$ is built from eight drifts and kicks of the same potential (\Cref{sec:appendix-ham-processor}).
All kicks use the ordinary gradient of the learned potential, so preprocessing and each postprocessing step cost four force evaluations, and the processed map is symplectic as a composition of drifts and kicks.
Algorithm~\ref{alg:processed-simulation} summarizes the simulation, and \Cref{fig:processed-overview} shows how training and simulation fit together.

\begin{algorithm}[H]
\caption{Simulation with Processed Leapfrog}\label{alg:processed-simulation}
\KwIn{Learned potential $V_\theta$, physical initial state $\vz_0=(\vq_0,\vp_0)$, timestep $h$, number of steps $N$, output stride $k$ (in steps)}
\KwOut{Physical states at output times}

$\vx \gets \proc(\vz_0)$ \tcp*{preprocess once: 4 force evaluations}
\For{$n = 1$ \KwTo $N$}{
  $\vx \gets \Dflow{h/2}\circ\Kflow{h}\circ\Dflow{h/2}(\vx)$ \tcp*{ordinary DKD with $\nabla V_\theta$}
  \If{$n \bmod k = 0$ \textbf{or} $n = N$}{
    Output $\proc^{-1}(\vx)$ \tcp*{postprocess a copy: 4 force evaluations}
  }
}
\end{algorithm}

\subsection{Learning the Potential for Processed Leapfrog}
\label{sec:ham-processed-learning}

We now apply the \OursAlg{} objective~\eqref{eq:ours-loss} to the processed integrator $\Psi_h$ with $K=2$.
By \Cref{lem:processed-shadow}, the truncated modified field is generated by $T+\tilde V_{\theta,h}$, where
\begin{equation}\label{eq:processed-modified-potential}
\tilde V_{\theta,h}=V_\theta+\tfrac{h^2}{24}\,\Sfun[V_\theta].
\end{equation}
Its momentum derivative is exactly $\Minv\vp$, so the position component of the field residual vanishes identically.
Because $M$ is constant and the Hessian is symmetric, $\nabla\Sfun[V]=2\nabla^2V\,\Minv\nabla V$.
The remaining residual is the difference between the corrected gradient
\begin{equation}\label{eq:processed-modified-gradient}
\tilde{\vg}_{\theta,h}(\vq)=\nabla\tilde V_{\theta,h}(\vq)
=\nabla V_\theta(\vq)+\tfrac{h^2}{12}\,\nabla^2V_\theta(\vq)\,\Minv\nabla V_\theta(\vq)
\end{equation}
and the true potential gradient.
The \OursAlg{} objective for processed leapfrog is therefore
\begin{equation}\label{eq:processed-loss}
\mathcal{L}_{\text{\OursAlg}}(\theta)
=\mathbb{E}_{\vq\sim\mathcal{D}}\Big[\big\|\tilde{\vg}_{\theta,h}(\vq)-\nabla V_{\text{true}}(\vq)\big\|^2\Big]
=\mathbb{E}_{\vq\sim\mathcal{D}}\Big[\big\|\tilde{\vg}_{\theta,h}(\vq)+\boldsymbol{F}_{\text{true}}(\vq)\big\|^2\Big],
\end{equation}
where $\boldsymbol{F}_{\text{true}}=-\nabla V_{\text{true}}$ is the force label.
The target potential~\eqref{eq:processed-target} attains zero residual up to $O(h^4)$.

This objective has four practical consequences.
First, the training data are position--force pairs, the same data used by classical training.
No momenta are sampled.
Second, no derivatives of the labels are required.
The correction is evaluated by computing $\nabla V_\theta$ with the computational graph retained, forming the scalar $\Sfun[V_\theta]$, and differentiating it once more.
This costs one Hessian--vector product per configuration, and backpropagation covers the parameter dependence of both factors.
Third, the labels can be reference forces, such as DFT forces, or forces from a frozen teacher potential.
Fourth, simulation never uses $\tilde{\vg}_{\theta,h}$.
All kicks, including those inside the processor, use the ordinary gradient $\nabla V_\theta$.
In contrast to the direct objective for plain leapfrog, whose $h^2$ position residual cannot be removed, the minimizer of~\eqref{eq:processed-loss} is consistent with fourth-order accuracy of the physical simulation.

\begin{algorithm}[H]
\caption{\OursAlg{} for Processed Leapfrog}\label{alg:hamiltonian-training}
\KwIn{Dataset $\mathcal{D} = \{(\vq_i, \boldsymbol{F}_i)\}_{i=1}^N$ with $\boldsymbol{F}_i=-\nabla V_{\text{true}}(\vq_i)$, timestep $h$, initial parameters $\theta_0$, number of iterations $E$}
\KwOut{Trained potential $V_\theta$}

Initialize $\theta \gets \theta_0$\;

\For{iteration $e = 1$ \KwTo $E$}{
  Sample batch $\mathcal{B} \subseteq \mathcal{D}$\;

  \For{each $(\vq_i, \boldsymbol{F}_i) \in \mathcal{B}$}{
    $\vg_i \gets \nabla V_\theta(\vq_i)$ \tcp*{retain graph}
    $\Sfun_i \gets \vg_i^\top \Minv \vg_i$\;
    $\tilde{\vg}_i \gets \vg_i + \tfrac{h^2}{24}\nabla_{\vq}\Sfun_i$ \tcp*{equals \eqref{eq:processed-modified-gradient}}
  }

  $\mathcal{L} \gets \frac{1}{|\mathcal{B}|}\sum_{i \in \mathcal{B}} \|\tilde{\vg}_i + \boldsymbol{F}_i\|^2$\;

  $\nabla_\theta \mathcal{L} \gets \text{Backpropagation}(\mathcal{L}, \theta)$\;

  $\theta \gets \text{OptimizerStep}(\theta, \nabla_\theta \mathcal{L})$ \tcp*{e.g., Adam}
}

\Return $V_\theta$\;
\end{algorithm}

For systems where pretrained models are available, we initialize $\theta_0$ with pretrained or classically trained weights and fine-tune within the same framework.
The objective depends on $h$, so a checkpoint is trained for one timestep.
The per-molecule normalization used in the molecular experiments is specified in \Cref{sec:exp-md17}.

\subsection{Cost of Processing and Output Frequency}
\label{sec:ham-cost}

\begin{figure}[htbp]
\centering
\includegraphics[width=\textwidth]{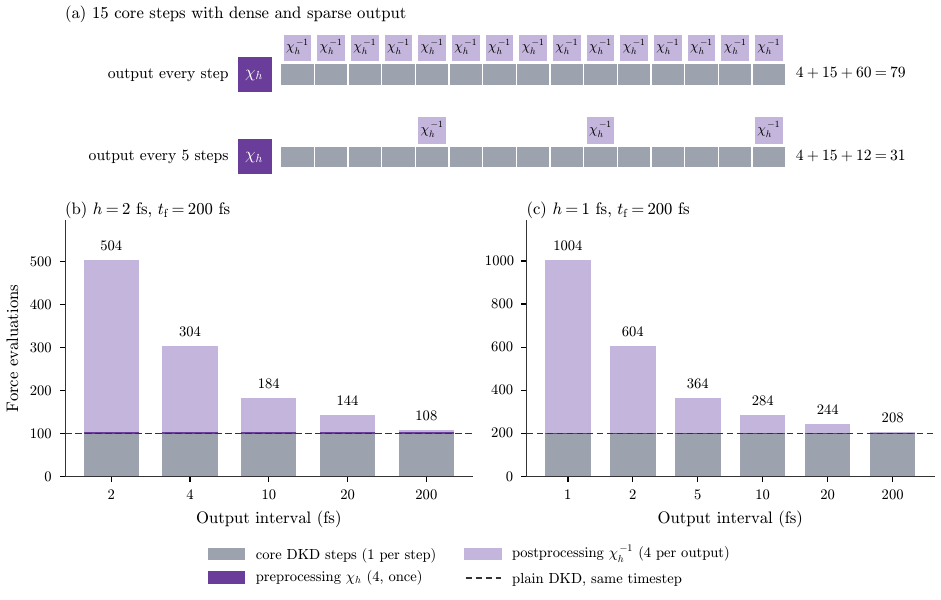}
\caption{Cost of processed leapfrog and the output interval.
(a) Each core DKD step costs one force evaluation, preprocessing $\proc$ costs four once, and each physical output applies $\proc^{-1}$ to a copy of the state at a cost of four; the totals on the right are preprocessing + core steps + postprocessing, so sparse output removes most of the overhead.
(b, c) Force evaluations per trajectory from~\eqref{eq:processed-cost} for $t_{\mathrm{f}}=200$~fs.
The dashed line is plain DKD at the same timestep, which is less accurate; the comparison at equal accuracy is made in \Cref{sec:exp-md17}.}
\label{fig:processed-cost}
\end{figure}

Processing changes the cost per simulation.
Let $t_{\mathrm{f}}=Nh$ be the simulated time and suppose physical output is required every $k$ core steps (the output stride), together with the final state.
Preprocessing costs four force evaluations, each core step costs one, and each of the $\lceil N/k\rceil$ non-initial outputs costs four:
\begin{equation}\label{eq:processed-cost}
N_F=N+4+4\lceil N/k\rceil .
\end{equation}
For comparison, unprocessed DKD at timestep $h_B$ uses $N_B=t_{\mathrm{f}}/h_B$ force evaluations, and Yoshida4, composed of three KDK substeps with cached boundary forces, uses $3N_B+1$.
\Cref{fig:processed-cost} illustrates where the evaluations go.
At $h=2$~fs and $t_{\mathrm{f}}=200$~fs, processed leapfrog uses 504 force evaluations with output every 2~fs and 144 with output every 20~fs.

With output at every step, the total cost is about five times that of the core integration, so processed leapfrog is most useful when physical observables are needed less often than every core step.
The output interval also sets the grid on which errors and failure criteria are observed, and we report it for every timing comparison in \Cref{sec:exp-md17}.

\section{Molecular Dynamics Experiments on rMD17}
\label{sec:experiments}
\label{sec:exp-md17}

We evaluate \OursAlg{} with processed leapfrog on the ten molecules of the revised MD17 (rMD17) dataset.
The experiments address two questions.
First, does the method remove integration error as \Cref{prop:processed-target} predicts?
We isolate this effect in a teacher--student setting, where the reference trajectories are generated by the same potential that supplies the training labels.
Second, does training directly on DFT forces improve accuracy and cost against an independent DFT reference?
Throughout, \ClassicalAlg{} is evaluated with classical leapfrog in DKD form, which we call DKD, and with the fourth-order Yoshida integrator (Yoshida4), using the same weights.

\subsection{Setup}
\label{sec:rmd17-setup}
 
\paragraph{Data and model.}
We use the ten molecules of rMD17 \cite{christensen2020role,christensen2020rmd17}: aspirin, azobenzene, benzene, ethanol, malonaldehyde, naphthalene, paracetamol, salicylic acid, toluene, and uracil.
The dataset recomputes configurations from the original MD17 trajectories \cite{chmiela2017machine} with energy and force labels from ORCA at the PBE/def2-SVP level.
With the official split 01, each molecule has 900 training, 100 validation, and 1,000 test configurations.
A single MACE potential, fine-tuned from the pretrained MACE-OFF23-small model \cite{batatia2022mace,kovacs2025mace}, is shared across the ten molecules and evaluated in double precision.

\paragraph{Models.}
\ClassicalAlg{} is one checkpoint, trained on the rMD17 energies and forces until a preset plateau rule passed, with validation force RMSE $\sci{5.35}{-4}$~Ha/Bohr.
At inference, it is integrated with DKD or with Yoshida4 \cite{yoshida1990construction}, which uses three force evaluations per step.
All \OursAlg{} models are initialized from this checkpoint and trained with the processed objective~\eqref{eq:processed-loss}, normalized per molecule, for one target timestep $h\in\{0.25,0.5,1,2\}$~fs.
We train two families on the same training configurations.
\emph{Teacher--student} models use the forces of the frozen \ClassicalAlg{} checkpoint as labels, and \emph{direct-DFT} models use the original rMD17 DFT forces.
Both families replay the same batches and optimizer settings, and each model receives about 129,000 Adam updates.
Simulation uses processed leapfrog (Algorithm~\ref{alg:processed-simulation}).
The loss normalization and training details are given in \Cref{sec:appendix-rmd17-protocol,sec:appendix-rmd17-training}.

\paragraph{References.}
For the teacher--student experiments, the reference is the exact dynamics of the teacher potential, approximated with Yoshida4 at $0.015625$~fs and checked against a run at $0.03125$~fs.
These experiments use 40 initial conditions for the final test, four per molecule from the test partition, with momenta drawn from the Maxwell--Boltzmann distribution at 500~K, and a separate set of 20 for validation.
For the direct-DFT experiments, the reference consists of 100 independent trajectories, ten per molecule, generated with Psi4 \cite{smith2020psi4} at the same PBE/def2-SVP level and integrated with Yoshida4 at 0.2~fs.
Because the training labels come from ORCA and the reference from Psi4, this comparison also includes differences between the two codes.
The sampling of initial conditions and the reference calculations are described in \Cref{sec:appendix-rmd17-protocol,sec:appendix-rmd17-reference}.

\paragraph{Two settings.}
The two settings differ in what the error measures (\Cref{tab:rmd17-settings}).
In the teacher--student setting, the labels and the reference come from the same potential, so the error is purely integration error.
In the direct-DFT setting, the error also contains the fitting error of the potential and the differences between ORCA and Psi4.

\begin{table}[htbp]
\centering
\small
\caption{The two rMD17 settings.}
\label{tab:rmd17-settings}
\begin{tabular}{>{\raggedright\arraybackslash}p{0.2\textwidth}>{\raggedright\arraybackslash}p{0.34\textwidth}>{\raggedright\arraybackslash}p{0.34\textwidth}}
\toprule
 & Teacher--student & Direct-DFT\\
\midrule
Training labels & Forces of the frozen \ClassicalAlg{} checkpoint (teacher) & DFT forces computed with ORCA (rMD17 labels)\\
Reference & Exact dynamics of the teacher potential (fine-step Yoshida4) & Independent DFT trajectories computed with Psi4\\
Error contains & Integration error only & Integration error, fitting error of the potential, and ORCA--Psi4 differences\\
Question & Does \OursAlg{} remove integration error as predicted? & Does it improve accuracy and cost against a DFT reference?\\
Initial conditions & 40 (and 20 for validation) & 100\\
\bottomrule
\end{tabular}
\end{table}

\paragraph{Metrics.}
All errors compare the physical states at the same physical times, without alignment.
We report the position error in \AA{}, the momentum error in atomic units, and a combined scaled-state error.
With $n_t$ outputs and $d$ Cartesian components, the latter is
\begin{equation}\label{eq:z-rms}
\operatorname{RMS}_z=\left(\frac{1}{2d\,n_t}\sum_{j=1}^{n_t}\sum_{i=1}^{d}\left[\Big(\frac{\Delta q_{ji}}{1\,\mathrm{Bohr}}\Big)^2+\Big(\frac{\Delta p_{ji}}{\sqrt{m_ik_B\cdot500\,\mathrm{K}}}\Big)^2\right]\right)^{1/2},
\end{equation}
which weights a momentum error by the thermal momentum scale at 500~K.
Each RMS is computed per trajectory over 200~fs, with physical output every 2~fs unless stated otherwise, then averaged within each molecule and equally across molecules.
Confidence intervals resample initial conditions within each molecule.
A trajectory \emph{survives} as long as no bond of its initial bond graph exceeds 3~\AA{} and its states and forces stay finite; survival is not a measure of accuracy.
To measure speedup at equal accuracy, we match each \OursAlg{} configuration with the coarsest tested \ClassicalAlg{} timestep that reaches the same accuracy and report the ratio of measured wall times on the same GPU.
The matching is repeated for each output interval.
The survival criterion, the matching rules, and the timing protocol are given in \Cref{sec:appendix-rmd17-protocol,sec:appendix-rmd17-timing}.

\subsection{Teacher--Student: Isolating Integration Error}
\label{sec:rmd17-teacher}

\Cref{tab:teacher-same-step} compares the three methods at equal timesteps against the teacher reference.
\OursAlg{} completes all 40 trajectories at every timestep.
Its scaled-state error is lower than that of \ClassicalAlg{} with DKD by factors of 175, 68, 18, and 2.2 at 0.25, 0.5, 1, and 2~fs.
It is also lower than that of \ClassicalAlg{} with Yoshida4 by factors of 6.8, 10.6, and 11.5 at 0.25, 0.5, and 1~fs, even though Yoshida4 uses three forces per step.
At 2~fs, only 36 of 40 Yoshida4 trajectories complete, so no aggregate error is reported for that cell.

\begin{table}[htbp]
\centering
\small
\caption{Teacher--student accuracy at equal timesteps over 200~fs, on 40 final-test initial conditions.
Errors are against the teacher reference and macro-averaged over molecules.
Bold marks the lowest error at each timestep, and dashes indicate that not all trajectories completed.}
\label{tab:teacher-same-step}
\begin{tabular}{rlrrrr}
\toprule
$h$ (fs) & Method & Completed & $q$ RMS (\AA{}) & $p$ RMS (a.u.) & $z$ RMS\\
\midrule
0.25 & \OursAlg{} & 40/40 & {\boldmath\sci{1.24}{-5}} & {\boldmath\sci{3.63}{-4}} & {\boldmath\sci{9.23}{-5}}\\
     & \ClassicalAlg{} + DKD & 40/40 & \sci{7.77}{-4} & \sci{5.71}{-2} & \sci{1.62}{-2}\\
     & \ClassicalAlg{} + Yoshida4 & 40/40 & \sci{2.94}{-5} & \sci{2.14}{-3} & \sci{6.24}{-4}\\
\midrule
0.5 & \OursAlg{} & 40/40 & {\boldmath\sci{7.20}{-5}} & {\boldmath\sci{3.42}{-3}} & {\boldmath\sci{9.54}{-4}}\\
    & \ClassicalAlg{} + DKD & 40/40 & \sci{3.12}{-3} & \sci{2.30}{-1} & \sci{6.51}{-2}\\
    & \ClassicalAlg{} + Yoshida4 & 40/40 & \sci{4.74}{-4} & \sci{3.46}{-2} & \sci{1.01}{-2}\\
\midrule
1 & \OursAlg{} & 40/40 & {\boldmath\sci{7.69}{-4}} & {\boldmath\sci{4.80}{-2}} & {\boldmath\sci{1.38}{-2}}\\
  & \ClassicalAlg{} + DKD & 40/40 & \sci{1.19}{-2} & \sci{8.90}{-1} & \sci{2.51}{-1}\\
  & \ClassicalAlg{} + Yoshida4 & 40/40 & \sci{7.54}{-3} & \sci{5.50}{-1} & \sci{1.60}{-1}\\
\midrule
2 & \OursAlg{} & 40/40 & {\boldmath\sci{1.05}{-2}} & {\boldmath\sci{7.15}{-1}} & {\boldmath\sci{2.07}{-1}}\\
  & \ClassicalAlg{} + DKD & 40/40 & \sci{2.17}{-2} & \sci{1.80}{0} & \sci{4.47}{-1}\\
  & \ClassicalAlg{} + Yoshida4 & 36/40 & --- & --- & ---\\
\bottomrule
\end{tabular}
\end{table}

\begin{figure}[htbp]
\centering
\includegraphics[width=\textwidth]{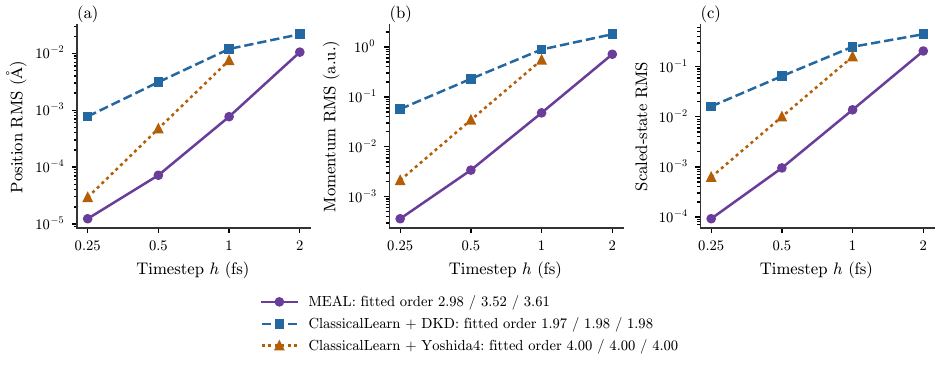}
\caption{Teacher--student convergence: (a) position, (b) momentum, and (c) scaled-state errors against the teacher reference as functions of the timestep, over 200~fs and 40 initial conditions.
Each point on the \OursAlg{} curve is a separate model trained for that timestep, whereas each \ClassicalAlg{} curve evaluates one model at all timesteps.
The legend gives the orders fitted over $h=0.25$, 0.5, and 1~fs, in the order position / momentum / scaled state.
Yoshida4 has no point at 2~fs because not all of its trajectories completed.}
\label{fig:teacher-convergence}
\end{figure}

\paragraph{Convergence order.}
\Cref{fig:teacher-convergence} fits log--log slopes over the three finest timesteps, 0.25, 0.5, and 1~fs.
For \ClassicalAlg{}, the slope describes one model integrated at different timesteps; for \OursAlg{}, each timestep has its own model trained for it, so the slope measures how the error of the method as a whole scales with $h$.
The \ClassicalAlg{} slopes recover the nominal orders of the integrators: 1.98 for DKD and 4.00 for Yoshida4 in the scaled-state error.
For \OursAlg{}, the slopes are 2.98 for position, 3.52 for momentum, and 3.61 for the scaled state, with a 95\% confidence interval of 3.54--3.69 for the last.
Slopes between adjacent timesteps increase with $h$, from 3.37 between 0.25 and 0.5~fs to 3.90 between 1 and 2~fs.
These results are consistent with the fourth-order accuracy predicted by \Cref{prop:processed-target}, but the trained checkpoints do not show verified fourth-order convergence.
A plausible explanation is a residual training error that matters most at the smallest timesteps, where the integration error becomes negligible by comparison.

\begin{figure}[htbp]
\centering
\includegraphics[width=\textwidth]{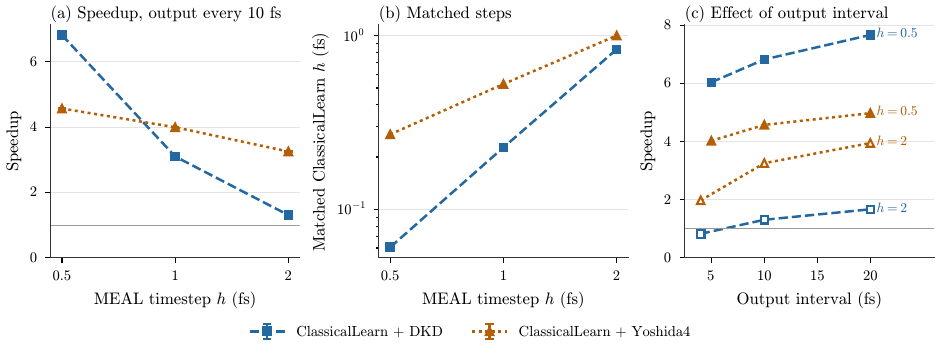}
\caption{Teacher--student speedup at equal accuracy.
(a) Measured speedup with output every 10~fs; error bars are 95\% intervals over initial conditions.
(b) Matched \ClassicalAlg{} timesteps.
(c) Speedup as a function of the output interval, with filled markers for \OursAlg{} at $h=0.5$~fs and open markers for $h=2$~fs.}
\label{fig:teacher-timing}
\end{figure}

\paragraph{Speedup at equal accuracy.}
\Cref{tab:teacher-equal-error} and \Cref{fig:teacher-timing} report measured speedups with physical output every 10~fs.
Against DKD, \OursAlg{} is $6.82\times$ faster at 0.5~fs, $3.10\times$ at 1~fs, and $1.31\times$ at 2~fs.
Against Yoshida4, the speedups are $4.57\times$, $4.00\times$, and $3.25\times$.
The 95\% intervals over initial conditions are within 0.5\% of these values.
The speedup against DKD is largest at small $h$ because DKD then needs a very small step to match the accuracy of \OursAlg{}.
Yoshida4 reaches larger matched steps, but needs three forces per step.
As predicted by~\eqref{eq:processed-cost}, the speedup grows with the output interval: at 2~fs, \OursAlg{} is slower than DKD with output every 4~fs ($0.83\times$) and faster with output every 20~fs ($1.67\times$).
\Cref{tab:teacher-cadence} gives all output intervals.

\begin{table}[htbp]
\centering
\small
\caption{Teacher--student speedup at equal accuracy with physical output every 10~fs, over 40 final-test initial conditions and 200~fs.
The matched step is the coarsest tested classical step whose position, momentum, and scaled-state errors are all at most those of \OursAlg{}.
Force counts are per trajectory.}
\label{tab:teacher-equal-error}
\begin{tabular}{rlrrr}
\toprule
\OursAlg{} $h$ (fs) & Baseline & Matched $h$ (fs) & Forces (\OursAlg{} / classical) & Speedup\\
\midrule
0.5 & DKD & 10/165 & 484 / 3300 & $6.82\times$\\
0.5 & Yoshida4 & 10/37 & 484 / 2221 & $4.57\times$\\
1 & DKD & 10/44 & 284 / 880 & $3.10\times$\\
1 & Yoshida4 & 10/19 & 284 / 1141 & $4.00\times$\\
2 & DKD & 10/12 & 184 / 240 & $1.31\times$\\
2 & Yoshida4 & 10/10 & 184 / 601 & $3.25\times$\\
\bottomrule
\end{tabular}
\end{table}

\paragraph{Timestep specificity.}
Because the objective depends on $h$, we also evaluated each checkpoint at timesteps other than its training timestep (\Cref{sec:appendix-rmd17-cross-h}).
At each of the three evaluated training timesteps, the checkpoint trained for that timestep has the lowest error.
Using a checkpoint at a different timestep increases the scaled-state error by a factor of 2.0 to 451, so a checkpoint should be trained for the timestep at which it will be used.

\subsection{Direct-DFT Training: Accuracy Against an Independent Reference}
\label{sec:rmd17-dft}

\Cref{tab:dft-same-step} compares direct-DFT \OursAlg{} with \ClassicalAlg{} against the Psi4 reference at equal timesteps.
\OursAlg{} has lower paired scaled-state error at all four timesteps.
The reduction is $56\%$ against DKD and $42\%$ against Yoshida4 at 1~fs, and about $50\%$ against both at 2~fs.
At 1~fs, the position errors of the three methods are similar, and most of the difference is in the momenta.
At 2~fs, \OursAlg{} completes all 100 trajectories, DKD completes 99, and Yoshida4 completes 91; each comparison uses the trajectories that both methods complete.
\Cref{sec:appendix-rmd17-extra} gives the position and momentum errors and a graphical version of the table.

\begin{table}[htbp]
\centering
\small
\caption{Direct-DFT \OursAlg{} and \ClassicalAlg{} against the Psi4 reference at equal timesteps, over 100 initial conditions and 200~fs.
Errors are scaled-state RMS on the trajectories that both methods complete; bold marks the lower error in each pair.}
\label{tab:dft-same-step}
\begin{tabular}{lrrrrr}
\toprule
Baseline & $h$ (fs) & Both complete & Classical $z$ RMS & \OursAlg{} $z$ RMS & Change\\
\midrule
DKD & 0.25 & 100/100 & 0.1262 & \textbf{0.1241} & $-1.6\%$\\
Yoshida4 & 0.25 & 100/100 & 0.1257 & \textbf{0.1241} & $-1.2\%$\\
DKD & 0.5 & 100/100 & 0.1417 & \textbf{0.1243} & $-12.3\%$\\
Yoshida4 & 0.5 & 100/100 & 0.1266 & \textbf{0.1243} & $-1.8\%$\\
DKD & 1 & 100/100 & 0.2858 & \textbf{0.1258} & $-56.0\%$\\
Yoshida4 & 1 & 100/100 & 0.2165 & \textbf{0.1258} & $-41.9\%$\\
DKD & 2 & 99/100 & 0.4845 & \textbf{0.2407} & $-50.3\%$\\
Yoshida4 & 2 & 91/100 & 0.4820 & \textbf{0.2360} & $-51.0\%$\\
\bottomrule
\end{tabular}
\end{table}

\paragraph{An error floor at small timesteps.}
Below 1~fs, all methods approach an error near 0.125 that does not decrease with $h$.
The lowest error among all tested classical timesteps is about 0.1255, above the \OursAlg{} errors of 0.1241 and 0.1243 at 0.25 and 0.5~fs, so no classical step matches \OursAlg{} there (\Cref{sec:appendix-rmd17-dft-matching}).
In this regime, the difference from the reference is dominated by the potential and by differences between ORCA and Psi4, not by integration (\Cref{tab:rmd17-settings}).
\ClassicalAlg{} was trained until its plateau rule passed, so its floor is unlikely to be an artifact of undertraining; the roughly 1\% lower floor of \OursAlg{} most likely reflects the potential produced by \OursAlg{} training, which fits DFT forces without an energy term.
Because this difference does not depend on $h$, we report equal-error speedups only at 1 and 2~fs.

\begin{figure}[htbp]
\centering
\includegraphics[width=\textwidth]{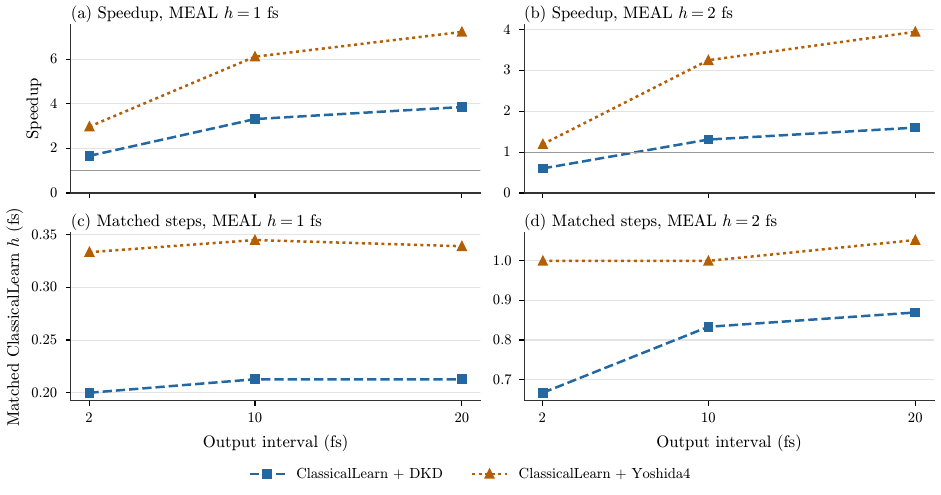}
\caption{Direct-DFT speedup at equal error as a function of the output interval. (a, b) Measured speedup for \OursAlg{} at 1 and 2~fs.
(c, d) Matched \ClassicalAlg{} timesteps.}
\label{fig:dft-timing}
\end{figure}

\paragraph{Speedup at equal accuracy.}
\Cref{fig:dft-timing} reports the measured speedups.
With output every 10~fs, \OursAlg{} at 1~fs is $3.31\times$ faster than DKD and $6.11\times$ faster than Yoshida4, and at 2~fs the speedups are $1.31\times$ and $3.25\times$.
As in the teacher--student experiment, output frequency matters.
With output every 2~fs, \OursAlg{} at 2~fs spends 400 of its 504 force evaluations on postprocessing and is slower than the matched DKD baseline ($0.60\times$).
With output every 20~fs, it needs 144 force evaluations and is faster than both baselines.
\Cref{tab:dft-timing} lists all matched steps and times.

\subsection{Long-Time Survival}
\label{sec:rmd17-survival}

We next test whether the trajectories remain intact over longer horizons.
In the teacher--student setting, all three methods keep all 40 trajectories through 200~ps at 0.25, 0.5, and 1~fs, and continuations at 1~fs keep them all intact to 2,000~ps.
At 2~fs, the methods differ markedly (\Cref{tab:teacher-survival}).
After 200~ps, 19 of 40 \OursAlg{} trajectories survive, compared with one for each classical integrator.
For direct-DFT \OursAlg{}, all 100 trajectories survive to 30~ps at 0.25, 0.5, and 1~fs, and 83 survive at 2~fs; this run has no classical comparison (\Cref{sec:appendix-rmd17-dft-survival}).
Survival curves are given in \Cref{sec:appendix-rmd17-extra}.

\begin{table}[htbp]
\centering
\small
\caption{Teacher--student survival at $h=2$~fs, out of 40 initial conditions. Bold marks the largest number of surviving trajectories.}
\label{tab:teacher-survival}
\begin{tabular}{rrrr}
\toprule
Time (ps) & \OursAlg{} & \ClassicalAlg{} + DKD & \ClassicalAlg{} + Yoshida4\\
\midrule
2 & \textbf{40} & 31 & 20\\
10 & \textbf{37} & 20 & 8\\
30 & \textbf{33} & 14 & 5\\
200 & \textbf{19} & 1 & 1\\
\bottomrule
\end{tabular}
\end{table}

\subsection{Limitations}
\label{sec:rmd17-limitations}

The fitted convergence order of the trained models is about 3.6, not a verified four.
Speedups depend on the output interval: with dense output, processing can make \OursAlg{} slower than a matched DKD baseline.
Below 1~fs, the comparison with the DFT reference is limited by an error floor that integration does not affect.
Each model was trained once, with one seed, on one data split, so variation across training runs is not measured.
Long-horizon survival is reported for the classical baselines only in the teacher--student setting.

\section{Conclusion}
\label{sec:conclusion}

We proposed \OursAlg{}, which moves part of the cost of accurate simulation from inference to training.
Using backward error analysis, \OursAlg{} trains a vector field so that the modified equation of the chosen integrator, rather than the field itself, matches the target dynamics at a prescribed timestep.
The additional derivatives are computed only during training, so a low-order integrator can be used at inference while approaching the accuracy of a higher-order method.
We developed a general construction based on automatic differentiation and a specialization to Hamiltonian systems.
When only the potential is learned, as in molecular dynamics, the choice of integrator determines what training can achieve: plain leapfrog leaves a momentum-dependent error that no potential can cancel, whereas processed leapfrog removes it, so that a potential trained on ordinary force labels can target fourth-order accuracy.

In our experiments, on a double-well system, a second-order Runge--Kutta method trained with \OursAlg{} is comparable in accuracy to classical fourth-order Runge--Kutta at half the number of field evaluations.
On rMD17, processed leapfrog with \OursAlg{} raises the convergence order of a second-order integrator toward four and is faster than both classical leapfrog and a fourth-order integrator at equal accuracy, both against a teacher potential and against independent DFT trajectories.

Future work includes processors and splittings that permit higher-order compensation, cheaper postprocessing for dense output, training across multiple timesteps, and reducing the cost of the derivative computations during training.

\section*{Code Availability}
Instructions and reference material for applying \OursAlg{} with processed leapfrog, packaged as an agent skill, are available at \url{https://fhat.dev/methods/processed-dkd-meal/}.

\section*{Acknowledgments}
This project is supported by the National Research Foundation, Singapore, under its AI Singapore Programme (AISG Award No: AISG3-RP-2022-028).
This research is supported by the National Research Foundation, Singapore, under the NRF fellowship (project No.\ NRF-NRFF13-2021-0005).
The computational work for this article was fully performed on resources of the National Supercomputing Centre, Singapore (\url{https://www.nscc.sg}).

\FloatBarrier
\bibliographystyle{alpha}
\bibliography{source/references}

\newcommand{\etalchar}[1]{$^{#1}$}
\begin{thebibliography}{HLGWR15}

\bibitem[And83]{andersen1983rattle}
Hans~C Andersen.
\newblock Rattle: A “velocity” version of the shake algorithm for molecular
  dynamics calculations.
\newblock {\em Journal of Computational Physics}, 52(1):24--34, 1983.

\bibitem[BCKC25]{bigi2025flashmd}
Filippo Bigi, Sanggyu Chong, Agustinus Kristiadi, and Michele Ceriotti.
\newblock Flashmd: long-stride, universal prediction of molecular dynamics.
\newblock In {\em Advances in Neural Information Processing Systems}, 2025.

\bibitem[BCM08]{blanes2008splitting}
Sergio Blanes, Fernando Casas, and Ander Murua.
\newblock Splitting and composition methods in the numerical integration of
  differential equations.
\newblock {\em Bolet{\'\i}n de la Sociedad Espa{\~n}ola de Matem{\'a}tica
  Aplicada}, 45:89--145, 2008.

\bibitem[BCR99]{blanes1999symplectic}
Sergio Blanes, Fernando Casas, and Jos{\'e} Ros.
\newblock Symplectic integration with processing: a general study.
\newblock {\em SIAM Journal on Scientific Computing}, 21(2):711--727, 1999.

\bibitem[BKS{\etalchar{+}}22]{batatia2022mace}
Ilyes Batatia, David~P Kovacs, Gregor Simm, Christoph Ortner, and G{\'a}bor
  Cs{\'a}nyi.
\newblock Mace: Higher order equivariant message passing neural networks for
  fast and accurate force fields.
\newblock {\em Advances in Neural Information Processing Systems},
  35:11423--11436, 2022.

\bibitem[BMS{\etalchar{+}}22]{batzner2022nequip}
Simon Batzner, Albert Musaelian, Lixin Sun, Mario Geiger, Jonathan~P Mailoa,
  Mordechai Kornbluth, Nicola Molinari, Tess~E Smidt, and Boris Kozinsky.
\newblock E (3)-equivariant graph neural networks for data-efficient and
  accurate interatomic potentials.
\newblock {\em Nature Communications}, 13(1):2453, 2022.

\bibitem[BSC25]{bigi2025learning}
Filippo Bigi, Johannes Spies, and Michele Ceriotti.
\newblock Learning the action for long-time-step simulations of molecular
  dynamics.
\newblock {\em arXiv preprint arXiv:2508.01068}, 2025.

\bibitem[BSHHB19]{bar2019learning}
Yohai Bar-Sinai, Stephan Hoyer, Jason Hickey, and Michael~P Brenner.
\newblock Learning data-driven discretizations for partial differential
  equations.
\newblock {\em Proceedings of the National Academy of Sciences},
  116(31):15344--15349, 2019.

\bibitem[But69]{butcher1969effective}
John~C. Butcher.
\newblock The effective order of {R}unge--{K}utta methods.
\newblock In {\em Conference on the Numerical Solution of Differential
  Equations}, volume 109 of {\em Lecture Notes in Mathematics}, pages 133--139.
  Springer, 1969.

\bibitem[CC05]{chin2005forward}
Siu~A. Chin and C.~R. Chen.
\newblock Forward symplectic integrators for solving gravitational few-body
  problems.
\newblock {\em Celestial Mechanics and Dynamical Astronomy}, 91:301--322, 2005.

\bibitem[Chi97]{chin1997symplectic}
Siu~A. Chin.
\newblock Symplectic integrators from composite operator factorizations.
\newblock {\em Physics Letters A}, 226(6):344--348, 1997.

\bibitem[Chi04]{chin2004quantum}
Siu~A. Chin.
\newblock Quantum statistical calculations and symplectic corrector algorithms.
\newblock {\em Physical Review E}, 69(4):046118, 2004.

\bibitem[CHV07]{chartier2007numerical}
Philippe Chartier, Ernst Hairer, and Gilles Vilmart.
\newblock Numerical integrators based on modified differential equations.
\newblock {\em Mathematics of Computation}, 76(260):1941--1953, 2007.

\bibitem[Cie11]{cieslinski2011exact}
Jan~L Cie{\'s}li{\'n}ski.
\newblock On the exact discretization of the classical harmonic oscillator
  equation.
\newblock {\em Journal of Difference Equations and Applications},
  17(11):1673--1694, 2011.

\bibitem[CTS{\etalchar{+}}17]{chmiela2017machine}
Stefan Chmiela, Alexandre Tkatchenko, Huziel~E Sauceda, Igor Poltavsky,
  Kristof~T Sch{\"u}tt, and Klaus-Robert M{\"u}ller.
\newblock Machine learning of accurate energy-conserving molecular force
  fields.
\newblock {\em Science Advances}, 3(5):e1603015, 2017.

\bibitem[CvL20a]{christensen2020role}
Anders~S Christensen and O~Anatole von Lilienfeld.
\newblock On the role of gradients for machine learning of molecular energies
  and forces.
\newblock {\em Machine Learning: Science and Technology}, 1(4):045018, 2020.

\bibitem[CvL20b]{christensen2020rmd17}
Anders~S Christensen and O~Anatole von Lilienfeld.
\newblock Revised {MD17} dataset ({rMD17}).
\newblock Dataset, 2020.

\bibitem[DBCC98]{dellago1998transition}
Christoph Dellago, Peter~G Bolhuis, F{\'e}lix~S Csajka, and David Chandler.
\newblock Transition path sampling and the calculation of rate constants.
\newblock {\em The Journal of Chemical Physics}, 108(5):1964--1977, 1998.

\bibitem[DMG{\etalchar{+}}24]{doncevic2024r2n2}
Danimir~T. Doncevic, Alexander Mitsos, Yue Guo, Qianxiao Li, Felix Dietrich,
  Manuel Dahmen, and Ioannis~G. Kevrekidis.
\newblock A recursively recurrent neural network ({R2N2}) architecture for
  learning iterative algorithms.
\newblock {\em SIAM J. Sci. Comput.}, 46(2):A719--A743, 2024.

\bibitem[DZJ{\etalchar{+}}23]{deng2023chgnet}
Bowen Deng, Peichen Zhong, KyuJung Jun, Janosh Riebesell, Kevin Han,
  Christopher~J Bartel, and Gerbrand Ceder.
\newblock Chgnet as a pretrained universal neural network potential for
  charge-informed atomistic modelling.
\newblock {\em Nature Machine Intelligence}, 5(9):1031--1041, 2023.

\bibitem[Eir93]{eirola1993aspects}
Timo Eirola.
\newblock Aspects of backward error analysis of numerical odes.
\newblock {\em Journal of Computational and Applied Mathematics},
  45(1-2):65--73, 1993.

\bibitem[Fen84]{feng1984on}
Kang Feng.
\newblock On difference schemes and symplectic geometry.
\newblock In {\em Proceedings of the 5th International Symposium on
  Differential Geometry and Differential Equations, August 1984 Beijing,
  {China}}, pages 42--58. Science Press, Beijing, 1984.

\bibitem[Fen86]{feng1986difference}
Kang Feng.
\newblock Difference schemes for {H}amiltonian formalism and symplectic
  geometry.
\newblock {\em Journal of Computational Mathematics}, 4(3):279--289, 1986.

\bibitem[Fen91]{feng1991formal}
Kang Feng.
\newblock Formal power series and numerical algorithms for dynamical systems.
\newblock In {\em Proceedings of the International Conference on Scientific
  Computation, Hangzhou, China, Series on Appl. Math. Singapore: World
  Scientific}, volume~1, pages 28--35, 1991.

\bibitem[Fen93]{feng1993formal}
Kang Feng.
\newblock Formal dynamical systems and numerical algorithms.
\newblock {\em SERIES ON APPLIED MATHEMATICS}, 4:1--10, 1993.

\bibitem[FWW{\etalchar{+}}23]{fu2023forces}
Xiang Fu, Zhenghao Wu, Wujie Wang, Tian Xie, Sinan Keten, Rafael
  Gomez-Bombarelli, and Tommi Jaakkola.
\newblock Forces are not enough: Benchmark and critical evaluation for machine
  learning force fields with molecular simulations.
\newblock {\em Transactions on Machine Learning Research}, 2023.

\bibitem[GDB{\etalchar{+}}22]{guo2022personalized}
Yue Guo, Felix Dietrich, Tom Bertalan, Danimir~T. Doncevic, Manuel Dahmen,
  Ioannis~G. Kevrekidis, and Qianxiao Li.
\newblock Personalized algorithm generation: A case study in learning {ODE}
  integrators.
\newblock {\em SIAM J. Sci. Comput.}, 44(4):A2470--A2496, 2022.

\bibitem[HCDF26]{han2026smooth}
Kevin Han, Haolin Cong, Bowen Deng, and Amir~Barati Farimani.
\newblock Smooth dynamic cutoffs for machine learning interatomic potentials.
\newblock {\em arXiv preprint arXiv:2601.21147}, 2026.

\bibitem[HLGWR15]{hopkins2015long}
Chad~W Hopkins, Scott Le~Grand, Ross~C Walker, and Adrian~E Roitberg.
\newblock Long-time-step molecular dynamics through hydrogen mass
  repartitioning.
\newblock {\em Journal of Chemical Theory and Computation}, 11(4):1864--1874,
  2015.

\bibitem[HLW06]{hairer2006geometric}
Ernst Hairer, Christian Lubich, and Gerhard Wanner.
\newblock {\em Geometric Numerical Integration: Structure-Preserving Algorithms
  for Ordinary Differential Equations}, volume~31 of {\em Springer Series in
  Computational Mathematics}.
\newblock Springer, Berlin, 2 edition, 2006.

\bibitem[HMS09]{hairer2009energy}
Ernst Hairer, Robert~I. McLachlan, and Robert~D. Skeel.
\newblock On energy conservation of the simplified {T}akahashi--{I}mada method.
\newblock {\em ESAIM: Mathematical Modelling and Numerical Analysis},
  43(4):631--644, 2009.

\bibitem[Ise09]{iserles2009first}
Arieh Iserles.
\newblock {\em A first course in the numerical analysis of differential
  equations}.
\newblock Number~44. Cambridge university press, 2009.

\bibitem[KMB{\etalchar{+}}25]{kovacs2025mace}
D{\'a}vid~P{\'e}ter Kov{\'a}cs, J~Harry Moore, Nicholas~J Browning, Ilyes
  Batatia, Joshua~T Horton, Yixuan Pu, Venkat Kapil, William~C Witt,
  Ioan-Bogdan Magdau, Daniel~J Cole, et~al.
\newblock Mace-off: Short-range transferable machine learning force fields for
  organic molecules.
\newblock {\em Journal of the American Chemical Society}, 147(21):17598--17611,
  2025.

\bibitem[KSC13]{kennedy2013shadow}
A.~D. Kennedy, P.~J. Silva, and M.~A. Clark.
\newblock Shadow {H}amiltonians, {P}oisson brackets, and gauge theories.
\newblock {\em Physical Review D}, 87(3):034511, 2013.

\bibitem[LMSSS96]{lopezmarcos1996cheap}
M.~A. L{\'o}pez-Marcos, J.~M. Sanz-Serna, and Robert~D. Skeel.
\newblock Cheap enhancement of symplectic integrators.
\newblock In D.~F. Griffiths and G.~A. Watson, editors, {\em Numerical Analysis
  1995}, volume 344 of {\em Pitman Research Notes in Mathematics Series}, pages
  107--122. Longman, Harlow, 1996.

\bibitem[LMSSS97]{lopezmarcos1997explicit}
M.~A. L{\'o}pez-Marcos, J.~M. Sanz-Serna, and Robert~D. Skeel.
\newblock Explicit symplectic integrators using {H}essian--vector products.
\newblock {\em SIAM Journal on Scientific Computing}, 18(1):223--238, 1997.

\bibitem[LP02]{laio2002escaping}
Alessandro Laio and Michele Parrinello.
\newblock Escaping free-energy minima.
\newblock {\em Proceedings of the National Academy of Sciences},
  99(20):12562--12566, 2002.

\bibitem[McL96]{mclachlan1996more}
Robert~I. McLachlan.
\newblock More on symplectic correctors.
\newblock In Jerrold~E. Marsden, George~W. Patrick, and William~F. Shadwick,
  editors, {\em Integration Algorithms and Classical Mechanics}, volume~10 of
  {\em Fields Institute Communications}, pages 141--149. American Mathematical
  Society, Providence, RI, 1996.

\bibitem[MW01]{marsden2001discrete}
Jerrold~E Marsden and Matthew West.
\newblock Discrete mechanics and variational integrators.
\newblock {\em Acta Numerica}, 10:357--514, 2001.

\bibitem[RCB77]{ryckaert1977numerical}
Jean-Paul Ryckaert, Giovanni Ciccotti, and Herman~JC Berendsen.
\newblock Numerical integration of the cartesian equations of motion of a
  system with constraints: molecular dynamics of n-alkanes.
\newblock {\em Journal of Computational Physics}, 23(3):327--341, 1977.

\bibitem[Rei99]{reich1999backward}
Sebastian Reich.
\newblock Backward error analysis for numerical integrators.
\newblock {\em SIAM Journal on Numerical Analysis}, 36(5):1549--1570, 1999.

\bibitem[SBS{\etalchar{+}}20]{smith2020psi4}
Daniel G~A Smith, Lori~A Burns, Andrew~C Simmonett, Robert~M Parrish, Matthew~C
  Schieber, Raimondas Galvelis, Peter Kraus, Holger Kruse, Roberto Di~Remigio,
  Asem Alenaizan, Andrew~M James, Susi Lehtola, Jonathon~P Misiewicz,
  Maximilian Scheurer, Robert~A Shaw, Jeffrey~B Schriber, Yi~Xie, Zachary~L
  Glick, Dominic~A Sirianni, Joseph~Senan O'Brien, Jonathan~M Waldrop, Ashutosh
  Kumar, Edward~G Hohenstein, Benjamin~P Pritchard, Bernard~R Brooks, Henry~F
  Schaefer, Alexander~Yu Sokolov, Konrad Patkowski, A~Eugene DePrince,
  U{\u{g}}ur Bozkaya, Rollin~A King, Francesco~A Evangelista, Justin~M Turney,
  T~Daniel Crawford, and C~David Sherrill.
\newblock {PSI4} 1.4: Open-source software for high-throughput quantum
  chemistry.
\newblock {\em The Journal of Chemical Physics}, 152(18):184108, 2020.

\bibitem[SKSF{\etalchar{+}}17]{schutt2018schnet}
Kristof Sch{\"u}tt, Pieter-Jan Kindermans, Huziel~Enoc Sauceda~Felix, Stefan
  Chmiela, Alexandre Tkatchenko, and Klaus-Robert M{\"u}ller.
\newblock Schnet: A continuous-filter convolutional neural network for modeling
  quantum interactions.
\newblock {\em Advances in Neural Information Processing Systems}, 30, 2017.

\bibitem[SS92]{sanz1992symplectic}
Jesus~M Sanz-Serna.
\newblock Symplectic integrators for hamiltonian problems: an overview.
\newblock {\em Acta Numerica}, 1:243--286, 1992.

\bibitem[TI84]{takahashi1984monte}
Minoru Takahashi and Masatoshi Imada.
\newblock {M}onte {C}arlo calculation of quantum systems. {II}. {H}igher order
  correction.
\newblock {\em Journal of the Physical Society of Japan}, 53(11):3765--3769,
  1984.

\bibitem[Vot97]{voter1997hyperdynamics}
Arthur~F Voter.
\newblock Hyperdynamics: Accelerated molecular dynamics of infrequent events.
\newblock {\em Physical Review Letters}, 78(20):3908, 1997.

\bibitem[Vot98]{voter1998parallel}
Arthur~F Voter.
\newblock Parallel replica method for dynamics of infrequent events.
\newblock {\em Physical Review B}, 57(22):R13985, 1998.

\bibitem[WHT96]{wisdom1996symplectic}
Jack Wisdom, Matthew Holman, and Jihad Touma.
\newblock Symplectic correctors.
\newblock In Jerrold~E. Marsden, George~W. Patrick, and William~F. Shadwick,
  editors, {\em Integration Algorithms and Classical Mechanics}, volume~10 of
  {\em Fields Institute Communications}, pages 217--244. American Mathematical
  Society, Providence, RI, 1996.

\bibitem[Yos90]{yoshida1990construction}
Haruo Yoshida.
\newblock Construction of higher order symplectic integrators.
\newblock {\em Physics Letters A}, 150(5-7):262--268, 1990.

\bibitem[ZBZ{\etalchar{+}}24]{zhu2024implementation}
Aiqing Zhu, Tom Bertalan, Beibei Zhu, Yifa Tang, and Ioannis~G Kevrekidis.
\newblock Implementation and (inverse modified) error analysis for implicitly
  templated ode-nets.
\newblock {\em SIAM Journal on Applied Dynamical Systems}, 23(4):2643--2669,
  2024.

\bibitem[ZGW21]{zheng2021learning}
Tianze Zheng, Weihao Gao, and Chong Wang.
\newblock Learning large-time-step molecular dynamics with graph neural
  networks.
\newblock {\em arXiv preprint arXiv:2111.15176}, 2021.

\bibitem[ZHW{\etalchar{+}}18]{zhang2018deepmd}
Linfeng Zhang, Jiequn Han, Han Wang, Roberto Car, and Weinan E.
\newblock Deep potential molecular dynamics: a scalable model with the accuracy
  of quantum mechanics.
\newblock {\em Physical Review Letters}, 120(14):143001, 2018.

\bibitem[ZJZT22]{zhu2022numerical}
Aiqing Zhu, Pengzhan Jin, Beibei Zhu, and Yifa Tang.
\newblock On numerical integration in neural ordinary differential equations.
\newblock In {\em International Conference on Machine Learning}, pages
  27527--27547. PMLR, 2022.

\bibitem[ZWT24]{zhu2024error}
Aiqing Zhu, Sidi Wu, and Yifa Tang.
\newblock Error analysis based on inverse modified differential equations for
  discovery of dynamics using linear multistep methods and deep learning.
\newblock {\em SIAM Journal on Numerical Analysis}, 62(5):2087--2120, 2024.

\end{thebibliography}

\clearpage
\appendix

\newpage
\section{Appendix}

This appendix collects the theoretical derivations and proofs, algorithmic and baseline details, and supplementary experimental analyses that support the main text.

\subsection{Proof of \texorpdfstring{\Cref{prop:recursion}}{Proposition~\ref{prop:recursion}}: Recursive Isolation}
\label{sec:appendix-recursion-proof}

Recall from \Cref{sec:computing-modified-eq} that the recursion formula~\eqref{eq:recursion-formula} requires analyzing the \emph{flow coefficients} $\valpha_{k, \vf}$, which arise from the Taylor expansion of the exact continuous flow in the step size:
\begin{equation}\label{eq:flow-expansion-app}
\varphi_{h, \vf}(\vy) = \vy + \sum_{k=1}^{\infty} h^k \valpha_{k, \vf}(\vy).
\end{equation}
These differ from the \emph{integrator coefficients} $\widehat{\valpha}_{k, \vf}$, which arise from the discrete map expansion $\Phi_{h,\vf}(\vy) = \vy + \sum_{k=1}^{\infty} h^k \widehat{\valpha}_{k, \vf}(\vy)$.
The proof isolates the linear contribution of $\tilde{\vf}_k$ to $\valpha_{k+1, \tilde{\vf}}$, which leads directly to the recursion formula~\eqref{eq:recursion-formula}.
For notational simplicity, we drop the $\theta$ subscript throughout this proof.

\begin{proof}
Write the full modified field as
\begin{equation}\label{eq:field-decomposition-app}
\tilde{\vf}(\vy;h) = \tilde{\vg}^{(k-1)}(\vy;h) + h^k\tilde{\vf}_k(\vy) + h^{k+1}\tilde{\vf}_{k+1}(\vy) + \cdots,
\end{equation}
where $\tilde{\vg}^{(k-1)}(\vy;h) := \sum_{j=0}^{k-1} h^j \tilde{\vf}_j(\vy)$ contains only terms up to $h^{k-1}$.

Let $\vy(t,h)$ denote the solution to $\dot{\vy}=\tilde{\vf}(\vy;h)$ with initial condition $\vy(0,h)=\vy_0$.
The Taylor expansion in time yields
\begin{equation}\label{eq:time-expansion}
\vy(t,h) = \vy_0 + \sum_{m\geq 1}\frac{t^m}{m!}\,\vbeta_m(\vy_0,h),
\end{equation}
where $\vbeta_m(\vy,h) = \partial_t^m \vy(t,h)\big|_{t=0}$ are the time derivatives of the solution.
The Lie derivative sequence $\{\vbeta_m\}_{m\geq 1}$ satisfies the recurrence $\vbeta_1 = \tilde{\vf}$ and $\vbeta_{m+1} = J_{\vbeta_m}\tilde{\vf}$, where $J_{\vbeta_m} = \frac{\partial \vbeta_m}{\partial \vy}$ is the Jacobian.

\textbf{Step 1: Decompose the Lie derivative sequence.}
For the Lie derivative sequence $\{\vbeta_m\}_{m\geq 1}$ defined above, we have:
\begin{align}
\vbeta_1 &= \tilde{\vg}^{(k-1)} + h^k\tilde{\vf}_k + O(h^{k+1}), \label{eq:T1-decomp-app}\\
\vbeta_2 &= J_{\vbeta_1}\tilde{\vf} = J_{\tilde{\vg}^{(k-1)}}\tilde{\vg}^{(k-1)} + h^k(J_{\tilde{\vg}^{(k-1)}}\tilde{\vf}_k + J_{\tilde{\vf}_k}\tilde{\vg}^{(k-1)}) + O(h^{k+1}), \label{eq:T2-decomp-app}
\end{align}
where $J_{\tilde{\vf}_k} = \frac{\partial \tilde{\vf}_k}{\partial \vy}$ is independent of $h$ (since $\tilde{\vf}_k(\vy)$ has no explicit $h$-dependence).

For general $m$, we proceed by induction.
Suppose
\begin{equation}\label{eq:Tm-form-app}
\vbeta_m = \vbeta_m^{[k]} + h^k \vbeta_m^{[k+1]} + O(h^{k+1}),
\end{equation}
where $\vbeta_m^{[k]}$ depends only on $\{\tilde{\vf}_j\}_{j=0}^{k-1}$ (computable from $\tilde{\vg}^{(k-1)}$) and $\vbeta_m^{[k+1]}$ is linear in $\tilde{\vf}_k$.
Then
\begin{align}
\vbeta_{m+1} &= J_{\vbeta_m}\tilde{\vf} \nonumber\\
&= J_{\vbeta_m^{[k]} + h^k\vbeta_m^{[k+1]}}(\tilde{\vg}^{(k-1)} + h^k\tilde{\vf}_k) + O(h^{k+1}) \nonumber\\
&= J_{\vbeta_m^{[k]}}\tilde{\vg}^{(k-1)} + h^k(J_{\vbeta_m^{[k]}}\tilde{\vf}_k + J_{\vbeta_m^{[k+1]}}\tilde{\vg}^{(k-1)}) + O(h^{k+1}). \label{eq:Tm1-induction-app}
\end{align}
Thus, the decomposition~\eqref{eq:Tm-form-app} holds for all $m$ by induction.

\textbf{Step 2: Isolate the coefficient of $h^{k+1}$.}
Expanding \eqref{eq:time-expansion} in $h$ and setting $t=h$, the coefficient of $h^{k+1}$ is
\begin{equation}\label{eq:Dk1-expansion-app}
\valpha_{k+1, \tilde{\vf}} = \sum_{m=1}^{k+1} \frac{1}{m!\,(k+1-m)!}\,\partial_h^{k+1-m}\vbeta_m(\vy,h)\Big|_{h=0}.
\end{equation}

Using~\eqref{eq:Tm-form-app}, we expand each term.
For $m=1$:
\begin{align}
\vbeta_1 &= \tilde{\vg}^{(k-1)} + h^k\tilde{\vf}_k + O(h^{k+1}), \nonumber\\
\partial_h^{k}\vbeta_1\big|_{h=0} &= k!\,\tilde{\vf}_k, \label{eq:T1-kth-deriv-app}
\end{align}
since $\tilde{\vg}^{(k-1)} = \sum_{j=0}^{k-1} h^j\tilde{\vf}_j$ has $\partial_h^k\tilde{\vg}^{(k-1)}\big|_{h=0} = 0$.

For $m\geq 2$, since $k+1-m < k$, the $h^k$ term in $\vbeta_m$ does not contribute:
\begin{equation}\label{eq:Tm-deriv-higher-app}
\partial_h^{k+1-m}\vbeta_m\big|_{h=0} = \partial_h^{k+1-m}\vbeta_m^{[k]}\big|_{h=0}, \qquad m\geq 2.
\end{equation}

\textbf{Step 3: Separate the linear contribution.}
Substituting into~\eqref{eq:Dk1-expansion-app}:
\begin{align}
\valpha_{k+1, \tilde{\vf}} &= \frac{1}{1!\,k!}\cdot k!\,\tilde{\vf}_k + \sum_{m=2}^{k+1} \frac{1}{m!\,(k+1-m)!}\,\partial_h^{k+1-m}\vbeta_m^{[k]}\big|_{h=0} \nonumber\\
&= \tilde{\vf}_k + \valpha_{k+1, \tilde{\vg}^{(k-1)}}. \label{eq:linear-separation-app}
\end{align}
The second equality holds because, by~\eqref{eq:Tm1-induction-app} and $\vbeta_1^{[k]}=\tilde{\vg}^{(k-1)}$, the sequence $\{\vbeta_m^{[k]}\}$ is the Lie-derivative sequence of $\tilde{\vg}^{(k-1)}$, and the $m=1$ term of $\valpha_{k+1,\tilde{\vg}^{(k-1)}}$ vanishes because $\partial_h^k\tilde{\vg}^{(k-1)}|_{h=0}=0$.

\textbf{Step 4: Apply the matching condition.}
From the matching condition $\valpha_{k+1, \tilde{\vf}} = \widehat{\valpha}_{k+1}$, we have
\[
\tilde{\vf}_k + \valpha_{k+1, \tilde{\vg}^{(k-1)}} = \widehat{\valpha}_{k+1},
\]
which rearranges to the recursion formula~\eqref{eq:recursion-formula}:
\[
\tilde{\vf}_k = \widehat{\valpha}_{k+1} - \valpha_{k+1, \tilde{\vg}^{(k-1)}}.
\]
\end{proof}

\subsection{Algorithm for Computing Modified Equation Coefficients}
\label{sec:appendix-algorithm}

The recursion formula~\eqref{eq:recursion-formula} from \Cref{prop:recursion} shows that each modified equation coefficient $\tilde{\vf}_{k,\theta}$ can be computed from previously determined coefficients.
Algorithm~\ref{alg:modified-eq} gives the general automatic-differentiation-based implementation of this procedure.
At each order, it evaluates the integrator coefficient $\widehat{\valpha}_{k+1, \vf_\theta}$ by differentiating the discrete map $\Phi_{h, \vf_\theta}$ with respect to $h$, and the flow coefficient $\valpha_{k+1, \tilde{\vg}_\theta^{(k-1)}}$ by double Taylor expansion of the exact flow $\varphi_{h, \tilde{\vg}_\theta^{(k-1)}}$ in time and $h$.
This provides a general implementation that avoids hand-derived integrator-specific formulas.
Computing the field coefficients through $\tilde{\vf}_{K,\theta}$ requires map coefficients through $\widehat{\valpha}_{K+1,\vf_\theta}$.
This explains the $K+1$ limit in the first loop: the resulting field truncation matches the map through $h^{K+1}$ and leaves a one-step remainder of $O(h^{K+2})$.

\begin{algorithm}[H]
\caption{General Recursive Algorithm for Modified Equation Coefficients}\label{alg:modified-eq}
\KwIn{Integrator map $\Phi_h:\R^d\to\R^d$, learned vector field $\vf_\theta:\R^d\to\R^d$, maximum order $K\in\mathbb{N}$, evaluation point $\vy\in\R^d$}
\KwOut{Modified equation coefficients $\{\tilde{\vf}_{k,\theta}(\vy)\}_{k=0}^{K}$}

\tcp{Phase 1: Extract integrator coefficients}
\For{$k = 1$ \KwTo $K+1$}{
  $\widehat{\valpha}_k(\vy) \gets \frac{1}{k!}\,\partial_h^{k}\Phi_{h, \vf_\theta}(\vy)\Big|_{h=0}$ \tcp*{Differentiate integrator w.r.t.\ $h$}
}

\tcp{Phase 2: Recursive computation of $\{\tilde{\vf}_{k,\theta}\}$}
$\tilde{\vf}_{0,\theta}(\vy) \gets \vf_\theta(\vy)$ \tcp*{Initialize with learned field}

\For{$k = 1$ \KwTo $K$}{
  \tcp{Construct truncated modified field from known terms}
  $\tilde{\vg}_\theta^{(k-1)}(\vy;h) \gets \sum_{j=0}^{k-1} h^j \tilde{\vf}_{j,\theta}(\vy)$\;

  \tcp{Compute Lie derivative sequence}
  $\vbeta_1(\vy,h) \gets \tilde{\vg}_\theta^{(k-1)}(\vy;h)$\;
  \For{$m = 1$ \KwTo $k$}{
    $\vbeta_{m+1}(\vy,h) \gets J_{\vbeta_m}(\vy,h)\,\tilde{\vg}_\theta^{(k-1)}(\vy;h)$ \tcp*{Lie derivative}
  }

  \tcp{Evaluate $h$-derivatives at $h=0$}
  \For{$m = 1$ \KwTo $k+1$}{
    $\vtau_m^{(k+1-m)} \gets \partial_h^{k+1-m}\vbeta_m(\vy,h)\Big|_{h=0}$ \tcp*{Differentiate w.r.t.\ $h$}
  }

  \tcp{Assemble flow coefficient via double expansion}
  $\valpha_{k+1}(\vy) \gets \sum_{m=1}^{k+1} \frac{1}{m!\,(k+1-m)!}\,\vtau_m^{(k+1-m)}$\;

  \tcp{Apply recursion to extract $\tilde{\vf}_{k,\theta}$}
  $\tilde{\vf}_{k,\theta}(\vy) \gets \widehat{\valpha}_{k+1}(\vy) - \valpha_{k+1}(\vy)$\;
}

\Return $\{\tilde{\vf}_{0,\theta}(\vy), \tilde{\vf}_{1,\theta}(\vy), \ldots, \tilde{\vf}_{K,\theta}(\vy)\}$\;
\end{algorithm}

In the Hamiltonian setting studied in the main text, this general procedure is replaced by the closed-form modified-Hamiltonian specialization in \Cref{sec:method-hamiltonian}.

\subsection{Low-Order Modified Equation Formulas}
\label{sec:appendix-low-order}

For reference, we now instantiate \Cref{prop:recursion} to obtain explicit formulas for the first two correction terms.
As above, we drop the $\theta$ subscript for notational simplicity.

\subsubsection{First-Order Correction}

\begin{proposition}[First-order correction]\label[proposition]{prop:F1-app}
The first-order modified equation coefficient is
\begin{equation}\label{eq:F1-formula-app}
\tilde{\vf}_1 = \widehat{\valpha}_2 - \tfrac{1}{2}J_{\tilde{\vf}_0}\tilde{\vf}_0,
\end{equation}
where $J_{\tilde{\vf}_0} = \frac{\partial \tilde{\vf}_0}{\partial \vy}$ is the Jacobian of the original vector field (recall that $\tilde{\vf}_0 = \vf$ is the learned field).
\end{proposition}

\begin{proof}
Set $\tilde{\vg}^{(0)} = \tilde{\vf}_0$.
The Lie derivative sequence is $\vbeta_1 = \tilde{\vf}_0$ and $\vbeta_2 = J_{\tilde{\vf}_0}\tilde{\vf}_0$.
Since $\tilde{\vg}^{(0)}$ is independent of $h$, all $h$-derivatives vanish.
By~\eqref{eq:Dk1-expansion-app}:
\begin{align*}
\valpha_{2, \tilde{\vg}^{(0)}} &= \sum_{m=1}^{2} \frac{1}{m!\,(2-m)!}\,\partial_h^{2-m}\vbeta_m\big|_{h=0} \\
&= \frac{1}{1!\,1!}\,\partial_h\vbeta_1\big|_{h=0} + \frac{1}{2!\,0!}\,\vbeta_2\big|_{h=0} \\
&= 0 + \frac{1}{2}J_{\tilde{\vf}_0}\tilde{\vf}_0.
\end{align*}
Applying~\eqref{eq:recursion-formula} yields~\eqref{eq:F1-formula-app}.
\end{proof}

\subsubsection{Second-Order Correction}

\begin{proposition}[Second-order correction]\label[proposition]{prop:F2-app}
The second-order modified equation coefficient is
\begin{equation}\label{eq:F2-formula-app}
\tilde{\vf}_2 = \widehat{\valpha}_3 - \tfrac{1}{2}(J_{\tilde{\vf}_1}\tilde{\vf}_0 + J_{\tilde{\vf}_0}\tilde{\vf}_1) - \tfrac{1}{6}\,J_{\vbeta_{2, \tilde{\vg}^{(0)}}}\tilde{\vf}_0,
\end{equation}
where $\vbeta_{2, \tilde{\vg}^{(0)}} = J_{\tilde{\vf}_0}\tilde{\vf}_0$ is the second-order Lie derivative.
\end{proposition}

\begin{proof}
Set $\tilde{\vg}^{(1)} = \tilde{\vf}_0 + h\tilde{\vf}_1$.
The Lie derivative sequence is $\vbeta_1 = \tilde{\vg}^{(1)}$, $\vbeta_2 = J_{\tilde{\vg}^{(1)}}\tilde{\vg}^{(1)}$, $\vbeta_3 = J_{\vbeta_2}\tilde{\vg}^{(1)}$.

Evaluating derivatives:
\begin{align*}
\vbeta_1\big|_{h=0} &= \tilde{\vf}_0, \quad \partial_h\vbeta_1\big|_{h=0} = \tilde{\vf}_1, \quad \partial_h^2\vbeta_1\big|_{h=0} = 0, \\
\vbeta_2\big|_{h=0} &= J_{\tilde{\vf}_0}\tilde{\vf}_0, \\
\partial_h\vbeta_2\big|_{h=0} &= J_{\tilde{\vf}_1}\tilde{\vf}_0 + J_{\tilde{\vf}_0}\tilde{\vf}_1, \\
\vbeta_3\big|_{h=0} &= J_{\vbeta_{2, \tilde{\vg}^{(0)}}}\tilde{\vf}_0.
\end{align*}

Assembling $\valpha_{3, \tilde{\vg}^{(1)}}$:
\begin{align*}
\valpha_{3, \tilde{\vg}^{(1)}} &= \sum_{m=1}^{3}\frac{1}{m!\,(3-m)!}\,\partial_h^{3-m}\vbeta_m\big|_{h=0} \\
&= 0 + \tfrac{1}{2}(J_{\tilde{\vf}_1}\tilde{\vf}_0 + J_{\tilde{\vf}_0}\tilde{\vf}_1) + \tfrac{1}{6}J_{\vbeta_{2, \tilde{\vg}^{(0)}}}\tilde{\vf}_0.
\end{align*}
Applying~\eqref{eq:recursion-formula} completes the proof.
\end{proof}

\subsection{Additional Material for the Hamiltonian Specialization}
\label{sec:appendix-ham-extra}

\paragraph{Leapfrog in KDK form and the DKD trapezoid identity.}
\label{sec:appendix-ham-leapfrog}
Written out, one KDK step reads
\begin{align}
\vp_{n+\frac{1}{2}} &= \vp_n - \tfrac{h}{2}\,\nabla V(\vq_n), \label{eq:leapfrog-1}\\
\vq_{n+1} &= \vq_n + h\,\Minv\vp_{n+\frac{1}{2}}, \label{eq:leapfrog-2}\\
\vp_{n+1} &= \vp_{n+\frac{1}{2}} - \tfrac{h}{2}\,\nabla V(\vq_{n+1}). \label{eq:leapfrog-3}
\end{align}
In DKD, the two half drifts use the momenta before and after the kick.
Hence, for any force used in the kick,
\begin{equation}\label{eq:dkd-trapezoid}
\vq_{n+1}-\vq_n=\tfrac{h}{2}\,\Minv(\vp_n+\vp_{n+1}).
\end{equation}

\paragraph{Direct modified-Hamiltonian matching.}
\label{sec:appendix-ham-direct}
In expanded form, the KDK modified Hamiltonian~\eqref{eq:modified-H-second-order} of the learned Hamiltonian~\eqref{eq:learned-hamiltonian} truncated after $h^2$ is
\begin{equation}\label{eq:modified-H-theta}
\tH^{(2)}_\theta(\vq,\vp;h) = \tfrac{1}{2}\vp^\top \Minv\vp + V_\theta(\vq)
+ \tfrac{h^2}{24}\Big(2\,\vv^\top \nabla^2 V_\theta(\vq)\,\vv - \nabla V_\theta(\vq)^\top \Minv\nabla V_\theta(\vq)\Big),
\end{equation}
with partial derivatives
\begin{align}
\partial_{\vp}\tH^{(2)}_\theta &= \Minv\vp + \tfrac{h^2}{6}\,\Minv\nabla^2 V_\theta(\vq)\,\Minv\vp, \label{eq:dH-dp}\\
\partial_{\vq}\tH^{(2)}_\theta &= \nabla V_\theta(\vq) + \tfrac{h^2}{24}\Big(2\,\nabla\big[\vv^\top\nabla^2 V_\theta(\vq)\,\vv\big] - 2\,\nabla^2 V_\theta(\vq)\,\Minv\nabla V_\theta(\vq)\Big). \label{eq:dH-dq}
\end{align}
The modified vector field is $\tilde{\vf}_\theta=(\partial_{\vp}\tH^{(2)}_\theta,\,-\partial_{\vq}\tH^{(2)}_\theta)$, and matching it to the true dynamics gives the direct objective
\begin{align}\label{eq:hamiltonian-ours-loss}
\begin{split}
\mathcal{L}_{\text{\OursAlg}}^{\mathrm{direct}}(\theta) &= \mathbb{E}_{(\vq,\vp)\sim\mathcal{D}}\Big[\|\tilde{\vf}_\theta((\vq,\vp);h) - \vf_{\text{true}}(\vq,\vp)\|^2\Big]\\
&= \mathbb{E}_{(\vq,\vp)\sim\mathcal{D}}\Big[\|\nabla_{(\vq,\vp)}\tH^{(2)}_\theta(\vq,\vp;h) - \nabla_{(\vq,\vp)} H_{\text{true}}(\vq,\vp)\|^2\Big],
\end{split}
\end{align}
where $\nabla_{(\vq,\vp)} H := ({\partial_{\vq} H}^\top, {\partial_{\vp} H}^\top)^\top$ and $\nabla_{(\vq,\vp)} H_{\text{true}} = ({\nabla V_{\text{true}}(\vq)}^\top, {\Minv\vp}^\top)^\top$.
The two lines are equal because a Hamiltonian vector field is its gradient with the $\vq$ and $\vp$ blocks swapped and one sign changed, which does not change the Euclidean norm.
This objective requires position--momentum samples.
Its position component~\eqref{eq:dH-dp} adds a Hessian-dependent correction to the known velocity $\Minv\vp$, which no choice of potential can remove (\Cref{prop:potential-only-limit}).
The objective can still reduce the leading error, but it trades between components that cannot all be matched.

\paragraph{Further results for DKD.}
\label{sec:appendix-ham-further}
For DKD, the obstruction of \Cref{prop:potential-only-limit} holds in a stronger form.

\begin{proposition}[Potential-only limit for DKD]\label[proposition]{prop:dkd-obstruction}
Let the true dynamics be generated by $H_0=T+V_0$.
\begin{enumerate}[label=(\roman*),leftmargin=2em]
\item For DKD with an arbitrary force in the kick, the one-step errors $\boldsymbol{e}_{\vq}=\vq_1-\vq(h)$ and $\boldsymbol{e}_{\vp}=\vp_1-\vp(h)$ from $(\vq_0,\vp_0)$ satisfy
\begin{equation}\label{eq:obstruction-local}
\boldsymbol{e}_{\vq}-\tfrac{h}{2}\Minv\boldsymbol{e}_{\vp}
=-\tfrac{h^3}{12}\,\Minv\nabla^2V_0(\vq_0)\,\Minv\vp_0+O(h^4).
\end{equation}
\item On a fixed interval $[0,t_{\mathrm{f}}]$ with $t_{\mathrm{f}}=Nh$, if the DKD momentum errors are $O(h^4)$ at all grid points, uniformly in $n$, then the position error at the final time is
\begin{equation}\label{eq:obstruction-global}
\vq_N-\vq(t_{\mathrm{f}})=\tfrac{h^2}{12}\,\Minv\big[\dot{\vp}(t_{\mathrm{f}})-\dot{\vp}(0)\big]+O(h^4).
\end{equation}
Thus the full-state error cannot be $O(h^4)$ uniformly on the grid unless the true force is constant along the trajectory.
\end{enumerate}
\end{proposition}
Because of the exact identity~\eqref{eq:dkd-trapezoid}, part~(i) holds for any learned force field, conservative or not.
Adding a learned kinetic correction $T_2(\vp)$ would require $\nabla^2T_2$ to equal a multiple of $\Minv\nabla^2V_0(\vq)\Minv$, which depends on $\vq$ unless the Hessian is constant.

\begin{remark}[Which leading errors a potential can absorb]\label[remark]{rem:order-criterion}
Suppose all terms below order $h^r$ have been cancelled and the remaining modified-Hamiltonian term is $h^rE_r(\vq,\vp)$.
Adding $h^rU_r(\vq)$ to the potential changes this term to $h^r(E_r+U_r)$.
Its Hamiltonian vector field vanishes only if $\partial_{\vp}E_r=0$, in which case $U_r=-E_r$ up to a constant.
The nominal order of an integrator and the feasibility of potential-only compensation are therefore separate properties.
For KDK and DKD, $E_2$ contains $\Pfun$ and fails this test.
Other splittings can pass it.
For example, the symmetric five-stage splitting $\Dflow{ah}\circ\Kflow{h/2}\circ\Dflow{(1-2a)h}\circ\Kflow{h/2}\circ\Dflow{ah}$ with $a=\tfrac12(1-1/\sqrt3)$ has no $\Pfun$ term at order $h^2$ and leaves $\tfrac{(2-\sqrt3)h^2}{24}\Sfun$, at the cost of two forces per step.
These are the drift coefficients of algorithm 4B \cite[\S III]{chin2005forward}, which goes back to \cite{chin1997symplectic}.
In 4B itself, the kicks use a corrected potential that contains a squared-force term.
Here both kicks use the plain potential, and the remaining position-only term can be absorbed by a learned potential instead.
Similarly, a fourth-order method such as Yoshida4 needs no compensation at order $h^2$; compensating it to sixth order would require its $h^4$ term to be momentum-free.
\end{remark}

\paragraph{Construction of the processor.}
\label{sec:appendix-ham-processor}
The processor is built from drifts and kicks of the same potential, following the four-factor commutators of Chin \cite[\S V]{chin2004quantum}.
References differ in the direction of the conjugation, and the signs and order below follow our DKD derivation.
For $s\in\R$, let $R_s=\Kflow{-s}\circ\Dflow{-s}\circ\Kflow{s}\circ\Dflow{s}$, so that $\Dflow{s}$ acts first.
This group commutator satisfies $R_s=\varphi^{\Cfun}_{s^2}+O(s^3)$.
In the symmetric product $R_{-s}\circ R_s$, the $s^3$ terms cancel.
With $s=|h|/\sqrt{48}$, we use the postprocessor
\begin{equation}\label{eq:postprocessor}
\proc^{-1}=R_{-s}\circ R_s=\varphi^{\Cfun}_{h^2/24}+O(h^4),
\end{equation}
which applies the eight shears $\Dflow{s},\Kflow{s},\Dflow{-s},\Kflow{-s},\Dflow{-s},\Kflow{-s},\Dflow{s},\Kflow{s}$ in this order.
The preprocessor $\proc$ is its exact inverse, obtained by reversing the order and negating each duration.
Because the processor depends on $|h|$ and DKD is symmetric, $\Psi_{-h}=\Psi_h^{-1}$.
The proof of~\eqref{eq:postprocessor} is given in \Cref{sec:appendix-hamiltonian-proofs}.

\subsection{Proofs for the Hamiltonian Specialization}
\label{sec:appendix-hamiltonian-proofs}

\paragraph{Lie operators.}
For a smooth function $F(\vq,\vp)$, define the operator $L_F G=\{G,F\}$.
Along the flow of a Hamiltonian $H$, $\tfrac{d}{dt}G(\vq(t),\vp(t))=L_HG$, so the exact time-$t$ flow acts on observables as $e^{tL_H}$.
The Jacobi identity gives $[L_F,L_G]=L_{\{G,F\}}$.
Composition of maps reverses the order of the corresponding operator exponentials.
For the symmetric compositions used below, this reversal leaves the product unchanged.
For the group commutator $R_s$ in the explicit processor, the reversal fixes the sign of its leading term.

\paragraph{Proof of \Cref{lem:leapfrog-shadow}.}
Let $X=L_T$ and $Y=L_V$.
DKD corresponds to $e^{hX/2}e^{hY}e^{hX/2}$.
The symmetric Baker--Campbell--Hausdorff formula gives
\[
\log\big(e^{hX/2}e^{hY}e^{hX/2}\big)
=h(X+Y)+h^3\Big(-\tfrac{1}{24}[X,[X,Y]]+\tfrac{1}{12}[Y,[Y,X]]\Big)+O(h^5).
\]
Using $\{V,T\}=\Cfun$, $\{\Cfun,T\}=\Pfun$, and $\{\Cfun,V\}=-\Sfun$, we obtain $[X,Y]=L_{\Cfun}$, $[X,[X,Y]]=L_{\Pfun}$, and $[Y,[Y,X]]=-[L_V,L_{\Cfun}]=-L_{\{\Cfun,V\}}=L_{\Sfun}$.
Thus the logarithm equals $hL_{\tH_{\mathrm{DKD}}}+O(h^5)$ with $\tH_{\mathrm{DKD}}=T+V+h^2(-\Pfun/24+\Sfun/12)$, which is~\eqref{eq:modified-H-dkd}.
Exchanging the roles of $X$ and $Y$ gives $\tH_{\mathrm{KDK}}=T+V+h^2(\Pfun/12-\Sfun/24)$, which is~\eqref{eq:modified-H-second-order}.
\hfill$\square$

\paragraph{Proof of \Cref{prop:potential-only-limit}.}
We assume that the potentials $V_h$ are smooth, that their derivatives through third order differ from those of $V_0$ by $O(h)$, locally uniformly, and that their higher derivatives are bounded locally uniformly in $h$.
Applying \Cref{lem:leapfrog-shadow} to $T+V_h$ gives $\tH=T+V_h+h^2\big(c_{\Pfun}\Pfun[V_h]+c_{\Sfun}\Sfun[V_h]\big)+O(h^4)$, with $c_{\Sfun}=-\tfrac{1}{24}$ for KDK and $c_{\Sfun}=\tfrac{1}{12}$ for DKD.
Only $\Pfun$ depends on $\vp$, and $\partial_{\vp}\Pfun[V]=2\Minv\nabla^2V\Minv\vp$.
Since $\nabla^2V_h=\nabla^2V_0+O(h)$, we obtain~\eqref{eq:obstruction-field}.
The position component of $\vf_{\text{true}}$ is $\Minv\vp$, so the difference is $2c_{\Pfun}h^2\Minv\nabla^2V_0\Minv\vp+O(h^3)$.
A nonzero $O(h^2)$ difference in the modified field gives a local error of order $h^3$ and hence, in general, a global error of order $h^2$.
\hfill$\square$

\paragraph{Proof of \Cref{prop:dkd-obstruction}.}
(i) Write $\vg_0=\nabla V_0(\vq_0)$ and $B_0=\nabla^2V_0(\vq_0)$.
Along the exact flow of $H_0$,
\begin{align*}
\vq(h)&=\vq_0+h\Minv\vp_0-\tfrac{h^2}{2}\Minv\vg_0-\tfrac{h^3}{6}\Minv B_0\Minv\vp_0+O(h^4),\\
\vp(h)&=\vp_0-h\vg_0-\tfrac{h^2}{2}B_0\Minv\vp_0+O(h^3).
\end{align*}
Hence $\vq(h)-\vq_0-\tfrac{h}{2}\Minv(\vp_0+\vp(h))=\tfrac{h^3}{12}\Minv B_0\Minv\vp_0+O(h^4)$.
The numerical step satisfies the same relation with zero right-hand side by~\eqref{eq:dkd-trapezoid}, for any force used in the kick.
Subtracting the two relations gives~\eqref{eq:obstruction-local}.

(ii) Let $\boldsymbol{E}_{\vq,n}$ and $\boldsymbol{E}_{\vp,n}$ denote global errors at $t_n=nh$, with zero initial error.
Expanding the trapezoidal rule for $\int_{t_n}^{t_{n+1}}\Minv\vp\,dt$ about the midpoint $t_{n+1/2}$ gives
\[
\vq(t_{n+1})-\vq(t_n)-\tfrac{h}{2}\Minv\big(\vp(t_n)+\vp(t_{n+1})\big)=-\tfrac{h^3}{12}\Minv\ddot{\vp}(t_{n+1/2})+O(h^5).
\]
Subtracting this from~\eqref{eq:dkd-trapezoid} gives
\[
\boldsymbol{E}_{\vq,n+1}-\boldsymbol{E}_{\vq,n}=\tfrac{h}{2}\Minv\big(\boldsymbol{E}_{\vp,n}+\boldsymbol{E}_{\vp,n+1}\big)+\tfrac{h^3}{12}\Minv\ddot{\vp}(t_{n+1/2})+O(h^5).
\]
Summing over $n=0,\dots,N-1$ with $Nh=t_{\mathrm{f}}$, the momentum terms contribute $O(h^4)$ by assumption, and the midpoint rule gives $h\sum_n\ddot{\vp}(t_{n+1/2})=\dot{\vp}(t_{\mathrm{f}})-\dot{\vp}(0)+O(h^2)$.
This yields~\eqref{eq:obstruction-global}.
If the full-state error were $O(h^4)$ at every grid time, the same argument applied at each grid time would give $\dot{\vp}(t)-\dot{\vp}(0)=O(h^2)$; letting $h\to0$ with $t\in[0,t_{\mathrm{f}}]$ kept on the grid forces $\dot{\vp}(t)=\dot{\vp}(0)$, so the true force would be constant along the trajectory.
\hfill$\square$

\paragraph{Proof of \Cref{lem:processed-shadow}.}
If $\Phi^{\mathrm{DKD}}_h$ is formally the time-$h$ flow of $\tH_{\mathrm{DKD}}$ and $\proc$ is symplectic, then $\proc^{-1}\circ\Phi^{\mathrm{DKD}}_h\circ\proc$ is formally the time-$h$ flow of $\tH_{\mathrm{DKD}}\circ\proc$.
With $\proc=\varphi^{\Cfun}_{-h^2/24}+O(h^4)$,
\[
\tH_{\mathrm{DKD}}\circ\proc=\tH_{\mathrm{DKD}}-\tfrac{h^2}{24}\{T+V,\Cfun\}+O(h^4),
\]
because the $h^2$ part of $\tH_{\mathrm{DKD}}$ contributes only at $O(h^4)$.
Since $\{T,\Cfun\}=-\Pfun$ and $\{V,\Cfun\}=\Sfun$, this equals $T+V+\tfrac{h^2}{24}(2\Sfun-\Pfun)-\tfrac{h^2}{24}(\Sfun-\Pfun)+O(h^4)=T+V+\tfrac{h^2}{24}\Sfun+O(h^4)$.
\hfill$\square$

\paragraph{Proof of \Cref{prop:processed-target}.}
By \Cref{lem:processed-shadow}, $\tH_{\mathrm{proc}}[V^\star_h]=T+V_0-\tfrac{h^2}{24}\Sfun[V_0]+\tfrac{h^2}{24}\Sfun[V^\star_h]+O(h^4)$.
Since $\Sfun[V^\star_h]=\Sfun[V_0]+O(h^2)$, this equals $H_0+O(h^4)$.
Hence the modified Hamiltonian of the processed map equals $H_0+O(h^4)$; in particular, its truncation through $h^3$ equals $H_0$, and~\eqref{eq:modified-hamiltonian-flow-match} gives $\Psi_h=\varphi_{h,\vf_{\text{true}}}+O(h^5)$.
Under the stated derivative bounds, the standard accumulation argument for one-step methods gives an $O(h^4)$ global error at the physical outputs $\Psi_h^n(\vz_0)$ on a bounded interval \cite{hairer2006geometric}.
By~\eqref{eq:processed-map}, these outputs are exactly the postprocessed auxiliary states.
\hfill$\square$

\paragraph{The explicit processor.}
For $R_s=\Kflow{-s}\circ\Dflow{-s}\circ\Kflow{s}\circ\Dflow{s}$, the Baker--Campbell--Hausdorff formula for a group commutator gives $\log R_s=s^2L_{\Cfun}+s^3W+O(s^4)$ for an operator $W$ independent of $s$.
Hence $\log R_{-s}=s^2L_{\Cfun}-s^3W+O(s^4)$.
In the product $R_{-s}\circ R_s$, the $s^3$ terms cancel, and the commutator of the two logarithms is $O(s^5)$.
Therefore $R_{-s}\circ R_s=\varphi^{\Cfun}_{2s^2}+O(s^4)$, and $s=|h|/\sqrt{48}$ gives~\eqref{eq:postprocessor}.
A numerical check on the double well confirms that the eight-shear map differs from $\varphi^{\Cfun}_{h^2/24}$ by $O(h^4)$, while it differs from $\varphi^{\Cfun}_{-h^2/24}$ at $O(h^2)$.

\paragraph{The processor does not extend to sixth order.}
Consider the harmonic oscillator with unit mass and target $V_0=q^2/2$, and allow any analytic quadratic learned potential $V_h=\kappa(h)q^2/2$ with $\kappa=1+ah^2+bh^4+O(h^6)$.
The DKD step is the matrix $A_h$ with $A_{11}=A_{22}=1-\kappa h^2/2$, $A_{12}=h(1-\kappa h^2/4)$, and $A_{21}=-\kappa h$.
With $\phi=2\arcsin(h\sqrt{\kappa}/2)$, its generator is
\[
\tfrac{1}{h}\log A_h=\frac{\phi}{h\sin\phi}\big(A_h-\cos\phi\,I\big).
\]
Multiplying the eight shears of~\eqref{eq:postprocessor} gives a postprocessor matrix $Q$ with
\[
Q_{11}=1+\tfrac{\kappa h^2}{24}+\tfrac{\kappa^2h^4}{2304}+O(h^5),
\qquad
Q_{22}=1-\tfrac{\kappa h^2}{24}+\tfrac{\kappa^2h^4}{768}+O(h^5),
\]
and off-diagonal entries of order $O(h^5)$.
Conjugation preserves the trace and hence $\phi$.
Using $\phi/\sin\phi=1+\kappa h^2/6+\kappa^2h^4/30+O(h^6)$, the generator of $QA_hQ^{-1}$ is
\[
\dot q=\Big(1-\tfrac{73}{5760}h^4\Big)p+O(h^5),
\qquad
\dot p=-\Big[1+\big(a+\tfrac{1}{12}\big)h^2+\big(b+\tfrac{a}{6}+\tfrac{137}{5760}\big)h^4\Big]q+O(h^5).
\]
The choice $a=-\tfrac{1}{12}$, which is~\eqref{eq:processed-target} for this potential, cancels the $h^2$ term, and $b=-\tfrac{19}{1920}$ cancels the $h^4$ position term in the momentum equation.
The velocity equation retains $-\tfrac{73}{5760}h^4p$, which does not depend on $a$ or $b$.
Thus no quadratic potential correction makes this processed scheme sixth order, even for a linear target. The same holds for any correction $V_h=V_0+O(h^2)$, because the $h^4$ term of $\partial_{\vp}\tH_{\mathrm{proc}}$ depends on $V_h$ only through $V_0$: the difference $V_h-V_0$ enters the momentum-dependent terms only at $O(h^6)$.
A sixth-order variant would need a processor with additional $h^4$ terms or a different core splitting.
We verified these coefficients numerically by extracting the generator at several step sizes.

\paragraph{Numerical check of the convergence order.}
\Cref{tab:processed-order-check} integrates the quartic double well $V_0=q^4/4-q^2/2$ with unit mass from $(q_0,p_0)=(0.3,0.9)$ to $T=6$ and compares with a converged RK4 reference.
Here $V^\star_h=V_0-\tfrac{h^2}{24}(V_0')^2$ is the analytic target~\eqref{eq:processed-target}, not a trained model.
Only the combination of processing and the corrected potential is fourth order.
The same script also recovers the $h^2$ coefficients of \Cref{lem:leapfrog-shadow,lem:processed-shadow} and \Cref{rem:order-criterion} on the harmonic oscillator to within $10^{-9}$.

\begin{table}[htbp]
\centering
\small
\caption{Global error $\|(q_N,p_N)-(q(T),p(T))\|$ on the quartic double well at $T=6$.
Slopes are $\log_2$ ratios between successive step sizes.}
\label{tab:processed-order-check}
\begin{tabular}{lrrrrr}
\toprule
Scheme and potential & $h=0.2$ & $h=0.1$ & $h=0.05$ & $h=0.025$ & Slopes\\
\midrule
DKD, $V_0$ & $3.28\times10^{-2}$ & $8.15\times10^{-3}$ & $2.03\times10^{-3}$ & $5.08\times10^{-4}$ & 2.01, 2.00, 2.00\\
DKD, $V^\star_h$ & $5.50\times10^{-3}$ & $1.43\times10^{-3}$ & $3.62\times10^{-4}$ & $9.07\times10^{-5}$ & 1.94, 1.99, 2.00\\
Processed DKD, $V_0$ & $2.91\times10^{-2}$ & $7.17\times10^{-3}$ & $1.79\times10^{-3}$ & $4.46\times10^{-4}$ & 2.02, 2.00, 2.00\\
Processed DKD, $V^\star_h$ & $4.69\times10^{-4}$ & $2.83\times10^{-5}$ & $1.75\times10^{-6}$ & $1.09\times10^{-7}$ & 4.05, 4.01, 4.00\\
\bottomrule
\end{tabular}
\end{table}

\subsection{Double-Well Training Details}
\label{sec:appendix-doublewell-training}

All computations use double precision with fixed seeds.
We evaluate Algorithm~\ref{alg:modified-eq} in truncated Taylor arithmetic: the field is replaced by its degree-$K$ Taylor polynomial at the evaluation point, which leaves $\tilde\vf_0,\dots,\tilde\vf_K$ unchanged and avoids the nested differentiation whose memory grows quickly with $K$.
On random networks, the coefficients, loss, and parameter gradients agree with a direct nested implementation to a relative difference below $3\times10^{-11}$, and on the analytic field the coefficients reproduce the closed forms for Euler and RK2 to machine precision.
The training data for seed $s\in\{0,1,2\}$ are drawn with seed $10000+s$, and the network is initialized with seed $s$ using the PyTorch default initialization.
All losses are full-batch means of the squared Euclidean norm.

\paragraph{Pretraining.} The \ClassicalAlg{} loss is minimized for 30,000 Adam iterations with the learning rate decreasing from $10^{-3}$ to $10^{-5}$ on a cosine schedule, followed by 60,000 L-BFGS iterations (history 50, strong Wolfe line search, at most 25 function evaluations per iteration).
During L-BFGS the objective is divided by its value at the start of L-BFGS, because the curvature test in the PyTorch implementation uses an absolute threshold that is otherwise not met at losses near $10^{-7}$.
This rescaling does not change the minimizer.

\begin{figure}[htp!]
\centering
\includegraphics[width=\textwidth]{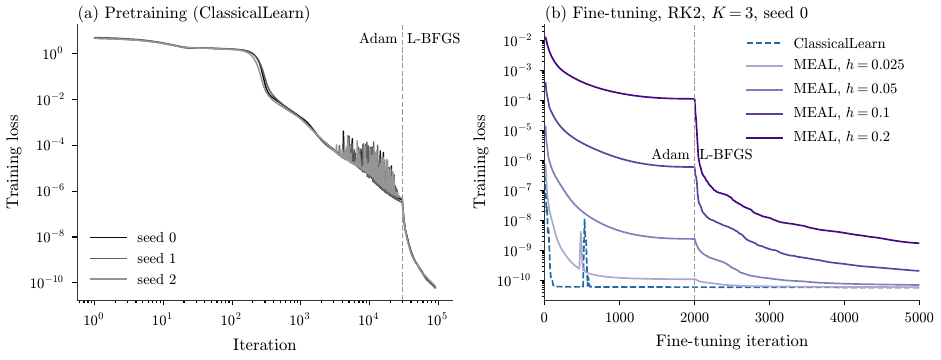}
\caption{Double-well training losses.
(a) Pretraining with the \ClassicalAlg{} loss for three seeds; the dashed line marks the switch from Adam to L-BFGS.
(b) Fine-tuning for seed 0: the continued \ClassicalAlg{} baseline and \OursAlg{} with RK2 and $K=3$ at each timestep.
The \OursAlg{} loss starts high because the pretrained field does not satisfy the modified-field objective.}
\label{fig:dw-train}
\end{figure}

\paragraph{Fine-tuning.} Each \OursAlg{} model and the continued \ClassicalAlg{} baseline start from the pretrained weights and use 2,000 Adam iterations with the learning rate decreasing from $10^{-5}$ to $10^{-7}$, followed by 3,000 L-BFGS iterations with the same settings.
The final iterate is kept without checkpoint selection.
These budgets were fixed from the training losses of a pilot run, without reference to trajectory errors.
The final \ClassicalAlg{} losses are $5.8$--$6.8\times10^{-11}$.
The final \OursAlg{} losses with RK2 increase with the timestep, from $6\times10^{-11}$ at $h=0.025$ to $2$--$3\times10^{-9}$ at $h=0.2$ (\Cref{fig:dw-train}).
At $h\le0.05$ the losses had levelled off, but at $h=0.1$ and $0.2$ they were still decreasing when the budget ended: for seed~0 with $K=3$, the loss fell by factors of 1.7 and 2.2 over the last 1,000 L-BFGS iterations.
The \OursAlg{} results at these two timesteps therefore come from models that were not trained to convergence.

\paragraph{Architecture and the integration-error check.} Before training \OursAlg{}, we required the median RK2 error on the true field to exceed ten times the median fitting error of the \ClassicalAlg{} fields at every reported timestep.
Fitting error is the endpoint error at $T=20$ of RK4 with $h=10^{-3}$ applied to the learned field.
We pretrained three architectures, with widths and depths $64\times2$, $128\times2$, and $64\times3$, and selected by this check alone.
The default $64\times2$ network has the smallest fitting error and passes at all four timesteps (\Cref{tab:dw-gate}).
The threshold uses the largest of the three per-seed medians.

\begin{table}[htbp]
\centering
\caption{Integration error of RK2 on the true field and fitting error of the \ClassicalAlg{} fields, both measured as the median endpoint error at $T=20$ over 64 initial states.}
\label{tab:dw-gate}
\begin{tabular}{lcccc}
\toprule
$h$ & 0.025 & 0.05 & 0.1 & 0.2\\
\midrule
RK2 on $\vf_{\mathrm{true}}$ & \sci{2.90}{-3} & \sci{2.51}{-2} & 0.177 & 1.21\\
Fitting error & \sci{1.13}{-4} & \sci{1.13}{-4} & \sci{1.13}{-4} & \sci{1.13}{-4}\\
Ratio & 26 & 223 & 1572 & 10750\\
\bottomrule
\end{tabular}
\end{table}

\subsection{Double-Well Diagnostics}
\label{sec:appendix-doublewell-diagnostics}

\paragraph{Analytic truncated inverse.} To separate the effect of the truncation order from that of training, we replace the network by $\vf^{\star}_K=\vf_{\mathrm{true}}-\sum_{k=1}^{K}h^k\tilde\vf_k[\vf_{\mathrm{true}}]$, with $\tilde\vf_k$ computed by Algorithm~\ref{alg:modified-eq} from the analytic field.
Since $\tilde\vf_1=0$ for RK2, $\mathcal M_h^{[K]}(\vf^{\star}_K)=\vf_{\mathrm{true}}+O(h^{K+1})$, the same nominal order as a perfectly trained \OursAlg{} model.
\Cref{tab:dw-inverse} uses the same initial states, reference, and statistic as \Cref{sec:exp-doublewell}, and also reports the energy error $|H(\vy_N)-H(\vy_0)|$.
The analytic $K=2$ correction changes neither the trajectory error nor the energy error much.
The analytic $K=3$ correction reduces both, with a fitted error slope of 4.9 over $h\in[0.025,0.2]$.
The trained $K=2$ models match the analytic $K=2$ correction.
The trained $K=3$ models are less accurate than the analytic correction at $h=0.025$, where they reach the fitting floor, and more accurate at $h\ge0.05$.

\begin{table}[htbp]
\centering
\caption{RK2 on the analytic truncated inverse $\vf^\star_K$ and on the trained \OursAlg{} fields.
Medians over 64 initial states at $T=20$; trained fields are pooled over three seeds.
$\vf^\star_0=\vf_{\mathrm{true}}$.}
\label{tab:dw-inverse}
\begin{tabular}{llcccc}
\toprule
& Field & $h=0.025$ & $h=0.05$ & $h=0.1$ & $h=0.2$\\
\midrule
Endpoint error & $\vf^\star_0$ & \sci{2.90}{-3} & \sci{2.51}{-2} & 0.177 & 1.21\\
& $\vf^\star_2$ & \sci{2.52}{-3} & \sci{2.01}{-2} & 0.157 & 1.05\\
& $\vf^\star_3$ & \sci{1.11}{-5} & \sci{3.20}{-4} & \sci{9.56}{-3} & 0.279\\
& Trained, $K=2$ & \sci{2.50}{-3} & \sci{1.99}{-2} & 0.157 & 1.06\\
& Trained, $K=3$ & \sci{1.18}{-4} & \sci{1.82}{-4} & \sci{6.25}{-4} & \sci{5.05}{-3}\\
\midrule
Energy error & $\vf^\star_0$ & \sci{1.08}{-4} & \sci{7.78}{-4} & \sci{6.56}{-3} & \sci{6.59}{-2}\\
& $\vf^\star_2$ & \sci{1.00}{-4} & \sci{8.02}{-4} & \sci{6.53}{-3} & \sci{5.73}{-2}\\
& $\vf^\star_3$ & \sci{3.75}{-7} & \sci{9.99}{-6} & \sci{3.18}{-4} & \sci{9.20}{-3}\\
\bottomrule
\end{tabular}
\end{table}

\paragraph{Euler ablation.} We repeat the experiment with the Euler method and $K\in\{0,1,2,3\}$, where $K=0$ is \ClassicalAlg{}, at $h\in\{0.025,0.05,0.1\}$ and $T=10$ (\Cref{tab:dw-euler}).
Euler applied to the \ClassicalAlg{} field has an error of order one at this horizon.
$K=1$ reduces it by a factor of 50 to 600, $K=2$ gives no further gain (it is slightly worse at $h\ge0.05$), and $K=3$ reduces it by about another order of magnitude.

\begin{table}[htbp]
\centering
\caption{Euler ablation: median endpoint error at $T=10$ over 64 initial states and three training seeds.}
\label{tab:dw-euler}
\begin{tabular}{lccc}
\toprule
$K$ & $h=0.025$ & $h=0.05$ & $h=0.1$\\
\midrule
0 (\ClassicalAlg{}) & 1.13 & 1.87 & 2.84\\
1 & \sci{1.84}{-3} & \sci{8.41}{-3} & \sci{6.03}{-2}\\
2 & \sci{1.50}{-3} & \sci{1.07}{-2} & \sci{7.74}{-2}\\
3 & \sci{1.70}{-4} & \sci{3.75}{-4} & \sci{5.10}{-3}\\
\bottomrule
\end{tabular}
\end{table}

\subsection{rMD17 Experimental Protocol}
\label{sec:appendix-rmd17-protocol}

\paragraph{Model and units.}
The shared MACE potential is derived from an rMD17 fine-tune of MACE-OFF23-small, with a 5~\AA{} graph cutoff, fixed physical masses, and a consistent atom order.
Positions, momenta, energies, forces, and masses are represented in atomic units.

\paragraph{\ClassicalAlg{} loss.}
\ClassicalAlg{} is trained with the loss $0.02$ times the energy MSE plus $11$ times the force MSE.
The energy error is the squared error of the total energy, and the force MSE is averaged over the atoms and Cartesian components of each configuration.
Training configurations are sampled uniformly with replacement, so the ten molecules have equal weight in expectation.
The validation objective uses the same weights, averaged within each molecule and then equally across molecules.

\paragraph{\OursAlg{} loss.}
On a batch of $B$ configurations, the \OursAlg{} loss is
\begin{equation}\label{eq:rmd17-meal-loss}
\mathcal{L}_h=\frac{1}{B}\sum_{i=1}^{B}
\frac{\operatorname{mean}_{a,\alpha}\big[(\tilde{\vg}_{\theta,h}-\vg_{\mathrm{label}})^2\big]_{i,a,\alpha}}
{\sigma_{m(i)}^2\,(h/0.5\,\mathrm{fs})^4},
\end{equation}
where $\vg_{\mathrm{label}}=-\boldsymbol{F}_{\mathrm{label}}$, the mean runs over the atoms $a$ and Cartesian components $\alpha$ of configuration $i$, and $m(i)$ is its molecule.
The scale $\sigma_m$ is the root-mean-square force component of the frozen \ClassicalAlg{} checkpoint over the training configurations of molecule $m$.
For a fixed $h$, the factor $(h/0.5\,\mathrm{fs})^4$ is a constant, so it does not change the minimizer; it keeps the loss values on a comparable scale across $h$.
The loss contains no energy or uncorrected force terms.
The direct-DFT models keep the same normalizer $\sigma_m$ as the teacher--student models.

\paragraph{Initial conditions.}
For each molecule, the 40 final-test initial conditions of the teacher--student experiments are four configurations drawn without replacement from the split-01 test partition, excluding the ten configurations per molecule used as Psi4 initial conditions; the 20 validation initial conditions are two configurations per molecule from the validation partition.
Momenta are drawn from the Maxwell--Boltzmann distribution at 500~K, and the center-of-mass momentum is removed.
Angular momentum is not removed and kinetic energies are not rescaled.
Seeds are derived from a fixed base seed for each molecule, partition, and configuration.
The 100 Psi4 trajectories start from split-01 test configurations selected with seed 42, with momenta drawn in the same way.
A teacher--student cell is reported only if the difference between the two teacher references is at most 1\% of every error reported in that cell.

\paragraph{Survival criterion.}
The bond graph is built once from the initial configuration.
It contains the atom pairs with $0.4\,\text{\AA}<r_{ij}\le1.25(R_i+R_j)$, where the covalent radii $R$ are 0.31, 0.76, 0.71, and 0.66~\AA{} for H, C, N, and O.
A trajectory fails when any of these bonds exceeds 3~\AA{}, checked at the initial state and at every physical output, every 2~fs.
It also fails when a state or force becomes non-finite.
This is checked at every internal evaluation in the core integrator and the processor, so it can be detected between outputs.
A similar bond-length test is used by Fu et al.~\cite{fu2023forces}, who showed on MD17 that low force error does not guarantee stable simulations.
Their test flags a bond-length deviation of 0.5~\AA{} from equilibrium; our 3~\AA{} threshold is looser and flags only bond dissociation.

\paragraph{Equal-error matching and timing.}
Classical candidate timesteps are $\Delta t_{\mathrm{out}}/n$ for integers $n$, so that their steps land on the output grid, and errors in an equal-error comparison are computed on the output grid of that comparison.
In the teacher--student experiments, a candidate qualifies only if it completes the same 40 trajectories as \OursAlg{} and every per-trajectory error passes the reference-resolution check.
A qualified candidate is accepted if its macro-averaged position, momentum, and scaled-state errors over the full horizon are all at most those of \OursAlg{}; endpoint errors are not compared.
In the direct-DFT experiments, a candidate must complete all 100 trajectories with a scaled-state error at most that of \OursAlg{}.
Timings include integration, preprocessing, postprocessing, physical outputs, and integrity checks, and exclude model loading, file input and output, and scoring.
Speedup is the \ClassicalAlg{} wall time divided by the \OursAlg{} wall time within the same paired GPU job.
Each time is the median of three repeats per initial condition, averaged within each molecule and then equally across molecules.

\subsection{rMD17 Training Details}
\label{sec:appendix-rmd17-training}

\begin{figure}[htbp]
\centering
\includegraphics[width=\textwidth]{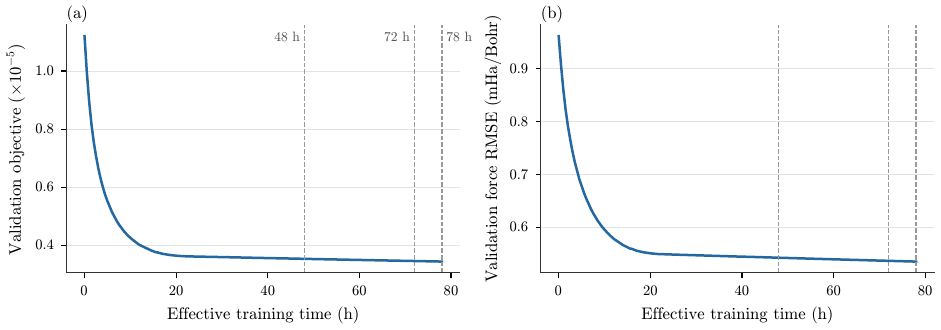}
\caption{\ClassicalAlg{} validation history: (a) validation objective and (b) validation force RMSE.
Dashed lines mark the 48-, 72-, and 78-hour plateau checks.}
\label{fig:classical-training}
\end{figure}

\paragraph{\ClassicalAlg{}.}
The model descends from MACE-OFF23-small through an earlier rMD17 fine-tune.
A first classical fine-tune started from the pretrained model, and its epoch-254 weights initialized a continued fine-tune.
The 78-hour stage resumes the continued fine-tune at epoch 399, global update 28,400, including its Adam moments.
It uses Adam with $\beta=(0.9,0.999)$, $\epsilon=10^{-8}$, no weight decay, global L2 gradient clipping at 1, and a batch of 128 configurations accumulated over micro-batches of 16.
The learning rate follows a cosine schedule from $4\times10^{-5}$ to $10^{-6}$ over the first 24 effective optimizer hours and then stays at $10^{-6}$.
Effective time includes batch preparation and GPU synchronization and excludes validation, checkpointing, and queueing.
The loss is $0.02$ times the energy MSE plus $11$ times the force MSE (\Cref{sec:appendix-rmd17-protocol}).
Training ran as three consecutive single-GPU jobs of about 48, 24, and 6 effective hours, each on one NVIDIA A100-SXM4-40GB.
Training stops when, over a six-hour window, the best macro-averaged validation loss, force RMSE, and largest single-molecule force RMSE improve by less than 0.5\%, 0.5\%, and 1\%, respectively.
This rule did not pass at 48 hours or at 72 hours.
It first passed after 78 effective training hours and 775,342 new updates, with improvements of 0.488\%, 0.245\%, and 0.324\%.
The frozen checkpoint is at global Adam update 803,742, with validation loss $\sci{3.44304}{-6}$ and validation force RMSE $\sci{5.35212}{-4}$~Ha/Bohr (\Cref{fig:classical-training}).

\begin{figure}[htbp]
\centering
\includegraphics[width=\textwidth]{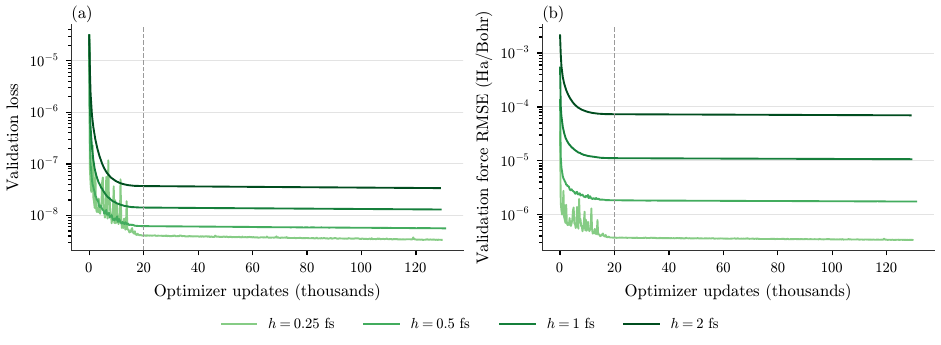}
\caption{Teacher--student validation curves: (a) validation loss and (b) validation force RMSE against the teacher labels.
Dashed lines mark the end of the initial 20,000 updates.}
\label{fig:teacher-training}
\end{figure}

\paragraph{Teacher--student \OursAlg{}.}
Four student models, for $h=0.25$, 0.5, 1, and 2~fs, are initialized from the frozen \ClassicalAlg{} checkpoint and trained on the same training configurations with the frozen teacher's forces as labels.
Each minimizes the normalized corrected-force loss~\eqref{eq:rmd17-meal-loss} with Adam, using a batch of 32 configurations accumulated over micro-batches of 4.
The first 20,000 updates follow a cosine learning-rate schedule from $10^{-5}$ to $10^{-7}$.
Training then continues with the same optimizer state and sampling sequence at a fixed learning rate of $10^{-7}$, for up to 24 additional GPU hours per model.
The four continuations used 95.7 allocated GPU hours and 90.1 hours of optimizer time.
All comparisons use the final checkpoints in \Cref{tab:teacher-training}.
\Cref{fig:teacher-training} shows the validation curves.

\begin{table}[htbp]
\centering
\small
\caption{Teacher--student training.
Validation force RMSE is against the teacher labels, in Ha/Bohr.}
\label{tab:teacher-training}
\begin{tabular}{rrrrrr}
\toprule
$h$ (fs) & Initial updates & Added updates & Final updates & RMSE at 20,000 & Final RMSE\\
\midrule
0.25 & 20,000 & 109,483 & 129,483 & \sci{3.70}{-7} & \sci{3.36}{-7}\\
0.5 & 20,000 & 110,782 & 130,782 & \sci{1.83}{-6} & \sci{1.74}{-6}\\
1 & 20,000 & 109,052 & 129,052 & \sci{1.11}{-5} & \sci{1.07}{-5}\\
2 & 20,000 & 108,810 & 128,810 & \sci{7.31}{-5} & \sci{6.97}{-5}\\
\bottomrule
\end{tabular}
\end{table}

\begin{figure}[htbp]
\centering
\includegraphics[width=\textwidth]{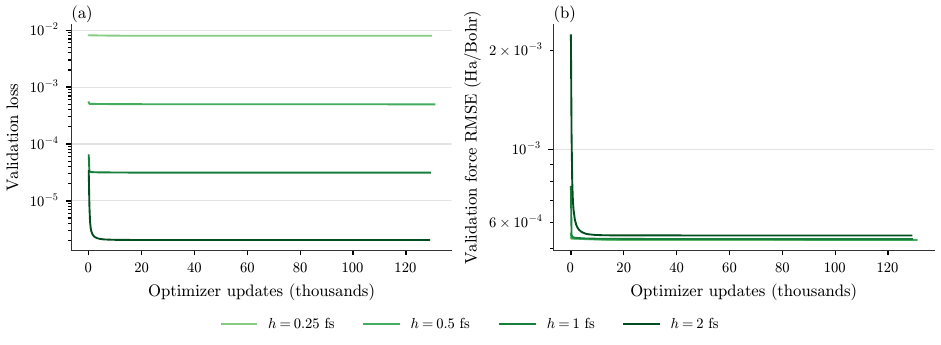}
\caption{Direct-DFT \OursAlg{} validation curves against DFT force labels: (a) validation loss and (b) validation force RMSE.}
\label{fig:dft-training}
\end{figure}

\paragraph{Direct-DFT \OursAlg{}.}
The direct-DFT models use the original rMD17 DFT forces of the same 9,000 training configurations as labels.
For each timestep, they replay the batch indices, normalizers, Adam settings, and learning-rate schedule of the corresponding teacher--student model, and stop at the same number of updates: 129,483, 130,782, 129,052, and 128,810 for $h=0.25$, 0.5, 1, and 2~fs.
Only the target forces differ.
\Cref{fig:dft-training} shows the validation curves.
Their absolute values are not comparable with those of \Cref{fig:teacher-training}, because the labels differ.

\subsection{rMD17 Reference Calculation Details}
\label{sec:appendix-rmd17-reference}

\paragraph{Teacher reference.}
The teacher--student reference integrates the frozen \ClassicalAlg{} potential with Yoshida4 at $0.015625$~fs and is checked against a second run at $0.03125$~fs.
For every completed initial condition, we compare the two references in the position, momentum, and scaled-state errors over the full horizon and at the endpoint.
A cell is reported only if the difference between the two references is at most 1\% of every error reported in that cell.

\paragraph{Psi4 reference.}
All 100 reference trajectories use Psi4 \cite{smith2020psi4} PBE/def2-SVP with neutral singlet restricted Kohn--Sham calculations and PK integrals.
The calculations use energy and density convergence tolerances of $10^{-10}$, a $99\times590$ integration grid with robust pruning, basis and integral tolerances of $10^{-12}$, a maximum of 200 SCF iterations, and a superposition-of-atomic-densities initial guess.
The fourth-order Yoshida implementation \cite{yoshida1990construction} reuses the gradient at each step boundary.
Each 200 fs trajectory at a 0.2 fs inner step records 3,001 gradient calls and outputs a frame every 2 fs, giving 101 frames including the initial state.
These calculations use no thermostat or bond constraints.
The evaluated trajectories start from the same positions and momenta as the reference and use the same atom order, atomic numbers, and masses.
We verified all 100 reference files against their recorded SHA-256 hashes and checked that each initial position and momentum equals the corresponding archived test configuration.
Matching the PBE/def2-SVP electronic-structure level does not imply identical outputs from Psi4 and ORCA.

\subsection{rMD17 Timing Protocol and Reproducibility}
\label{sec:appendix-rmd17-timing}

\paragraph{Direct-DFT.}
Each matched pair is timed on one NVIDIA A100-SXM4-40GB, alternating between methods trajectory by trajectory with a batch of one trajectory.
Each initial condition is timed three times per method.
We take the median of the three, average within each molecule, and then average equally across molecules.

\paragraph{Teacher--student.}
Each matched pair is timed on one NVIDIA A100-SXM4-40GB with a batch of one trajectory.
For each initial condition, the two methods alternate in the order AB, BA, AB, giving three timed repeats per method, aggregated in the same way.
Timings include integration, processing, finiteness and geometry checks, and the copy of physical outputs to the CPU.

\paragraph{Reproducibility checks.}
Before a timing is accepted, the timed run must reproduce the physical outputs of the scored accuracy run.
The absolute check bounds
\[
\max\Big(\big\|\Delta\vq/\mathrm{Bohr}\big\|_\infty,\ \big\|\Delta\vp/\sqrt{m\,k_B\cdot500\,\mathrm{K}}\big\|_\infty\Big)
\]
over all output frames, atoms, and Cartesian components.
The relative check requires each difference in the position, momentum, and scaled-state RMS to be at most 1\% of the corresponding error budget.

\begin{figure}[htbp]
\centering
\includegraphics[width=\textwidth]{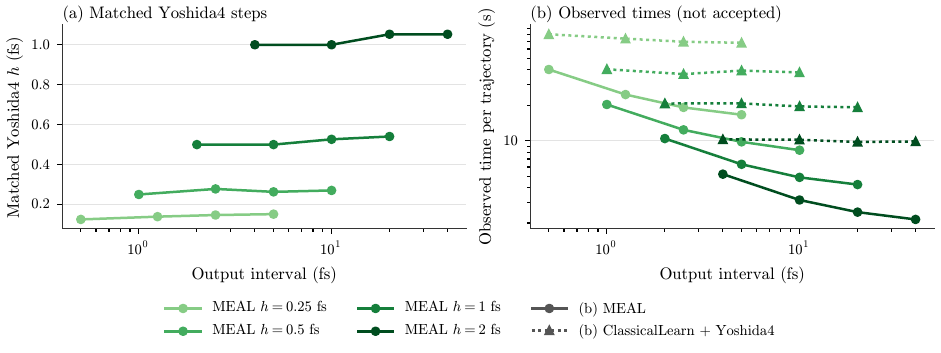}
\caption{First timing round for the original 16 cells.
(a) Matched Yoshida4 timesteps.
(b) Observed wall times, which did not pass the reproducibility check and are not used for speedups.}
\label{fig:teacher-original-matching}
\end{figure}

\paragraph{The first timing round.}
The first round timed 16 cells, the four student timesteps with output every 2, 5, 10, and 20 steps, against equal-error Yoshida4 baselines, with one short warm-up per method.
All 16 matched baselines met the accuracy budget, but no timing passed the original absolute reproducibility tolerance of $10^{-12}$.
Of 3,840 checks, 509 failed this tolerance and none failed the relative tolerance.
These 16 cells therefore remain uncertified.
We report their observed times only as diagnostics (\Cref{fig:teacher-original-matching}) and compute no speedups from them.
All teacher--student speedups in \Cref{sec:exp-md17} come from a later timing protocol on the same 40 initial conditions, with an absolute tolerance of $10^{-9}$.
We revised the tolerance after seeing the first-round failures.
We then confirmed it on the 20 validation initial conditions, which are disjoint from the 40 final-test conditions, with four runs per initial condition and method.
In this confirmation, at $h=1$~fs with output every 10~fs, the largest difference was $\sci{1.66}{-11}$.
For two DKD cells, a refined search later found a coarser first passing step.
The main table uses the refined matches: $10/165$~fs ($6.82\times$) instead of $10/170$~fs ($7.03\times$) at 0.5~fs, and $10/44$~fs ($3.10\times$) instead of $10/45$~fs ($3.17\times$) at 1~fs.

\paragraph{Candidate grids.}
Classical candidate steps are $\Delta/n$, where $\Delta$ is the output interval. In the first round, the Yoshida4 grid was $n=1,\dots,4k$, where $k$ is the \OursAlg{} output stride.
For $k\le10$, the search proceeded from $n=1$ and stopped at the first passing candidate.
For $k=20$, it searched near $2n_{k=10}$, with at most 32 candidates.
\Cref{tab:teacher-grids} lists the DKD grids of the later protocol and the adopted steps.
For \OursAlg{} at 0.5~fs with output every 20~fs, a new Yoshida4 search over $n\in\{70,74,78,82,90,100,120\}$ stopped after $n=70$ and $74$.
The other Yoshida4 steps reuse passing candidates from earlier searches.
For the direct-DFT comparison, the matches at $\Delta=10$ and 20~fs were searched on the corresponding grids $\Delta/n$.
With $\Delta=2$~fs, the 29 tested classical configurations are DKD with $n\in\{1,\dots,16,32,64\}$ and Yoshida4 with $n\in\{1,\dots,8,12,16,32\}$, including candidates that did not complete every trajectory.

\begin{table}[htbp]
\centering
\small
\caption{Teacher--student DKD candidate grids for the later timing protocol, and the adopted steps $\Delta/n$.}
\label{tab:teacher-grids}
\begin{tabular}{rrlr}
\toprule
\OursAlg{} $h$ (fs) & Output $\Delta$ (fs) & DKD $n$ tested & Adopted $n$ (DKD / Yoshida4)\\
\midrule
0.5 & 10 & 160, 170, 180, 200; then 161--169 & 165 / 37\\
1 & 10 & 40, 45, 50, 60; then 41--44 & 44 / 19\\
2 & 10 & 10, 11, 12, 13, 15 & 12 / 10\\
0.5 & 5 & 80, 85, 90, 100, 110 & 85 / 19\\
0.5 & 20 & 320, 340, 360, 400, 480 & 340 / 74\\
2 & 4 & 4, 5, 6, 7, 8 & 5 / 4\\
2 & 20 & 20, 22, 24, 26, 30, 36 & 24 / 19\\
\bottomrule
\end{tabular}
\end{table}

\begin{figure}[htbp]
\centering
\includegraphics[width=0.7\textwidth]{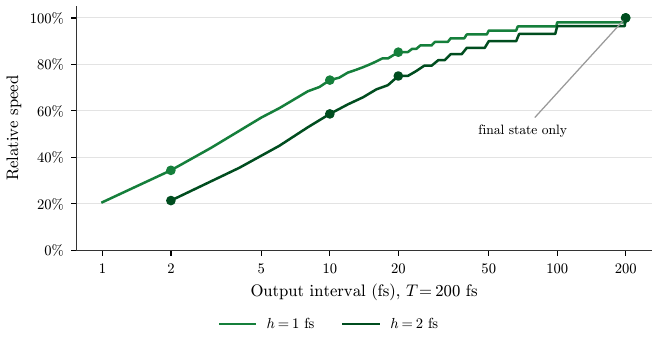}
\caption{Relative speed of processed leapfrog implied by~\eqref{eq:processed-cost} as a function of the output interval, for $T=200$~fs and $h=1$ and 2~fs.
Speed is normalized to output at the final time only.
Markers show output every 2, 10, 20, and 200~fs.}
\label{fig:theory-speed}
\end{figure}

\paragraph{Other output intervals.}
\Cref{tab:teacher-cadence} completes \Cref{tab:teacher-equal-error} with the other output intervals.
\Cref{fig:theory-speed} shows the speed implied by the force count~\eqref{eq:processed-cost}, assuming equal cost per force evaluation and no input or output cost.

\begin{table}[htbp]
\centering
\small
\caption{Teacher--student speedup at equal accuracy for output intervals other than 10~fs.}
\label{tab:teacher-cadence}
\begin{tabular}{rrlrrr}
\toprule
\OursAlg{} $h$ (fs) & Output (fs) & Baseline & Matched $h$ (fs) & Forces (\OursAlg{} / classical) & Speedup\\
\midrule
0.5 & 5 & DKD & 5/85 & 564 / 3400 & $6.04\times$\\
0.5 & 5 & Yoshida4 & 5/19 & 564 / 2281 & $4.03\times$\\
0.5 & 20 & DKD & 20/340 & 444 / 3400 & $7.66\times$\\
0.5 & 20 & Yoshida4 & 20/74 & 444 / 2221 & $4.97\times$\\
2 & 4 & DKD & 4/5 & 304 / 250 & $0.83\times$\\
2 & 4 & Yoshida4 & 4/4 & 304 / 601 & $1.98\times$\\
2 & 20 & DKD & 20/24 & 144 / 240 & $1.67\times$\\
2 & 20 & Yoshida4 & 20/19 & 144 / 571 & $3.95\times$\\
\bottomrule
\end{tabular}
\end{table}

\subsection{Additional rMD17 Results}
\label{sec:appendix-rmd17-extra}

\begin{figure}[htbp]
\centering
\includegraphics[width=\textwidth]{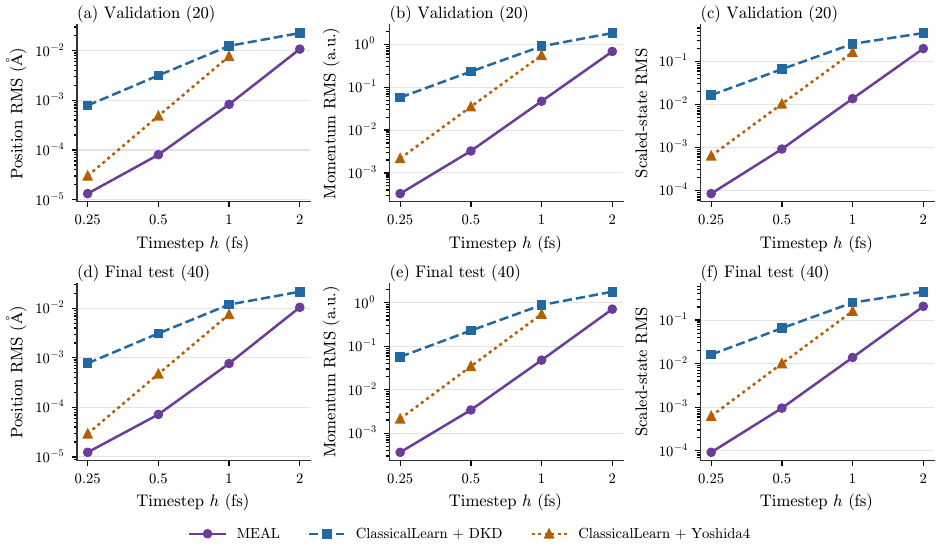}
\caption{Teacher--student accuracy at equal timesteps on the validation and final-test initial conditions.
Missing points are cells in which not all trajectories completed.}
\label{fig:teacher-accuracy}
\end{figure}

\paragraph{Validation and final-test initial conditions.}
\Cref{fig:teacher-accuracy} shows the same-timestep accuracy on the 20 validation initial conditions and on the 40 final-test initial conditions.
The two sets give the same ordering of methods.

\begin{figure}[htbp]
\centering
\includegraphics[width=0.7\textwidth]{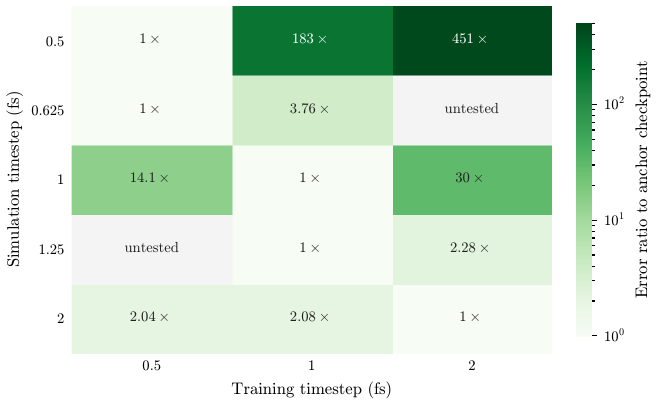}
\caption{Scaled-state error of each checkpoint relative to the checkpoint trained for that timestep, or at 0.625 and 1.25~fs the nearest trained checkpoint.}
\label{fig:teacher-cross-h}
\end{figure}

\paragraph{Timestep transfer.}
\label{sec:appendix-rmd17-cross-h}
We evaluate the checkpoints trained at 0.5, 1, and 2~fs at simulation timesteps of 0.5, 0.625, 1, 1.25, and 2~fs.
All 13 evaluated combinations complete 40 of 40 trajectories with resolved references.
At the three training timesteps, the checkpoint trained for that timestep has the lowest position, momentum, and scaled-state errors.
Other checkpoints have 2.0 to 451 times its scaled-state error.
At 0.625 and 1.25~fs, no checkpoint was trained for that step, and only the two nearest checkpoints were evaluated (the 2~fs checkpoint is not evaluated at 0.625~fs, nor the 0.5~fs checkpoint at 1.25~fs).
The farther of the two has 3.76 and 2.28 times the error of the nearer one (\Cref{fig:teacher-cross-h}).

\begin{figure}[htbp]
\centering
\includegraphics[width=\textwidth]{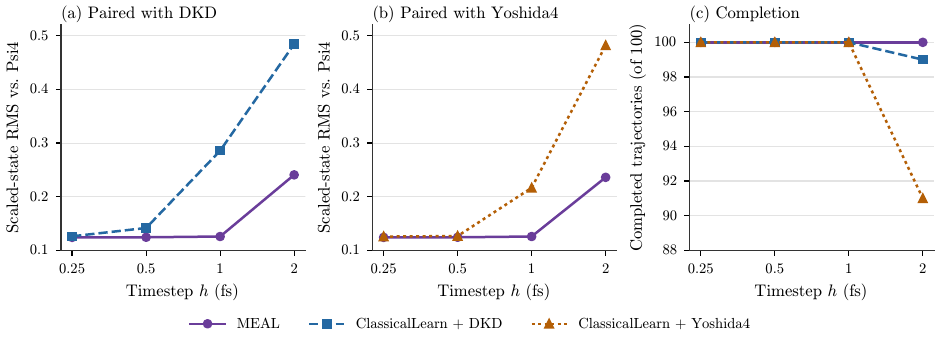}
\caption{Direct-DFT \OursAlg{} against the Psi4 reference at equal timesteps.
(a, b) Paired scaled-state error against \ClassicalAlg{} with DKD and with Yoshida4.
(c) Completed trajectories out of 100.}
\label{fig:dft-same-step}
\end{figure}

\paragraph{Direct-DFT accuracy at equal timesteps.}
\Cref{fig:dft-same-step} shows \Cref{tab:dft-same-step} graphically, together with the number of completed trajectories.
At 1~fs, the position errors of \OursAlg{}, DKD, and Yoshida4 are 0.0333, 0.0364, and 0.0347~\AA{}, and the momentum errors are 0.670, 1.134, and 0.912~a.u.
Over all 100 trajectories, the \OursAlg{} scaled-state error at 2~fs is 0.2428.

\begin{figure}[htbp]
\centering
\includegraphics[width=\textwidth]{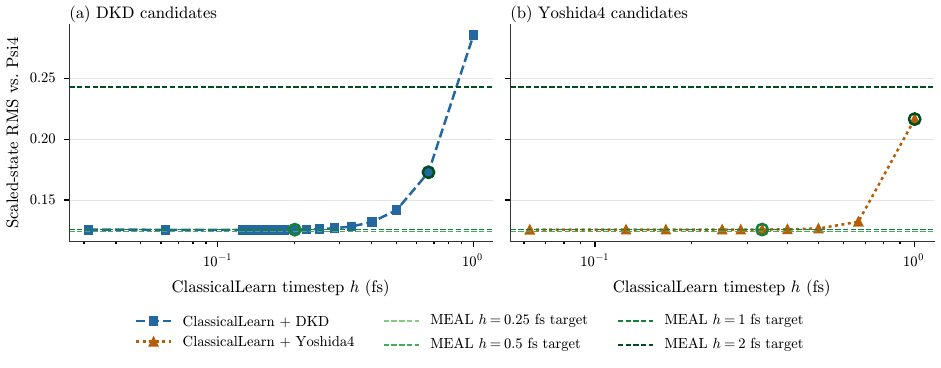}
\caption{Direct-DFT matching with output every 2~fs for (a) DKD and (b) Yoshida4 candidates.
Horizontal dashed lines are the \OursAlg{} error targets, and open circles mark matched steps.}
\label{fig:dft-matched}
\end{figure}

\paragraph{Direct-DFT matched steps.}
\label{sec:appendix-rmd17-dft-matching}
\Cref{tab:dft-matching} lists the matched classical steps with output every 2~fs, and \Cref{fig:dft-matched} shows all tested candidates.
Among the 29 tested classical configurations, the lowest errors are 0.12553 for DKD at 0.133~fs and 0.12564 for Yoshida4 at 0.0625~fs, and DKD at 0.03125~fs gives 0.12563; all lie above the \OursAlg{} errors of 0.1241 and 0.1243 at 0.25 and 0.5~fs.
Refining the step does not guarantee a monotone decrease in the error against an independent reference.
The matches therefore constrain only the tested candidates.

\begin{table}[htbp]
\centering
\small
\caption{Direct-DFT equal-error matching with output every 2~fs.
A dash means that no tested classical step reached the \OursAlg{} error while completing all 100 trajectories.}
\label{tab:dft-matching}
\begin{tabular}{rrrrrr}
\toprule
\OursAlg{} $h$ (fs) & \OursAlg{} $z$ RMS & DKD $h$ (fs) & DKD $z$ RMS & Yoshida4 $h$ (fs) & Yoshida4 $z$ RMS\\
\midrule
0.25 & 0.12414 & --- & --- & --- & ---\\
0.5 & 0.12433 & --- & --- & --- & ---\\
1 & 0.12577 & 0.2 & 0.12569 & 1/3 & 0.12575\\
2 & 0.24281 & 2/3 & 0.17284 & 1 & 0.21652\\
\bottomrule
\end{tabular}
\end{table}

\begin{figure}[htbp]
\centering
\includegraphics[width=0.7\textwidth]{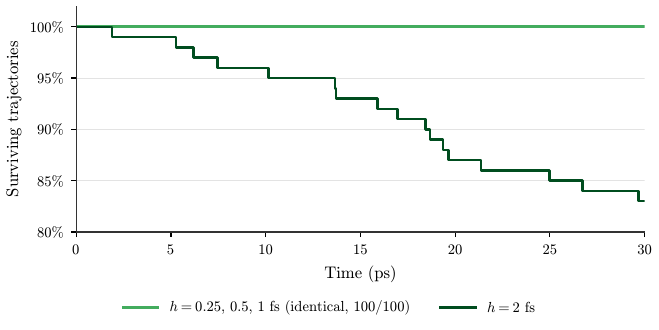}
\caption{Direct-DFT \OursAlg{} survival to 30~ps.
The curves for 0.25, 0.5, and 1~fs coincide at 100\%.}
\label{fig:dft-survival}
\end{figure}

\paragraph{Direct-DFT survival to 30~ps.}
\label{sec:appendix-rmd17-dft-survival}
\Cref{fig:dft-survival} shows survival of direct-DFT \OursAlg{} on the 100 Psi4 initial conditions, checked every 2~fs on the postprocessed physical state.
At 2~fs, all 17 failures trigger the geometric criterion, between 1.9 and 29.7~ps.
They include all ten salicylic acid trajectories, two each for paracetamol and malonaldehyde, and one each for aspirin, ethanol, and uracil.

\begin{figure}[htbp]
\centering
\includegraphics[width=\textwidth]{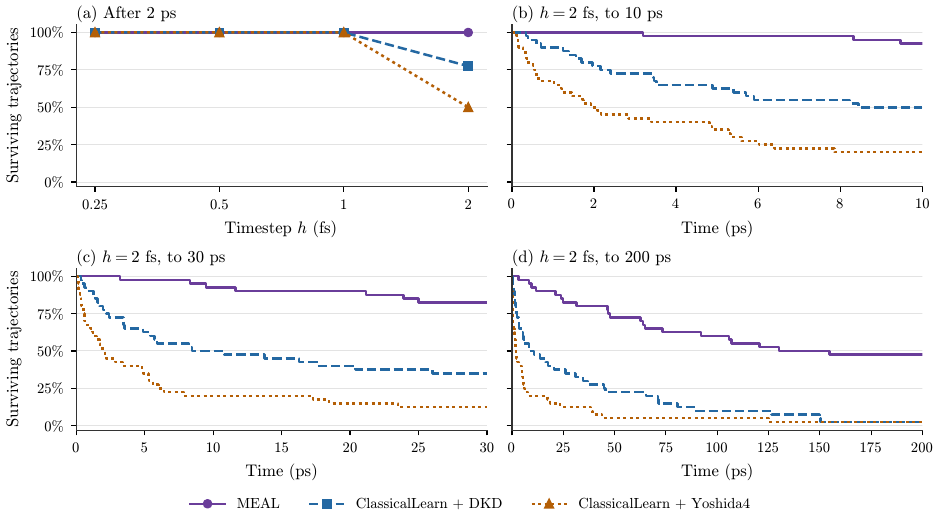}
\caption{Teacher--student survival over 40 initial conditions.
(a) Survival after 2~ps at each timestep.
(b--d) Survival curves at $h=2$~fs up to 10, 30, and 200~ps.
At $h=1$~fs, all trajectories of all three methods also survive to 400 and 2,000~ps (not shown).}
\label{fig:teacher-survival}
\end{figure}

\paragraph{Teacher--student survival curves.}
\Cref{fig:teacher-survival} shows the survival curves behind \Cref{tab:teacher-survival}.
At 1~fs, the continuations keep all trajectories of all three methods intact to 400 and 2,000~ps, under the same geometric check every 2~fs and the internal finiteness checks.

\paragraph{Direct-DFT timing at all output intervals.}
\Cref{tab:dft-timing} lists the matched steps and measured times behind \Cref{fig:dft-timing}.

\begin{table}[htbp]
\centering
\small
\caption{Direct-DFT speedup at equal scaled-state error against the Psi4 reference, over 100 initial conditions and 200~fs, measured on one NVIDIA A100-SXM4-40GB.
Each pair is re-matched at each output interval. Times are per trajectory.}
\label{tab:dft-timing}
\begin{tabular}{rrlrrr}
\toprule
\OursAlg{} $h$ (fs) & Output (fs) & Baseline & Matched $h$ (fs) & Time (\OursAlg{} / classical, s) & Speedup\\
\midrule
1 & 2 & DKD & 0.2 & 10.06 / 16.76 & $1.67\times$\\
1 & 2 & Yoshida4 & 0.333 & 10.30 / 30.68 & $2.98\times$\\
1 & 10 & DKD & 0.213 & 4.83 / 16.01 & $3.31\times$\\
1 & 10 & Yoshida4 & 0.345 & 4.87 / 29.78 & $6.11\times$\\
1 & 20 & DKD & 0.213 & 4.15 / 15.99 & $3.86\times$\\
1 & 20 & Yoshida4 & 0.339 & 4.16 / 30.08 & $7.22\times$\\
\midrule
2 & 2 & DKD & 0.667 & 8.82 / 5.30 & $0.60\times$\\
2 & 2 & Yoshida4 & 1 & 8.41 / 10.04 & $1.19\times$\\
2 & 10 & DKD & 0.833 & 3.20 / 4.19 & $1.31\times$\\
2 & 10 & Yoshida4 & 1 & 3.10 / 10.07 & $3.25\times$\\
2 & 20 & DKD & 0.870 & 2.44 / 3.90 & $1.60\times$\\
2 & 20 & Yoshida4 & 1.053 & 2.48 / 9.77 & $3.95\times$\\
\bottomrule
\end{tabular}
\end{table}

\subsection{Label-Swap Ablation}
\label{sec:appendix-label-swap}

\begin{figure}[htbp]
\centering
\includegraphics[width=\textwidth]{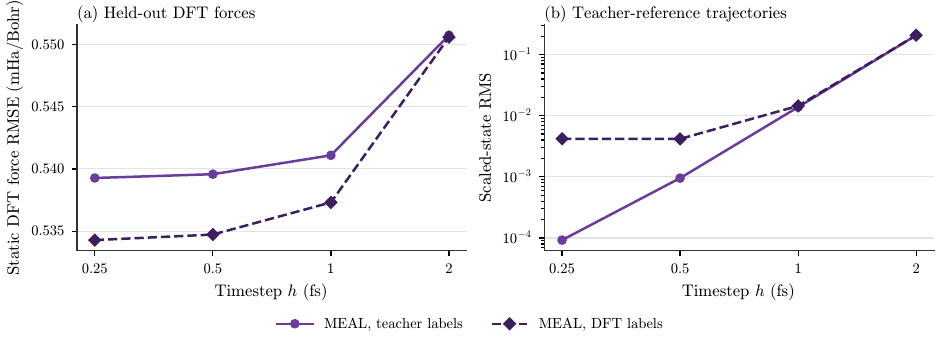}
\caption{Label-swap ablation.
(a) Static DFT force error.
(b) Trajectory error against the teacher reference.
The two panels evaluate different quantities.}
\label{fig:label-swap}
\end{figure}

This ablation asks what changes when the teacher labels are replaced by DFT labels under the same architecture and training settings.
Both models are processed \OursAlg{} with the same initial weights.
Static accuracy is scored against held-out DFT forces.
Trajectory accuracy is scored against the teacher reference of \Cref{sec:rmd17-teacher}.
\Cref{tab:label-swap} and \Cref{fig:label-swap} report the results.

With DFT labels, the static corrected-force RMSE against DFT is lower by 0.93\%, 0.90\%, 0.70\%, and 0.03\% at 0.25, 0.5, 1, and 2~fs on 10,000 test configurations.
On the 1,000 validation configurations at update 20,000, the reductions are 0.87\%, 0.84\%, 0.64\%, and 0.05\%.
Against the teacher reference, the DFT-label models have 45.4, 4.37, 1.05, and 1.00 times the trajectory error of the teacher-label models.
Both models complete 40 of 40 trajectories at every timestep.
Changing the labels thus moves the model slightly closer to the DFT forces, and its effect on the teacher dynamics depends on $h$.
This ablation does not compare with \ClassicalAlg{}.
That comparison is given in \Cref{sec:rmd17-dft}.

\begin{table}[htbp]
\centering
\small
\caption{Label-swap ablation.
Static RMSE is the corrected-force error against held-out DFT forces in Ha/Bohr.
Trajectory error is the scaled-state RMS against the teacher reference over 40 initial conditions.}
\label{tab:label-swap}
\begin{tabular}{rrrrr}
\toprule
& \multicolumn{2}{c}{Static DFT force RMSE} & \multicolumn{2}{c}{Teacher-reference $z$ RMS}\\
\cmidrule(lr){2-3}\cmidrule(lr){4-5}
$h$ (fs) & Teacher labels & DFT labels & Teacher labels & DFT labels\\
\midrule
0.25 & \sci{5.393}{-4} & \sci{5.343}{-4} & \sci{9.23}{-5} & \sci{4.20}{-3}\\
0.5 & \sci{5.396}{-4} & \sci{5.347}{-4} & \sci{9.54}{-4} & \sci{4.17}{-3}\\
1 & \sci{5.411}{-4} & \sci{5.373}{-4} & \sci{1.38}{-2} & \sci{1.45}{-2}\\
2 & \sci{5.507}{-4} & \sci{5.506}{-4} & \sci{2.07}{-1} & \sci{2.07}{-1}\\
\bottomrule
\end{tabular}
\end{table}

\end{document}